\documentclass{cambrian}

\usepackage[authoryear,round]{natbib}
\setcitestyle{authoryear,round,citesep={;},aysep={,},yysep={;}}

\definecolor{scholarblue}{rgb}{0.21,0.49,0.74}
\definecolor{darkblue}{rgb}{0, 0, 0.5}
\hypersetup{breaklinks=true,colorlinks=true,citecolor=scholarblue}

\newcommand{\physicscite}[1]{%
    \textcolor{blue}{\textsuperscript{[cite]}}%
}

\newcommand{\physicsfigure}[3]{%
    \IfFileExists{#1}{%
        \includegraphics[width=\linewidth]{#1}%
    }{%
        \fbox{%
            \parbox[c][#2][c]{0.90\linewidth}{%
                \centering
                \small
                \textbf{Figure pending}\par
                #3%
            }%
        }%
    }%
}

\usepackage{lipsum}
\usepackage{xcolor}
\usepackage{colortbl}
\usepackage{booktabs,multirow,array}
\usepackage{makecell}
\usepackage{tikz}
\usepackage{pgfplots}\pgfplotsset{compat=1.18}\usepgfplotslibrary{groupplots}
\usepackage{amsthm}
\usepackage{amsmath, amssymb}
\usepackage{adjustbox}
\usepackage{changepage}
\usepackage{tabularx}
\usepackage{paralist}
\usepackage{comment}
\usepackage{graphicx}
\usepackage{subcaption} 
\usepackage{pifont}
\usepackage{fontawesome}
\usepackage{xspace}
\usepackage{float}
\usepackage{algorithm}
\usepackage{listings}
\usepackage{algcompatible}
\usepackage{algpseudocode}
\usepackage{soul}
\usepackage{rotating}
\usepackage{enumitem}
\usepackage{bm}
\usepackage[most]{tcolorbox}
\usepackage{marvosym}

\usepackage{longtable}

\usepackage{CJKutf8}

\definecolor{lightblue}{RGB}{232,240,255}
\definecolor{deepblue}{RGB}{160,190,255}
\definecolor{lightgrey}{RGB}{234,234,234}
\definecolor{lightyellow}{RGB}{255,251,216}
\definecolor{mygreen}{RGB}{31,229,113}

\definecolor{FindingTitleBg}{HTML}{527B8B}
\colorlet{FindingTitleText}{white}
\definecolor{FindingAccent}{HTML}{6F94AD}
\definecolor{FindingBodyBg}{HTML}{F4F7FA}

\newcommand{\Finding}[1]{%
  \tikz[baseline=(fb.base)]%
  \node[
    fill=FindingTitleBg,
    text=FindingTitleText,
    font=\bfseries\scriptsize,
    rounded corners=1.6pt,
    inner xsep=2.4pt,
    inner ysep=0.9pt,
    minimum height=1.35em,
    anchor=base
  ] (fb) {F#1};%
}

\newtcolorbox{takeawaybox}[1][]{%
  colback=FindingBodyBg,
  coltext=black,
  colframe=FindingAccent,
  coltitle=FindingTitleText,
  fonttitle=\footnotesize,
  enhanced,
  boxrule=0pt,
  frame hidden,
  sharp corners,
  breakable,
  title={%
    \textcolor{FindingTitleText}{%
      \faLightbulbO\ Key Finding: #1%
    }%
  },
  attach boxed title to top left={
    yshift=-1mm,
    xshift=2mm
  },
  boxed title style={
    colback=FindingTitleBg,
    sharp corners,
    boxrule=0pt,
    interior style={
      fill=FindingTitleBg,
      opacity=1
    },
    text width=\linewidth-1.5cm,
  },
  before skip=8pt,
  after skip=8pt,
  left=0mm,
  right=2mm,
  top=1mm,
  bottom=0mm,
}

\newcommand{\projectpageurl}{https://physical-agi.github.io/physics-probe/}

\newcommand{\resourcelink}[3]{%
  #2\hspace{0.4em}#3:\enspace
  \href{#1}{\textcolor{scholarblue}{\expandafter\nolinkurl\expandafter{#1}}}%
}
\newcommand{\paperresources}{%
  \par\noindent
  \parbox{\linewidth}{\centering\normalfont
    \resourcelink{\projectpageurl}{\faGlobe}{\textbf{Project Page}}%
  }%
  \par\vspace{1.7em}%
}
\patchcmd{\maketitle}{\vskip30pt}{\vskip0pt}{}{}
\let\originalabscontent\abscontent
\renewcommand{\abscontent}{\paperresources\originalabscontent}

\usepackage{array}
\usepackage{tabularx}
\usepackage{booktabs}
\usepackage{colortbl}
\usepackage{capt-of}
\renewcommand{\topfraction}{0.9}
\renewcommand{\bottomfraction}{0.8}
\renewcommand{\textfraction}{0.07}
\renewcommand{\floatpagefraction}{0.75}
\def\physNumParts#1#2.#3#4#5\relax{%
  \makebox[0.85em][r]{{#1#2}}%
  \makebox[0.30em][c]{{#1.}}%
  \makebox[0.60em][c]{{#1#3}}%
  \makebox[0.60em][c]{{#1#4}}%
  \makebox[0.60em][c]{{#1#5}}}

\newcolumntype{Z}[1]{%
  >{\columncolor{white}%
    [\tabcolsep]%
    [\dimexpr\tabcolsep+0.3pt\relax]}#1}

\title{\center{What Do Foundation Models Know About Physics?}}

\renewcommand\Affilfont{\normalfont\fontsize{11}{15}\selectfont\centering}
\author{%
    \parbox{\textwidth}{%
        \begin{center}
            Meng Wang\textsuperscript{1,$\dagger$} \quad
            Mingyang Bao\textsuperscript{1,$\dagger$} \quad
            Jason Li\textsuperscript{2} \quad
            Shengqiong Wu\textsuperscript{3,$*$} \quad
            Hao Fei\textsuperscript{3}
            \\
            \textsuperscript{1}National University of Singapore \quad
            \textsuperscript{2}Nanyang Technological University \quad
            \textsuperscript{3}University of Oxford
        \end{center}
    }%
}

\begin{document}

\fancypagestyle{firststyle}{%
    \fancyhead[L]{}\fancyhead[C]{}\fancyhead[R]{}%
    \fancyfoot[L]{%
      \parbox[b]{\textwidth}{%
        \raggedright\footnotesize
        \rule{0.32\textwidth}{0.4pt}\\[3pt]%
        $\dagger$ Equal contribution.\quad $*$ Corresponding author.
      }%
    }%
    \fancyfoot[C]{}\fancyfoot[R]{}%
    \renewcommand{\headrulewidth}{1pt}%
    \renewcommand{\footrulewidth}{0pt}%
}

\begin{abstract}
Foundation models excel at perception and generation, yet which physical information their representations encode, and whether it supports prediction, is unclear.
We evaluate pretrained visual, tactile, and audio models with diverse training objectives on object properties, spatial and kinematic states, dynamical factors, and physical events.
Frozen-representation probing measures what is recoverable; input controls test which observations support recovery and whether existing readouts transfer; interventions delete or exchange variable-associated components and measure their effect on fixed predictors.
Object properties and position are broadly accessible; discriminative and latent-predictive models lead pixel generators, and velocity, especially along the viewing axis, is far harder.
Final-frame cues alone support many readouts, and fixed readouts break under temporal, viewpoint, and shape changes, although the information remains recoverable after refitting the readouts.
Event judgments favor predictive and generative video models, yet non-penetration stays near chance.
Finally, prediction dependence follows a variable's causal role, even through a frozen V-JEPA predictor.
Decodability alone is insufficient to explain dependence.
\end{abstract}

\maketitle

\fancyhead[C]{\footerfont What Do Foundation Models Know About Physics?}

\par\vspace{1.2em}
\noindent\begin{minipage}{\textwidth}
    \centering
    \captionsetup{font=small,skip=3pt}
    \includegraphics[width=\linewidth]{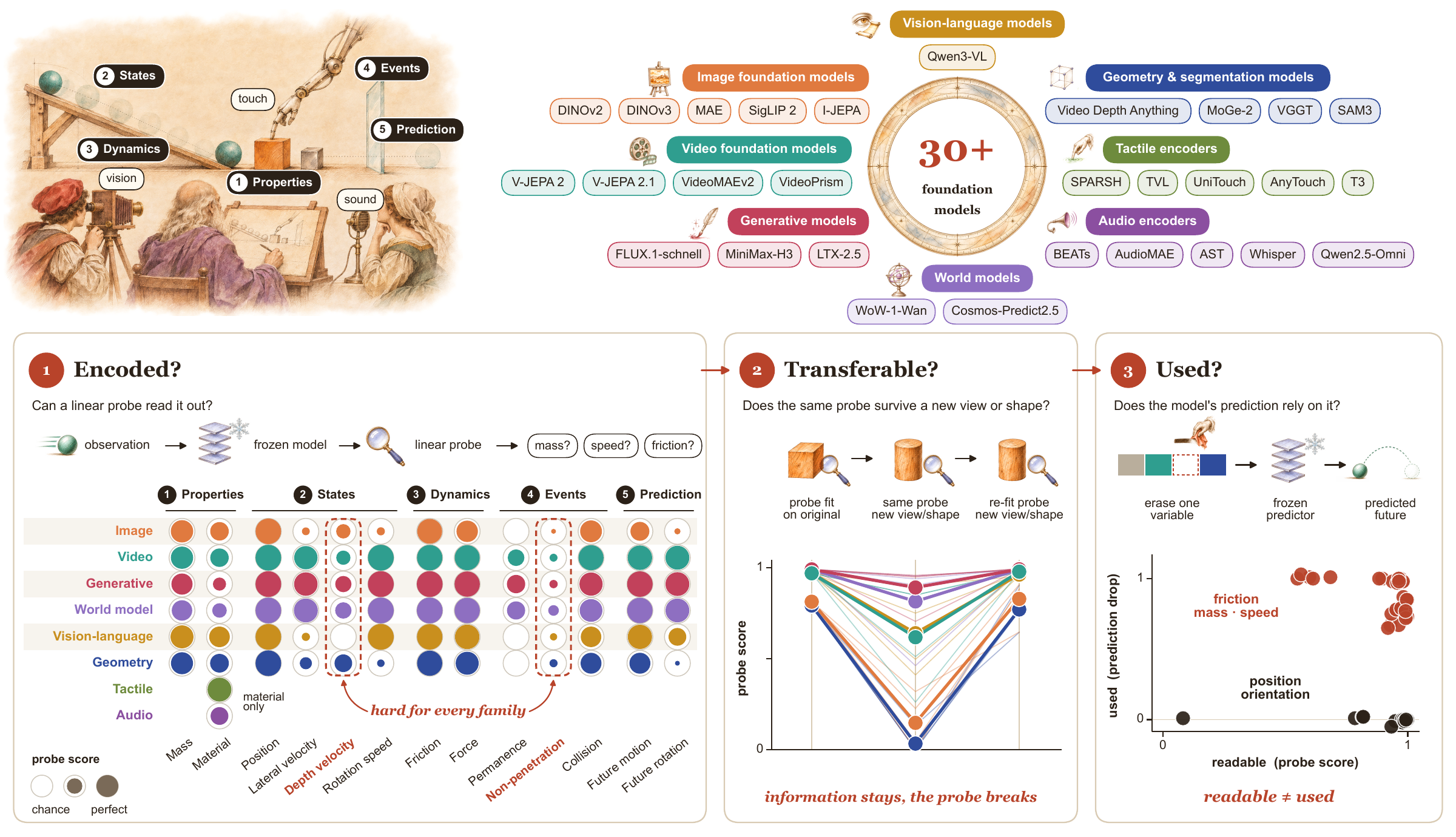}
    \captionof{figure}{\textbf{What do foundation models know about physics?}
    We probe 30+ frozen foundation models from eight groups along five facets of physics.
    \textbf{(1)~Encoded:} object properties, position, friction, and force are readable from almost every model group, whereas depth velocity and non-penetration remain hard for all.
    \textbf{(2)~Transferable:} readouts break under a new viewpoint or shape, yet refitting restores them, so the information persists while its readout does not transfer.
    \textbf{(3)~Used:} prediction depends on physical parameters and speed but not on position or orientation, although both are equally readable.}
    \label{fig:introduction}
\end{minipage}
\par\vspace{0.4em}

\newpage
{
    \hypersetup{linkcolor=black}
    \setlength{\parskip}{2pt}
    \tableofcontents
}
\newpage

\renewcommand{\sectionmark}[1]{%
  \markboth{\thesection\quad #1}{\thesection\quad #1}}
\renewcommand{\subsectionmark}[1]{}
\fancyhead[L,R]{}
\fancyhead[C]{\normalfont\normalsize\nouppercase{\rightmark}}
\renewcommand{\footrulewidth}{0pt}
\pagestyle{fancy}

\section{Introduction}
\label{sec:intro}

Pretrained foundation models are increasingly used for perception~\citep{carion2026sam}, video generation~\citep{yang2025cogvideox}, robotic interaction~\citep{black2024pi_0}, and world modeling~\citep{ali2025world}.
These applications demand more than object recognition and semantic reasoning: they require recovering physical properties~\citep{wu2016physics}, characterizing motion, inferring dynamical factors, and anticipating interaction outcomes.
Yet foundation models learn from diverse sensory inputs, including images~\citep{simeoni2025dinov3}, videos~\citep{assran2025v}, audio~\citep{huang2022masked}, and touch~\citep{higuera2024sparsh}, through objectives such as masked reconstruction~\citep{wang2023videomae}, generation~\citep{esser2024scaling}, language alignment~\citep{tschannen2025siglip},
and geometric reconstruction~\citep{wang2025vggt}.
Such differences may shape which physical information
their representations retain.
A fundamental question therefore arises: \textit{What physical information is encoded across modalities and pretraining objectives, and how does it support physical understanding and prediction?}

Physical benchmarks have exposed limitations in physical question answering~\citep{chow2025physbench,puyin2026quantiphy} and video generation~\citep{bansal2025videophy,gu2026phyworldbench}.
Task performance alone, however, does not reveal what physical information is accessible in internal representations or which components support prediction.
Recent work probes representations directly: \citet{joseph2026interpreting} analyze physical information in video models, while \citet{terver2025drives} investigate the role of pretrained representations in physical planning.
More broadly, representation interventions test the effects of specific components on model outputs~\citep{geiger2021causal,arditi2024refusal}.
These analyses remain concentrated within particular model families, modalities, and physical variables.
Moreover, accurate probing establishes target recoverability but does not identify the observational cues supporting it or demonstrate that a predictor uses the associated features.
How variable-level recoverability relates to event-level judgment and prediction also remains unclear.

We therefore conduct a systematic study of foundation models across modalities and pretraining objectives, jointly evaluating physical-variable recovery and event-level judgment and prediction.
Our evaluation spans object properties, physical states, dynamical factors, physical consistency, interaction recognition, and future motion, using real observations~\citep{collins2022abo,ramanathan2023paco,clarke2023realimpact,he2026rct}, synthetic events~\citep{bordes2025intphys,tung2023physion++}, and controlled simulated trajectories~\citep{Genesis}.
We first train readouts on frozen representations to assess target recoverability across readout types, network layers, and model scales.
We then vary temporal cues, viewpoints, and object shapes, comparing fixed and refitted readouts to distinguish transfer of the original decoding relationship from recoverability after adaptation.
Finally, we delete or exchange variable-associated components using LEACE~\citep{belrose2023leace} and measure their effects on fixed prediction readouts.
In selected experiments, we also edit the context tokens supplied to a frozen V-JEPA predictor, testing whether intervention effects propagate through its native prediction process.

Foundation models encode broadly recoverable physical information and differ substantially in its accessibility, transfer, and use for prediction. Our five main findings (F1–F5) characterize these differences:
\Finding{1} object properties are broadly accessible, with discriminative and latent-predictive models outperforming pixel generators; gains from greater depth and scale are uneven (Secs.~\ref{sec:results_properties} and~\ref{sec:results_probing});
\Finding{2} temporal models better expose motion and dynamical factors, and geometry models lead depth-axis motion; position and parameters are easier to recover than velocity (Sec.~\ref{sec:results_states_dynamics});
\Finding{3} models recover physical quantities from final-frame cues; temporal, viewpoint, and shape changes reveal a gap between information recoverability and fixed-readout transfer (Sec.~\ref{sec:results_factors});
\Finding{4} predictive and generative video models better support event judgments and future prediction; non-penetration remains challenging, and strong collision recognition coexists with weak consistency judgment(Sec.~\ref{sec:results_events_future});
\Finding{5} prediction dependence follows a variable’s causal role: deleting decodable position or orientation components leaves future readouts largely unchanged; deleting or exchanging mass-, friction-, speed-, and rotation-associated components changes future readouts, with intervention effects also propagating through a frozen V-JEPA predictor (Sec.~\ref{sec:results_interventions}).

These findings provide a systematic account of foundation models' physical strengths and limitations across modalities and pretraining objectives.
By distinguishing what models encode, how well their readouts generalize, and which features support prediction, our study shows why strong performance in one aspect does not establish broad physical competence.

\section{Related Work}
\label{sec:related_work}

\textbf{Foundation Models across Objectives and Modalities.}
Foundation models learn from different sensory evidence and training signals.
Visual pretraining spans reconstruction, self-distillation, latent prediction~\citep{he2022masked,oquab2023dinov2,simeoni2025dinov3,assran2023self,wang2023videomae,assran2025v,mur2026v}, and language alignment~\citep{tschannen2025siglip,zhao2024videoprism,bai2025qwen25vl,bai2025qwen3}, while generative and world models learn to synthesize observations and model their evolution~\citep{esser2024scaling,hacohen2025ltx2, chi2025wow,ali2025world}.
Geometry and segmentation objectives emphasize spatial structure~\citep{chen2025video,wang2025vggt,carion2026sam}, whereas tactile pretraining provides evidence from physical contact~\citep{higuera2024sparsh,fu2024touch,yang2024binding,feng2025anytouch,zhao2024transferable}.
These differences motivate comparing what physical information the resulting representations expose.
Our study examines this question across model families, linking physical-variable recovery to event judgments and prediction dependence.

\noindent \textbf{Physical Understanding in Foundation Models.}
Physical understanding is commonly evaluated through question answering, video plausibility, and intuitive-physics tasks~\citep{chow2025physbench,bansal2025videophy,
bordes2025intphys,tung2023physion++}.
Such evaluations expose failures without distinguishing missing representational information from ineffective use.
A smaller body of work analyzes representations directly.
Representation-level studies examine physical and motion encoding in video models~\citep{joseph2026interpreting} and the role of pretrained features in physical planning~\citep{terver2025drives}, but remain limited in model and modality coverage.
We jointly evaluate physical-variable recovery and event-level capabilities across modalities and pretraining objectives, testing readout cues and variable-associated features’ effects on future-state prediction.

\noindent \textbf{Probing and Intervening on Representations.}
Probes assess information recoverable from frozen features, with results depending on readout capacity~\citep{alain2016understanding,hewitt2019designing}.
Concept-erasure methods remove linearly accessible information~\citep{ravfogel2020null,ravfogel2022linear,belrose2023leace}, while interchange interventions and activation editing test or modify model behavior through representation changes~\citep{geiger2021causal,rodriguez2025controlling,arditi2024refusal}.
We apply linear and non-linear readouts, then use LEACE~\citep{belrose2023leace} deletion and donor exchange to examine how physical-variable components affect fixed readouts and a pretrained predictor.

\section{Evaluation Settings}

This section describes the physical variables and tasks, evaluation protocols, and evaluated models.

\begin{table*}[!htbp]
\centering
\caption{
Overview of datasets, physical targets, tasks, and evaluation metrics.
Arrows indicate whether higher ($\uparrow$) or lower ($\downarrow$) predictive scores are better.
Intervention metrics are defined in Appendix~\ref{app:intervention_metrics}.
}
\label{tab:datasets_tasks}

\vspace{-2mm}
\small
\setlength{\tabcolsep}{4pt}
\renewcommand{\arraystretch}{0.88}
\setlength{\aboverulesep}{0.6pt}
\setlength{\belowrulesep}{0.6pt}

\begin{tabularx}{\textwidth}{
    @{}
    >{\raggedright\arraybackslash}p{0.27\textwidth}
    >{\raggedright\arraybackslash}p{0.27\textwidth}
    >{\raggedright\arraybackslash}p{0.20\textwidth}
    >{\raggedright\arraybackslash}X
    @{}
}
\toprule
\textbf{Evaluated targets}
& \textbf{Dataset}
& \textbf{Task setting}
& \textbf{Main metrics} \\
\midrule

\rowcolor{black!12}[0pt][0pt]
\multicolumn{4}{@{}l@{}}{
    $\bullet$ \textit{Object properties}
} \\

Mass
& ABO~\citep{collins2022abo}
& Regression
& $\log_2$-mass MAE $\downarrow$ \\

\arrayrulecolor{black!25}\cmidrule[0.3pt]{2-4}\arrayrulecolor{black}

& Genesis~\citep{Genesis}, Physion++~\citep{tung2023physion++}
& Regression
& $R^2 \uparrow$ \\

\arrayrulecolor{black!25}\cmidrule[0.3pt]{1-4}\arrayrulecolor{black}

Material
& ABO~\citep{collins2022abo}, PACO~\citep{ramanathan2023paco}
& Pairwise classification
& Balanced accuracy $\uparrow$ \\

\arrayrulecolor{black!25}\cmidrule[0.3pt]{2-4}\arrayrulecolor{black}

& Genesis~\citep{Genesis}
& Six-class classification
& Balanced accuracy $\uparrow$ \\

\arrayrulecolor{black!25}\cmidrule[0.3pt]{2-4}\arrayrulecolor{black}

& RealImpact~\citep{clarke2023realimpact}, RCT~\citep{he2026rct}
& Pairwise classification
& AUROC $\uparrow$ \\

\arrayrulecolor{black!25}\cmidrule[0.3pt]{2-4}\arrayrulecolor{black}

& RealImpact~\citep{clarke2023realimpact}
& Multiclass classification
& Accuracy $\uparrow$; macro-F1 $\uparrow$ \\

\rowcolor{black!12}[0pt][0pt]
\multicolumn{4}{@{}l@{}}{
    $\bullet$ \textit{Physical states}
} \\

Position, linear/angular velocity, mean speed, acceleration, and motion direction
& Genesis~\citep{Genesis}
& Regression; angular prediction
& $R^2 \uparrow$; angular MAE $\downarrow$ \\

\arrayrulecolor{black!25}\cmidrule[0.3pt]{1-4}\arrayrulecolor{black}

Mean speed during observation
& Physion++~\citep{tung2023physion++}
& Regression
& $R^2 \uparrow$ \\

\arrayrulecolor{black!25}\cmidrule[0.3pt]{1-4}\arrayrulecolor{black}

Horizontal source--microphone distance
& RealImpact~\citep{clarke2023realimpact}
& Distance-bin classification
& Accuracy $\uparrow$ \\

\arrayrulecolor{black!25}\cmidrule[0.3pt]{1-4}\arrayrulecolor{black}

Depth and temporal consistency
& Bonn~\citep{palazzolo2019refusion}, TUM~\citep{sturm2012benchmark}
& Dense depth prediction
& AbsRel $\downarrow$; $\delta_1 \uparrow$; reprojection error $\downarrow$ \\

\rowcolor{black!12}[0pt][0pt]
\multicolumn{4}{@{}l@{}}{
    $\bullet$ \textit{Dynamical factors}
} \\

Rotational damping, friction coefficient, applied force, and gravity
& Genesis~\citep{Genesis}
& Regression
& $R^2 \uparrow$ \\

\rowcolor{black!12}[0pt][0pt]
\multicolumn{4}{@{}l@{}}{
    $\bullet$ \textit{Physical events and prediction}
} \\

Physical consistency
& IntPhys2~\citep{bordes2025intphys}
& Binary classification
& AUROC $\uparrow$ \\

\arrayrulecolor{black!25}\cmidrule[0.3pt]{1-4}\arrayrulecolor{black}

Observed collisions
& Something-Something~v2~\citep{goyal2017something}
& Interaction recognition
& AUROC $\uparrow$ \\

\arrayrulecolor{black!25}\cmidrule[0.3pt]{1-4}\arrayrulecolor{black}

Future motion
& Genesis~\citep{Genesis}
& Regression
& $R^2 \uparrow$ \\

\rowcolor{black!12}[0pt][0pt]
\multicolumn{4}{@{}l@{}}{
    $\bullet$ \textit{Representation interventions}
} \\

Future displacement and rotation
& Genesis~\citep{Genesis}
& Deletion
& Future $R^2$; $R^2$ drop \\

\arrayrulecolor{black!25}\cmidrule[0.3pt]{2-4}\arrayrulecolor{black}

& Genesis~\citep{Genesis}
& Exchange
& Donor-target MAE reduction \\

\bottomrule
\end{tabularx}
\vspace{-2mm}
\end{table*}

\subsection{Physical Variables and Evaluation Tasks}
\label{sec:tasks}

We probe foundation models around four physical capabilities: object properties, kinematic states, dynamical factors, and physical-event understanding and prediction.
Table~\ref{tab:datasets_tasks} summarizes the task settings.

\textbf{$\bullet$ Object properties.}
Mass and material characterize an object's physical attributes.
We assess their recoverability through \textit{mass} estimation and \textit{material} recognition.

\textbf{$\bullet$ Physical states.} 
Physical states describe where objects are and how they move during the observation window.
We evaluate spatial information through position and depth, and characterize motion through linear and angular velocity, acceleration, direction, and mean speed.

\textbf{$\bullet$ Dynamical parameters and forces.}
Beyond the observed states, dynamical factors help determine how that motion unfolds.
We investigate whether representations expose information about damping, friction, external force, and gravity through their effects on observed trajectories.

\textbf{$\bullet$ Physical-event understanding and prediction.}
We evaluate models' ability to judge physical consistency, recognize observed collisions, and predict future motion.
Consistency covers object permanence, property consistency, spatiotemporal continuity, and non-penetration.
Future targets include displacement, signed angular velocity, and signed accumulated rotation beyond the observed prefix.

Dataset construction, physical targets, and metric definitions are detailed in Appendices~\ref{app:datasets} and \ref{app:metrics}.

\subsection{Probing and Behavioral Evaluation Protocols}
\label{sec:protocols}

We assess physical-target recovery through frozen-feature readouts and available native depth and video predictions.
Input controls examine observational dependencies; representation interventions test prediction dependence on variable-associated features.

\vspace{-2mm}
\paragraph{Frozen Representation Probing.}
Given an observation $x$, we extract features from layer $\ell$ of a foundation model $\mathcal{E}$ and train a readout $f_\theta$ to predict a physical target $y$:
\setlength{\abovedisplayskip}{5pt}
\setlength{\belowdisplayskip}{5pt}
\begin{equation}
\hat{y}=f_\theta(\mathcal{E}_\ell(x)).
\label{eq:probe_prediction}
\end{equation}
The foundation model remains frozen, and only the readout parameters $\theta$ are fitted~\citep{alain2016understanding}.
We use ridge regression or linear classifiers as baseline readouts and compare them with small MLPs or attentive probes where applicable.
Readout training details are provided in Appendix~\ref{app:readout_training}.

\vspace{-2mm}
\paragraph{Input Controls.}
A successful readout may recover a target from static cues without relying on temporal information.
To examine this dependence, we transform the observations through \textit{static-frame repetition}, \textit{temporal shuffling}, and \textit{reversal}.
We evaluate both the original decoding pipeline and a pipeline refitted on transformed observations:
\begin{equation}
\hat{y}_{\mathrm{fixed}}
=f_\theta(\mathcal{E}_\ell(T(x))),\;
\hat{y}_{\mathrm{refit}}
=f_{\theta_T}(\mathcal{E}_{\ell_T}(T(x))).
\label{eq:input_controls}
\end{equation}
Fixed evaluation retains the original layer, preprocessing, and readout; refitting retrains on changed-condition data and reselects layers and hyperparameters on its validation split.
This separates pipeline transfer from recoverability after adaptation.
Transformation definitions and target handling are detailed in
Appendix~\ref{app:input_controls}.

\vspace{-4mm}
\paragraph{Representation Interventions.}
We measure how variable-associated feature edits affect fixed readouts and frozen native predictors.
For a physical variable $y$, we fit a LEACE erasure map $R_y$ targeting linearly accessible information~\citep{belrose2023leace}.
Given pooled source and donor features $h_s$ and $h_d$ from $\mathcal{E}_\ell$, full-strength deletion and exchange are
\begin{equation}
\tilde{h}_{\mathrm{del}}
=R_y(h_s),\;
\tilde{h}_{\mathrm{swap}}
=R_y(h_s)+\bigl[h_d-R_y(h_d)\bigr].
\label{eq:feature_intervention}
\end{equation}
Deletion erases the source component; exchange replaces it with the corresponding donor component.
We compare $f_\theta(h_s)$ and $f_\theta(\tilde{h})$ with $\theta$ fixed.
For native predictors, we instead edit context tokens and apply fixed readouts to the predicted future tokens.
Prediction targets may differ from the edited variable, e.g., mass edits evaluated through future displacement.
Target and non-target readouts assess edit specificity; matched negative controls contextualize prediction effects.
Fitting, edit locations, donor selection, and controls are detailed in Appendix~\ref{app:interventions}.

\subsection{Foundation Models}
\label{sec:models}

To examine physical representations across input modalities and pretraining approaches, we evaluate the following seven groups: 
\begin{compactitem}
    \item 1) \textit{Image foundation models}: DINOv2/v3~\citep{oquab2023dinov2,simeoni2025dinov3}, MAE~\citep{he2022masked}, SigLIP~2~\citep{tschannen2025siglip} and I-JEPA~\citep{assran2023self}; 

    \item 2)\textit{Video foundation models}: V-JEPA~2/2.1~\citep{assran2025v,mur2026v}, VideoMAEv2~\citep{wang2023videomae}, and VideoPrism~\citep{zhao2024videoprism}; 

   \item 3) \textit{Generative models}: FLUX.1-schnell~\citep{bfl2024flux}, MiniMax-H3~\citep{minimax2026h3}, and LTX-2.5~\citep{hacohen2025ltx2}; 

   \item 4) \textit{World models}: WoW-1-Wan~\citep{chi2025wow} and Cosmos-Predict2.5~\citep{ali2025world}; 

   \item 5) \textit{Tactile encoders}: SPARSH models~\citep{higuera2024sparsh}, TVL~\citep{fu2024touch}, UniTouch~\citep{yang2024binding}, AnyTouch~\citep{feng2025anytouch}, and T3-Large~\citep{zhao2024transferable}; 

   \item 6) \textit{Vision-language models}: Qwen3-VL~\citep{bai2025qwen3}, evaluated through its visual encoder; 

   \item 7) \textit{Geometry and segmentation models}: Video Depth Anything~\citep{chen2025video}, MoGe-2~\citep{wang2026moge}, VGGT~\citep{wang2025vggt}, and SAM3~\citep{carion2026sam}. 
\end{compactitem}
Appendix~\ref{app:models} lists all models, feature extraction settings, input preprocessing, and task coverage.

\section{What Physical Information Is Accessible?}
\label{sec:results_accessibility}

\begin{table*}[!htbp]
\centering
\caption{
\textbf{Visual mass and material readouts.}
ABO uses ridge regression with $\log_2$-mass MAE; PACO uses LDA with balanced accuracy.
\textcolor{black!50}{Gray scores} are baselines; \textcolor[HTML]{C7522A}{colored bars} show the gain over the baseline, scaled per column; \colorbox{orange!32}{\textbf{column best}} scores are highlighted.
\textcolor[HTML]{008585}{Retained} is the held-out gain divided by the in-distribution gain; larger values indicate greater retention of the baseline-relative gain.
\textcolor{black!35}{Gray Retained values} flag lower in-distribution performance under the thresholds specified in Appendix~\ref{app:aggregation}.
Rows are sorted by Rank, the mean per-column rank over the four settings; medals mark the top three.
}
\label{tab:properties}
\vspace{-2mm}

\begingroup
\footnotesize
\setlength{\tabcolsep}{4.8pt}
\renewcommand{\arraystretch}{0.90}

\definecolor{PropertyBar}{HTML}{C7522A}
\colorlet{PropertyBest}{orange!32}
\definecolor{RankGoldC}{RGB}{245,195,50}
\definecolor{RankSilverC}{RGB}{190,190,195}
\definecolor{RankBronzeC}{RGB}{200,130,80}

\ifdefined\PropertyBarWidth\else\newlength{\PropertyBarWidth}\fi
\ifdefined\PropertyGapBarWidth\else\newlength{\PropertyGapBarWidth}\fi

\providecommand{\PropertyBestScore}[1]{}
\renewcommand{\PropertyBestScore}[1]{%
  \begingroup\setlength{\fboxsep}{1pt}%
  \hspace{-\fboxsep}%
  \colorbox{PropertyBest}{\rule[-0.35ex]{0pt}{1.85ex}\textbf{#1}}%
  \hspace{-\fboxsep}\endgroup}

\providecommand{\RankGold}[1]{}
\renewcommand{\RankGold}[1]{\MedalIcon{RankGoldC}{#1}}
\providecommand{\RankSilver}[1]{}
\renewcommand{\RankSilver}[1]{\MedalIcon{RankSilverC}{#1}}
\providecommand{\RankBronze}[1]{}
\renewcommand{\RankBronze}[1]{\MedalIcon{RankBronzeC}{#1}}

\providecommand{\MedalIcon}[2]{}
\renewcommand{\MedalIcon}[2]{%
  \begin{tikzpicture}[baseline=-0.6ex, x=1ex, y=1ex]
    \fill[red!70!black]
      (-0.75,0.45) -- (-0.4,1.75) -- (0.1,1.0) -- cycle;
    \fill[blue!60!black]
      (0.75,0.45) -- (0.4,1.75) -- (-0.1,1.0) -- cycle;
    \fill[#1] (0,0) circle (0.9);
    \draw[#1!55!black, line width=0.3pt]
      (0,0) circle (0.9);
    \node[
      font=\bfseries\scriptsize,
      text=#1!30!black,
      inner sep=0pt
    ] at (0,0.02) {#2};
  \end{tikzpicture}}

\providecommand{\PropertyCell}[2]{}
\renewcommand{\PropertyCell}[2]{%
  \makebox[2.65em][l]{#1}\hspace{0.25em}%
  \textcolor{PropertyBar}{%
    \makebox[\PropertyBarWidth][l]{%
      \rule{#2\PropertyBarWidth}{0.65ex}}}}

\definecolor{PropertyRetainBar}{HTML}{008585}
\colorlet{PropertyRetainWeak}{black!35}
\setlength{\PropertyGapBarWidth}{2.4em}

\providecommand{\PropertyRetain}[2]{}
\renewcommand{\PropertyRetain}[2]{%
  \textcolor{#2}{{\scriptsize $#1$}\hspace{0.25em}%
  \makebox[\PropertyGapBarWidth][l]{%
    \rule{#1\PropertyGapBarWidth}{0.65ex}}}}

\providecommand{\PropertyHead}[1]{}
\renewcommand{\PropertyHead}[1]{%
  \multicolumn{1}{%
    >{\columncolor{black!12}%
      [\tabcolsep][\dimexpr\tabcolsep+0.4pt\relax]}l%
  }{\textbf{#1}}}

\providecommand{\PropertyBase}[1]{}
\renewcommand{\PropertyBase}[1]{%
  \makebox[2.65em][l]{\textcolor{black!50}{#1}}}

\setlength{\PropertyBarWidth}{3.0em}

\begin{adjustbox}{max width=\textwidth}
\begin{tabular}{
  @{}
  >{\raggedright\arraybackslash}p{0.205\textwidth}
  >{\raggedright\arraybackslash}p{0.065\textwidth}
  llllll
  @{}
}
\toprule

\multicolumn{2}{
  @{}>{\columncolor{black!12}[0pt][\dimexpr\tabcolsep+0.4pt\relax]}l
}{}
& \multicolumn{3}{
  >{\columncolor{black!12}[\tabcolsep][\dimexpr\tabcolsep+0.4pt\relax]}c
}{\textbf{Mass ($\log_2$-mass MAE $\downarrow$)}}
& \multicolumn{3}{
  >{\columncolor{black!12}[\tabcolsep][0pt]}c@{}
}{\textbf{Material (balanced accuracy $\uparrow$)}} \\

\cmidrule(lr){3-5}
\cmidrule{6-8}

\multicolumn{1}{
  @{}>{\columncolor{black!12}[0pt][\dimexpr\tabcolsep+0.4pt\relax]}l
}{\textbf{Model}}
& \PropertyHead{Rank}
& \PropertyHead{Random split}
& \PropertyHead{Category held-out}
& \PropertyHead{Retained $\uparrow$}
& \PropertyHead{Seen materials}
& \PropertyHead{Material held-out}
& \multicolumn{1}{
  >{\columncolor{black!12}[\tabcolsep][0pt]}l@{}
}{\textbf{Retained $\uparrow$}} \\

\midrule

\textbf{Constant / chance baseline} &
& \PropertyBase{3.419}
& \PropertyBase{3.444}
&
& \PropertyBase{0.500}
& \PropertyBase{0.500}
& \\

\midrule

DINOv3 ViT-L/16
& \RankGold{1}
& \PropertyCell{0.716}{0.999}
& \PropertyCell{1.266}{0.970}
& \PropertyRetain{0.81}{PropertyRetainBar}
& \PropertyCell{\PropertyBestScore{0.840}}{1.000}
& \PropertyCell{0.688}{0.989}
& \PropertyRetain{0.55}{PropertyRetainBar} \\

SAM3
& \RankSilver{2}
& \PropertyCell{0.811}{0.964}
& \PropertyCell{1.448}{0.889}
& \PropertyRetain{0.77}{PropertyRetainBar}
& \PropertyCell{0.824}{0.953}
& \PropertyCell{0.686}{0.979}
& \PropertyRetain{0.57}{PropertyRetainBar} \\

Qwen3-VL-8B (visual)
& \RankBronze{3}
& \PropertyCell{\PropertyBestScore{0.712}}{1.000}
& \PropertyCell{1.319}{0.946}
& \PropertyRetain{0.79}{PropertyRetainBar}
& \PropertyCell{0.818}{0.935}
& \PropertyCell{0.629}{0.680}
& \PropertyRetain{0.41}{PropertyRetainBar} \\

SigLIP 2 Base (512)
& \textbf{4}
& \PropertyCell{0.769}{0.979}
& \PropertyCell{\PropertyBestScore{1.198}}{1.000}
& \PropertyRetain{0.85}{PropertyRetainBar}
& \PropertyCell{0.814}{0.924}
& \PropertyCell{0.632}{0.695}
& \PropertyRetain{0.42}{PropertyRetainBar} \\

VGGT-1B
& \textbf{5}
& \PropertyCell{0.826}{0.958}
& \PropertyCell{1.641}{0.803}
& \PropertyRetain{0.70}{PropertyRetainBar}
& \PropertyCell{0.800}{0.882}
& \PropertyCell{\PropertyBestScore{0.690}}{1.000}
& \PropertyRetain{0.63}{PropertyRetainBar} \\

VideoPrism Large
& \textbf{6}
& \PropertyCell{0.763}{0.981}
& \PropertyCell{1.456}{0.885}
& \PropertyRetain{0.75}{PropertyRetainBar}
& \PropertyCell{0.778}{0.818}
& \PropertyCell{0.648}{0.779}
& \PropertyRetain{0.53}{PropertyRetainBar} \\

V-JEPA 2.1 ViT-L
& \textbf{7}
& \PropertyCell{0.839}{0.953}
& \PropertyCell{1.588}{0.826}
& \PropertyRetain{0.72}{PropertyRetainBar}
& \PropertyCell{0.788}{0.847}
& \PropertyCell{0.655}{0.816}
& \PropertyRetain{0.54}{PropertyRetainBar} \\

MoGe-2 ViT-L
& \textbf{7}
& \PropertyCell{0.822}{0.960}
& \PropertyCell{1.517}{0.858}
& \PropertyRetain{0.74}{PropertyRetainBar}
& \PropertyCell{0.778}{0.818}
& \PropertyCell{0.654}{0.811}
& \PropertyRetain{0.55}{PropertyRetainBar} \\

FLUX.1-schnell
& \textbf{9}
& \PropertyCell{0.956}{0.910}
& \PropertyCell{1.689}{0.781}
& \PropertyRetain{0.71}{PropertyRetainBar}
& \PropertyCell{0.712}{0.624}
& \PropertyCell{0.654}{0.811}
& \PropertyRetain{0.73}{PropertyRetainBar} \\

VideoMAEv2 ViT-g
& \textbf{10}
& \PropertyCell{1.052}{0.875}
& \PropertyCell{1.770}{0.745}
& \PropertyRetain{0.71}{PropertyRetainBar}
& \PropertyCell{0.697}{0.579}
& \PropertyCell{0.624}{0.653}
& \PropertyRetain{0.63}{PropertyRetainWeak} \\

Cosmos-Predict2.5-2B
& \textbf{11}
& \PropertyCell{1.230}{0.809}
& \PropertyCell{2.008}{0.639}
& \PropertyRetain{0.66}{PropertyRetainWeak}
& \PropertyCell{0.680}{0.529}
& \PropertyCell{0.624}{0.653}
& \PropertyRetain{0.69}{PropertyRetainWeak} \\

MiniMax-H3 (video)
& \textbf{12}
& \PropertyCell{1.221}{0.812}
& \PropertyCell{1.987}{0.649}
& \PropertyRetain{0.66}{PropertyRetainWeak}
& \PropertyCell{0.641}{0.415}
& \PropertyCell{0.613}{0.595}
& \PropertyRetain{0.80}{PropertyRetainWeak} \\

MAE ViT-L/16
& \textbf{13}
& \PropertyCell{1.088}{0.861}
& \PropertyCell{1.852}{0.709}
& \PropertyRetain{0.68}{PropertyRetainBar}
& \PropertyCell{0.616}{0.341}
& \PropertyCell{0.552}{0.274}
& \PropertyRetain{0.45}{PropertyRetainWeak} \\

LTX-2.5
& \textbf{14}
& \PropertyCell{1.213}{0.815}
& \PropertyCell{1.942}{0.669}
& \PropertyRetain{0.68}{PropertyRetainWeak}
& \PropertyCell{0.533}{0.097}
& \PropertyCell{0.522}{0.116}
& \PropertyRetain{0.67}{PropertyRetainWeak} \\

Video Depth Anything-B
& \textbf{15}
& \PropertyCell{1.312}{0.778}
& \PropertyCell{2.151}{0.576}
& \PropertyRetain{0.61}{PropertyRetainWeak}
& \PropertyCell{0.649}{0.438}
& \PropertyCell{0.569}{0.363}
& \PropertyRetain{0.46}{PropertyRetainWeak} \\

WoW-1-Wan-1.3B
& \textbf{16}
& \PropertyCell{1.340}{0.768}
& \PropertyCell{2.146}{0.578}
& \PropertyRetain{0.62}{PropertyRetainWeak}
& \PropertyCell{0.635}{0.397}
& \PropertyCell{0.569}{0.363}
& \PropertyRetain{0.51}{PropertyRetainWeak} \\

\bottomrule
\end{tabular}
\end{adjustbox}
\endgroup
\vspace{-2mm}
\end{table*}

\makeatletter
\providecommand{\AppEdgeColor}[3]{%
  \gdef\CT@cell@color{%
    \CT@color{#1}%
    \@tempdimb=#2\relax
    \@tempdimc=#3\relax
    \global\let\CT@cell@color\relax}}
\makeatother

\begin{table}[!t]
\begingroup
\captionsetup{type=table,skip=4pt}
\centering
\caption{
\textbf{Tactile material readouts on RCT.}
Held-out-material AUROC ($\uparrow$) with cosine similarity and a contrastive linear projection.
The baseline uses background-subtracted pixels; D/R denote background-subtracted/raw inputs.
\textcolor{red!75!black}{Red}/\textcolor{green!50!black}{green} bars indicate gains/losses relative to the pixel baseline, scaled per readout.
Ranks average the two readout ranks. 
}
\label{tab:properties_tactile}

\begingroup
\footnotesize

\colorlet{ReadoutBetter}{red!75!black}
\colorlet{ReadoutWorse}{green!50!black}
\colorlet{ReadoutBest}{orange!32}

\definecolor{RankGoldC}{RGB}{245,195,50}
\definecolor{RankSilverC}{RGB}{190,190,195}
\definecolor{RankBronzeC}{RGB}{200,130,80}

\ifdefined\ReadoutBarWidth\else\newlength{\ReadoutBarWidth}\fi

\providecommand{\ReadoutBestScore}[1]{}
\renewcommand{\ReadoutBestScore}[1]{%
  \begingroup\setlength{\fboxsep}{0.5pt}%
  \colorbox{ReadoutBest}{\rule[-0.35ex]{0pt}{1.85ex}\textbf{#1}}%
  \endgroup}

\providecommand{\MedalIcon}[2]{}
\renewcommand{\MedalIcon}[2]{%
  \begin{tikzpicture}[baseline=-0.6ex, x=1ex, y=1ex]
    \fill[red!70!black] (-0.75,0.45) -- (-0.4,1.75) -- (0.1,1.0) -- cycle;
    \fill[blue!60!black] (0.75,0.45) -- (0.4,1.75) -- (-0.1,1.0) -- cycle;
    \fill[#1] (0,0) circle (0.9);
    \draw[#1!55!black, line width=0.3pt] (0,0) circle (0.9);
    \node[font=\bfseries\scriptsize, text=#1!30!black, inner sep=0pt] at (0,0.02) {#2};
  \end{tikzpicture}}
\providecommand{\RankGold}[1]{}\renewcommand{\RankGold}[1]{\MedalIcon{RankGoldC}{#1}}
\providecommand{\RankSilver}[1]{}\renewcommand{\RankSilver}[1]{\MedalIcon{RankSilverC}{#1}}
\providecommand{\RankBronze}[1]{}\renewcommand{\RankBronze}[1]{\MedalIcon{RankBronzeC}{#1}}

\providecommand{\ReadoutGain}[2]{}
\renewcommand{\ReadoutGain}[2]{%
  \makebox[2.65em][l]{#1}\hspace{0.20em}%
  \makebox[\ReadoutBarWidth][r]{}%
  \textcolor{ReadoutBetter}{\makebox[\ReadoutBarWidth][l]{\rule{#2\ReadoutBarWidth}{0.65ex}}}}
\providecommand{\ReadoutLoss}[2]{}
\newcommand{\ProjectionGain}[2]{%
  \makebox[2.65em][l]{#1}\hspace{0.20em}%
  \textcolor{ReadoutBetter}{\makebox[\ReadoutBarWidth][l]{\rule{#2\ReadoutBarWidth}{0.65ex}}}%
  \makebox[\ReadoutBarWidth][l]{}}
\renewcommand{\ReadoutLoss}[2]{%
  \makebox[2.65em][l]{#1}\hspace{0.20em}%
  \textcolor{ReadoutWorse}{\makebox[\ReadoutBarWidth][r]{\rule{#2\ReadoutBarWidth}{0.65ex}}}%
  \makebox[\ReadoutBarWidth][l]{}}

\providecommand{\ReadoutHead}[1]{}
\renewcommand{\ReadoutHead}[1]{\textbf{#1}}
\providecommand{\ReadoutBaseline}[1]{}
\renewcommand{\ReadoutBaseline}[1]{\makebox[2.65em][l]{\textcolor{black!50}{#1}}}

\setlength{\tabcolsep}{2pt}
\setlength{\ReadoutBarWidth}{5em}
\renewcommand{\arraystretch}{1.04}

\ifdefined\ReadoutModelWidth\else\newlength{\ReadoutModelWidth}\fi
\setlength{\ReadoutModelWidth}{\dimexpr\columnwidth-2.6em-2\dimexpr2.85em+2\ReadoutBarWidth\relax-8\tabcolsep\relax}

\begin{tabular}{@{}>{\raggedright\arraybackslash}p{\ReadoutModelWidth}>{\raggedright\arraybackslash}p{2.6em}ll@{}}
\arrayrulecolor{black}
\specialrule{\heavyrulewidth}{\abovetopsep}{0pt}
\arrayrulecolor{black!12}
\specialrule{\belowrulesep}{0pt}{0pt}
\arrayrulecolor{black}
\rowcolor{black!12}[\tabcolsep][\dimexpr\tabcolsep+0.4pt\relax]
\AppEdgeColor{black!12}{0pt}{\dimexpr\tabcolsep+0.4pt\relax}\ReadoutHead{} & \ReadoutHead{} & \multicolumn{2}{c@{}}{\AppEdgeColor{black!12}{\tabcolsep}{0pt}\underline{\makebox[\dimexpr2\dimexpr2.85em+2\ReadoutBarWidth\relax+2\tabcolsep\relax]{\ReadoutHead{AUROC $\uparrow$}}}} \\
\rowcolor{black!12}[\tabcolsep][\dimexpr\tabcolsep+0.4pt\relax]
\AppEdgeColor{black!12}{0pt}{\dimexpr\tabcolsep+0.4pt\relax}\ReadoutHead{Model} & \ReadoutHead{Rank} & \ReadoutHead{Cosine Similarity} & \AppEdgeColor{black!12}{\tabcolsep}{0pt}\ReadoutHead{Linear Projection} \\
\arrayrulecolor{black!12}
\specialrule{\aboverulesep}{0pt}{0pt}
\arrayrulecolor{black}
\specialrule{\lightrulewidth}{0pt}{\belowrulesep}
\textbf{Pixel baseline}$^{\mathrm{D}}$ &
& \ReadoutBaseline{0.697} & \ReadoutBaseline{0.884} \\
\midrule
\multicolumn{4}{@{}l@{}}{$\bullet$ \textit{Tactile-pretrained encoders}} \\
SPARSH-DINO ViT-B$^{\mathrm{D}}$
& \textbf{6}
& \ReadoutLoss{0.685}{0.088}
& \ProjectionGain{0.939}{0.846} \\
SPARSH-DINO ViT-S$^{\mathrm{D}}$
& \textbf{7}
& \ReadoutLoss{0.693}{0.029}
& \ProjectionGain{0.932}{0.738} \\
SPARSH-DINOv2 ViT-B$^{\mathrm{D}}$
& \textbf{4}
& \ReadoutLoss{0.694}{0.022}
& \ProjectionGain{0.943}{0.908} \\
SPARSH-MAE ViT-B$^{\mathrm{D}}$
& \RankGold{1}
& \ReadoutGain{0.717}{0.146}
& \ProjectionGain{\ReadoutBestScore{0.949}}{1.000} \\
SPARSH-IJEPA ViT-B$^{\mathrm{D}}$
& \textbf{11}
& \ReadoutLoss{0.632}{0.474}
& \ProjectionGain{0.919}{0.538} \\
SPARSH-VJEPA ViT-B$^{\mathrm{D}}$
& \RankBronze{3}
& \ReadoutGain{\ReadoutBestScore{0.725}}{0.204}
& \ProjectionGain{0.938}{0.831} \\
TVL ViT-B$^{\mathrm{R}}$
& \textbf{12}
& \ReadoutLoss{0.564}{0.971}
& \ProjectionGain{0.903}{0.292} \\
UniTouch ViT-L/14$^{\mathrm{R}}$
& \textbf{12}
& \ReadoutLoss{0.560}{1.000}
& \ProjectionGain{0.904}{0.308} \\
AnyTouch ViT-L/14$^{\mathrm{R}}$
& \textbf{10}
& \ReadoutLoss{0.655}{0.307}
& \ProjectionGain{0.930}{0.708} \\
T3-Large$^{\mathrm{R}}$
& \textbf{12}
& \ReadoutLoss{0.566}{0.956}
& \ProjectionGain{0.902}{0.277} \\
\midrule
\multicolumn{4}{@{}l@{}}{$\bullet$ \textit{Image/video-pretrained controls}} \\
Image DINOv2 ViT-B/14$^{\mathrm{D}}$
& \textbf{8}
& \ReadoutLoss{0.692}{0.036}
& \ProjectionGain{0.925}{0.631} \\
Image MAE ViT-B/16$^{\mathrm{D}}$
& \textbf{9}
& \ReadoutLoss{0.649}{0.350}
& \ProjectionGain{0.936}{0.800} \\
Image I-JEPA ViT-H/14$^{\mathrm{D}}$
& \RankSilver{2}
& \ReadoutGain{0.699}{0.015}
& \ProjectionGain{0.947}{0.969} \\
V-JEPA~1 ViT-L/16$^{\mathrm{D}}$
& \textbf{5}
& \ReadoutLoss{0.683}{0.102}
& \ProjectionGain{0.943}{0.908} \\
\bottomrule
\end{tabular}

\endgroup
\endgroup

\end{table}
\vspace{-2mm}

\subsection{Object Properties}
\label{sec:results_properties}
We first examine how well models encode object properties through mass estimation and material recognition.

\textbf{Mass and Material from Vision.}
All sixteen visual models expose physical properties, but accessibility varies substantially (Table~\ref{tab:properties}).
Mass errors span 0.71--1.34 bits, well below the 3.42-bit constant baseline, while seen-material accuracy ranges from 0.533 to 0.840 against chance at 0.500.
Thus, mass is consistently accessible, whereas material discrimination ranges from near chance to substantially above it.
DINOv3, SAM3, Qwen3-VL, and SigLIP~2 lead overall, generally outperforming reconstruction and generative models.
Mass generalizes more consistently across categories, retaining 61-85\% of its baseline-relative gain, whereas the leading eight models retain only 41-63\% of their material gain under material holdout.
VGGT leads held-out material discrimination at 0.690, showing that strong property readout does not ensure comparable transfer to unseen materials.

\textbf{Material from Touch and Sound.}
Models support strong tactile material discrimination, but generic visual encoders rival tactile-specific models (Table~\ref{tab:properties_tactile}).
With learned linear projections, SPARSH-MAE leads at 0.949 AUROC, closely followed by I-JEPA (0.947) and V-JEPA~1 (0.943).
Thus, tactile-specific pretraining offers no consistent advantage on background-subtracted inputs.
However, the pixel baseline already reaches 0.884, and most encoders' gains shrink under cosine comparison, indicating that strong performance also depends on the comparison function.
Audio encoders likewise show modest improvements over random features: the best mean AUROC is 0.736 versus 0.704 for random-weight BEATs.
Full audio results and additional property readouts appear in Appendix~\ref{app:results_properties}.

\begin{table*}[!t]
\centering
\caption{
\textbf{Physical states and parameters on Genesis.}
Test $R^2$ ($\uparrow$) is averaged over three grouped splits.
Positions refer to the last observed frame; other states are window means. Parameters are constant per trajectory; gravity denotes free-fall vertical acceleration.
Lateral/depth/vertical indicate world-coordinate left-right/near-far/upward axes in the reference view.
Columns follow mean rank over all 11 targets; group headers give within-group ranks.
Tied scores receive average ranks; tied models share ranks.
Bold marks target bests; medals identify each group's top three.
Scenarios and remaining targets:
Appendix~\ref{app:results_states}.
}
\label{tab:dynamics}
\vspace{-2mm}

\begingroup
\footnotesize
\setlength{\tabcolsep}{2pt}
\renewcommand{\arraystretch}{0.88}
\setlength{\aboverulesep}{0.6pt}
\setlength{\belowrulesep}{0.6pt}

\definecolor{RankGoldC}{RGB}{245,195,50}
\definecolor{RankSilverC}{RGB}{190,190,195}
\definecolor{RankBronzeC}{RGB}{200,130,80}

\providecommand{\MedalIcon}[2]{}
\renewcommand{\MedalIcon}[2]{%
  \begin{tikzpicture}[baseline=-0.6ex, x=1ex, y=1ex]
    \fill[red!70!black]
      (-0.75,0.45) -- (-0.4,1.75) -- (0.1,1.0) -- cycle;
    \fill[blue!60!black]
      (0.75,0.45) -- (0.4,1.75) -- (-0.1,1.0) -- cycle;
    \fill[#1] (0,0) circle (0.9);
    \draw[#1!55!black, line width=0.3pt]
      (0,0) circle (0.9);
    \node[
      font=\bfseries\scriptsize,
      text=#1!30!black,
      inner sep=0pt
    ] at (0,0.02) {#2};
  \end{tikzpicture}%
}

\providecommand{\DynParam}[1]{}
\renewcommand{\DynParam}[1]{\textit{#1}}

\providecommand{\DynHead}[1]{}
\renewcommand{\DynHead}[1]{{\scriptsize\textbf{#1}}}
\providecommand{\DynSize}[1]{}
\renewcommand{\DynSize}[1]{{\tiny #1}}

\providecommand{\DynTop}[1]{}
\renewcommand{\DynTop}[1]{%
  \multicolumn{1}{%
    >{\columncolor{black!12}%
      [\tabcolsep][\dimexpr\tabcolsep+0.4pt\relax]}c%
  }{\textbf{#1}}%
}

\providecommand{\DynGroup}[2]{}
\renewcommand{\DynGroup}[2]{%
  \multicolumn{1}{@{}>{\columncolor{black!6}[0pt][\dimexpr\tabcolsep+0.4pt\relax]}l}{{\scriptsize\textit{#1}}} & #2 \\%
}
\providecommand{\DynRank}[1]{}
\renewcommand{\DynRank}[1]{%
  \multicolumn{1}{%
    >{\columncolor{black!6}%
      [\tabcolsep][\dimexpr\tabcolsep+0.4pt\relax]}c%
  }{#1}%
}

\providecommand{\DynRankLast}[1]{}
\renewcommand{\DynRankLast}[1]{%
  \multicolumn{1}{>{\columncolor{black!6}[\tabcolsep][0pt]}c@{}}{#1}%
}

\providecommand{\DynSep}{}
\renewcommand{\DynSep}{%
  \arrayrulecolor{black!25}%
  \cmidrule[0.3pt]{1-11}%
  \arrayrulecolor{black}%
}

\begin{adjustbox}{max width=\textwidth}
\begin{tabularx}{\dimexpr\textwidth+36pt\relax}{
  @{}
  >{\raggedright\arraybackslash}X
  *{10}{c}
  @{}
}
\toprule

\multicolumn{1}{
  @{}>{\columncolor{black!12}[0pt][\dimexpr\tabcolsep+0.4pt\relax]}l
}{\textbf{Target}}
& \DynTop{\DynHead{WoW-1~\DynSize{1.3B}}}
& \DynTop{\DynHead{Cosmos-2.5~\DynSize{2B}}}
& \DynTop{\DynHead{MiniMax-H3}}
& \DynTop{\DynHead{V-JEPA-2~\DynSize{g (256)}}}
& \DynTop{\DynHead{VideoMAEv2~\DynSize{g}}}
& \DynTop{\DynHead{VGGT~\DynSize{1B}}}
& \DynTop{\DynHead{SAM3}}
& \DynTop{\DynHead{Qwen3-VL~\DynSize{8B}}}
& \DynTop{\DynHead{MoGe-2~\DynSize{L}}}
& \multicolumn{1}{
  >{\columncolor{black!12}[\tabcolsep][0pt]}c@{}
}{\DynHead{DINOv3\DynSize{L/16}}} \\

\midrule
\DynGroup{$\bullet$ Physical states}{%
\DynRank{\MedalIcon{RankGoldC}{1}} &
\DynRank{\MedalIcon{RankSilverC}{2}} &
\DynRank{\textbf{5}} &
\DynRank{\textbf{4}} &
\DynRank{\textbf{6}} &
\DynRank{\MedalIcon{RankBronzeC}{3}} &
\DynRank{\textbf{7}} &
\DynRank{\textbf{10}} &
\DynRank{\textbf{8}} &
\DynRankLast{\textbf{9}}}

Position, lateral
& 0.986 & 0.986 & 0.985 & \textbf{0.987} & 0.985
& 0.984 & 0.982 & 0.979 & 0.979 & 0.973 \\

Position, depth
& 0.950 & 0.947 & 0.942 & 0.942 & 0.934
& \textbf{0.974} & 0.943 & 0.919 & 0.940 & 0.938 \\

Velocity, lateral
& \textbf{0.874} & 0.835 & 0.825 & 0.826 & 0.804
& 0.314 & 0.270 & 0.101 & 0.079 & 0.092 \\

Velocity, depth
& 0.419 & 0.385 & 0.396 & 0.307 & 0.301
& \textbf{0.726} & 0.285 & $-0.091$ & 0.388 & 0.309 \\

Accel., depth
& $-0.055$ & 0.409 & $-0.690$ & $-0.665$ & $-0.513$
& \textbf{0.702} & $-0.006$ & $-0.727$ & 0.148 & $-0.323$ \\

Angular speed
& \textbf{0.999} & 0.998 & 0.997 & 0.998 & 0.998
& 0.054 & 0.113 & 0.998 & 0.088 & 0.100 \\

\DynGroup{$\bullet$ Dynamical parameters}{%
\DynRank{\MedalIcon{RankSilverC}{2}} &
\DynRank{\MedalIcon{RankGoldC}{1}} &
\DynRank{\MedalIcon{RankBronzeC}{3}} &
\DynRank{\textbf{4}} &
\DynRank{\textbf{5}} &
\DynRank{\textbf{8}} &
\DynRank{\textbf{7}} &
\DynRank{\textbf{6}} &
\DynRank{\textbf{8}} &
\DynRankLast{\textbf{10}}}

{Gravity}
& \textbf{0.998} & \textbf{0.998} & 0.997 & 0.987 & 0.986
& 0.916 & 0.915 & 0.983 & 0.969 & 0.924 \\

{Friction coefficient}
& 0.992 & 0.996 & \textbf{0.997} & 0.970 & 0.959
& 0.937 & 0.952 & 0.967 & 0.931 & 0.923 \\

{Applied force}
& 0.953 & \textbf{0.957} & 0.953 & 0.935 & 0.935
& 0.758 & 0.820 & 0.897 & 0.799 & 0.687 \\

{Mass ($\log_{10}$)}
& 0.980 & \textbf{0.982} & 0.977 & 0.966 & 0.975
& 0.710 & 0.677 & 0.931 & 0.509 & 0.593 \\

{Rotational damping}
& \textbf{0.996} & 0.989 & 0.974 & 0.978 & 0.976
& 0.024 & 0.077 & 0.928 & 0.063 & 0.076 \\

\bottomrule
\end{tabularx}
\end{adjustbox}

\endgroup
\vspace{-3mm}
\end{table*}

\begin{figure*}[!htbp]
\centering
\includegraphics[width=0.99\textwidth]{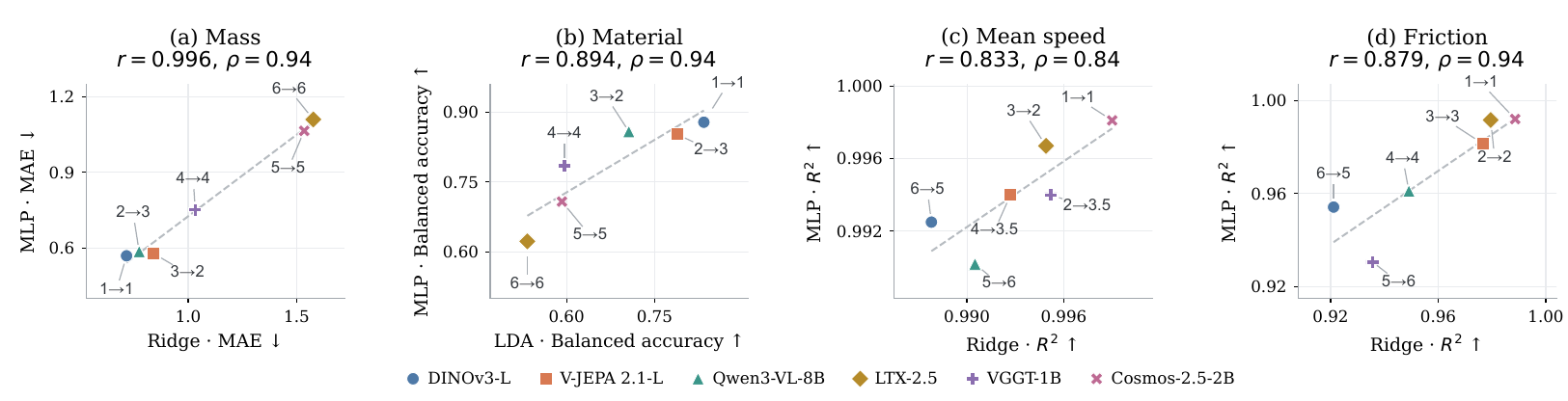}
\vspace{-3mm}
\caption{
\textbf{Score and rank agreement between linear and MLP readouts.}
Each point represents a model using identical frozen final-block features and splits for both readouts.
Axes show linear (Ridge or LDA) and MLP scores; annotations show linear-to-MLP ranks.
Pearson $r$ measures score correlation and Spearman $\rho$ rank agreement; ties receive average ranks.
Dashed lines are least-squares fits.
Task settings and scores appear in Appendix~\ref{app:results_readout_factors}.
}
\label{fig:probing_techniques_scatter}
\vspace{-4mm}
\end{figure*}

\subsection{Physical States and Dynamical Factors}
\label{sec:results_states_dynamics}

We assess the accessibility of motion states and dynamical factors in Table~\ref{tab:dynamics}. Appendix~\ref{app:results_states} reports all targets.

\textbf{Position and Motion.}
All ten models localize accurately ($R^2>$0.97 laterally, $>$0.91 in depth), but differ sharply in motion recovery.
Temporal models additionally expose lateral velocity (0.80-0.87) and angular speed ($>$0.99), whereas DINOv3, SAM3, MoGe-2, and VGGT remain below 0.32 and 0.12 on these targets.
Qwen3-VL recovers angular speed (0.998) but little lateral velocity (0.101), further separating localization from access to specific motion quantities.
Depth motion reverses this advantage: temporal models reach only 0.30-0.42 on depth velocity and mostly negative depth-acceleration scores, while VGGT leads at 0.726 and 0.702 despite weak lateral and rotational readouts.
Thus, accurate localization does not ensure motion accessibility, and no model combines strong lateral, rotational, and depth-motion recovery.

\textbf{Dynamical Factors.}
Parameter recovery is consistently strong in temporal models: all five exceed $R^2$=0.93 on every reported parameter, led by Cosmos, WoW-1, and MiniMax-H3.
Qwen3-VL achieves strong parameter readouts ($R^2$=0.897-0.983) despite weak velocity recovery.
Yet parameter accessibility need not imply temporal reliance: DINOv3, SAM3, and MoGe-2 recover gravity and friction above 0.91 but rotational damping below 0.08.
State and parameter rankings also differ: VGGT ranks third for states but eighth for parameters, whereas Qwen3-VL ranks tenth and sixth.
Strong state recovery therefore does not ensure equally strong parameter recovery.

\begin{figure*}[!htbp]
\centering
\includegraphics[width=0.99\textwidth]{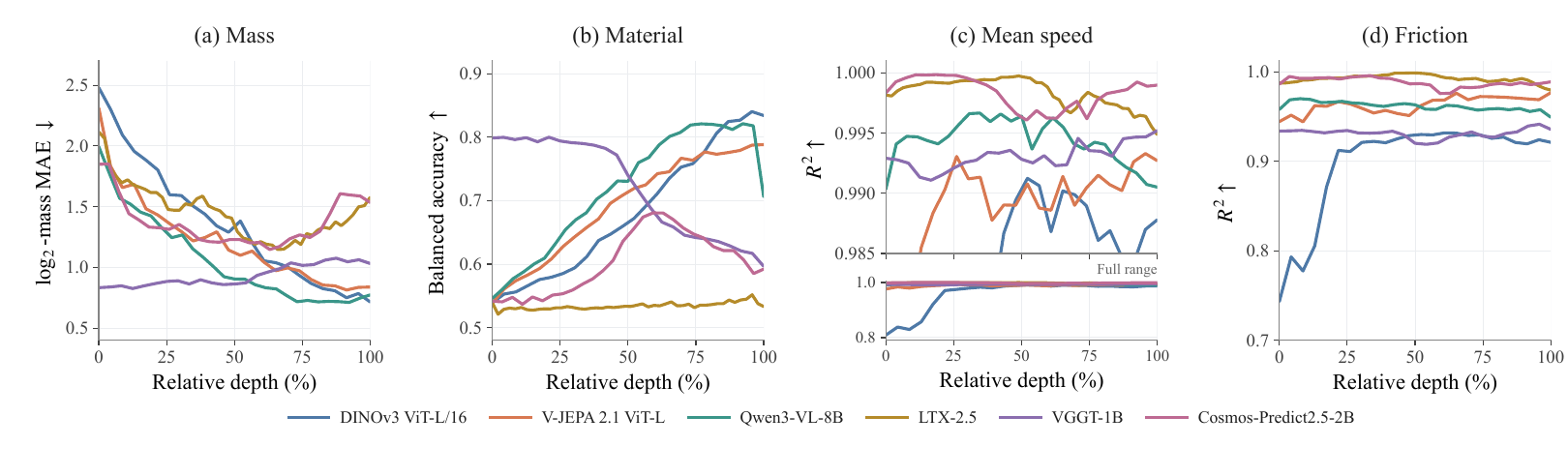}
\vspace{-6mm}
\caption{
\textbf{Layer-wise physical readouts across six model families.}
Mass and material use ABO random-split $\log_2$-mass MAE and PACO seen-material balanced accuracy, respectively.
Mean speed and friction use test $R^2$ averaged over three splits of the same Genesis friction trajectories.
Depth is normalized by the final layer. Mean speed is shown at zoomed and full ranges.
}
\label{fig:model_layers}
\vspace{-3mm}
\end{figure*}

\begin{figure*}[!htbp]
\centering
\includegraphics[width=0.99\textwidth]{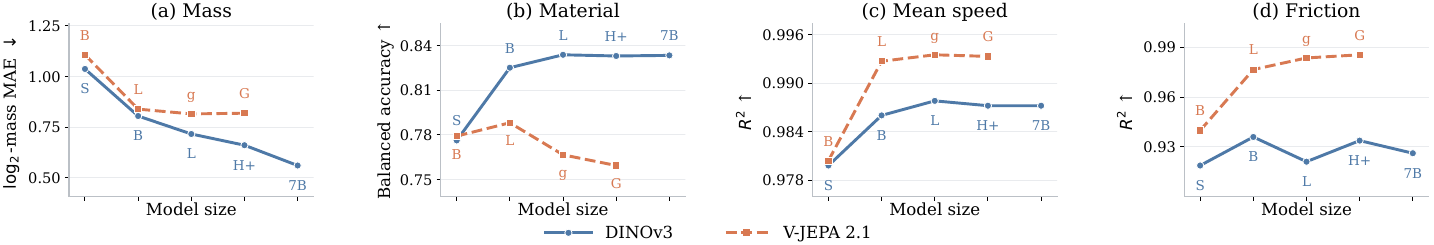}
\vspace{-2mm}
\caption{
\textbf{The impact of model size.}
Mass and material use ABO random-split $\log_2$-mass MAE
and PACO seen-material balanced accuracy, respectively.
Mean speed and friction use test $R^2$ averaged over
three splits of the same Genesis friction trajectories.
Point labels denote backbone sizes; horizontal positions
indicate size order within each family.
}
\label{fig:model_size}
\end{figure*}

\subsection{Accessibility Across Layers and Scales}
\label{sec:results_probing}

We test the sensitivity of model comparisons to readout type, layer, and backbone size.

\textbf{The Impact of Probing Techniques.}
Fig.~\ref{fig:probing_techniques_scatter} compares ridge or LDA readouts with MLPs on identical final-block features of six models (scores in Appendix~\ref{app:results_readout_factors}).
Despite different gains,  model rankings remain largely consistent between linear and MLP readouts, with Spearman correlations of
0.84-0.94 across the four targets (Fig.~\ref{fig:probing_techniques_scatter}).
We therefore use linear probes by default to keep readout capacity limited and model comparisons simple.

\textbf{The Impact of Model Layer.}
Deeper layers do not uniformly improve physical readouts (Fig.~\ref{fig:model_layers}).
Mass favors deeper layers in DINOv3, V-JEPA~2.1, and Qwen3-VL, but intermediate layers in LTX-2.5 and Cosmos.
Material peaks near the output in DINOv3, before the final-block drop in Qwen3-VL, and at the earliest measured layer in VGGT.
Mean speed and friction are accessible early and vary little thereafter, except for DINOv3's initial improvement.
Final-layer evaluation can therefore miss stronger object-property readouts at earlier layers.

\textbf{The Impact of Model Size.}
Increasing model size improves only some physical readouts (Fig.~\ref{fig:model_size}; MLP results in
Appendix Fig.~\ref{fig:model_size_full}).
DINOv3 shows sustained gains on mass, roughly halving error from ViT-S to 7B, but material and mean-speed readouts plateau around ViT-L, while friction fluctuates.
V-JEPA~2.1 improves mean-speed and friction readouts before saturation at larger sizes.
However, its mass gains largely stop at ViT-L, and material accuracy declines thereafter.
Thus, larger backbones do not uniformly expose more physical information: gains persist for selected targets, while others saturate or deteriorate.

\begin{figure*}[!htbp]
\centering
\includegraphics[width=0.99\textwidth]{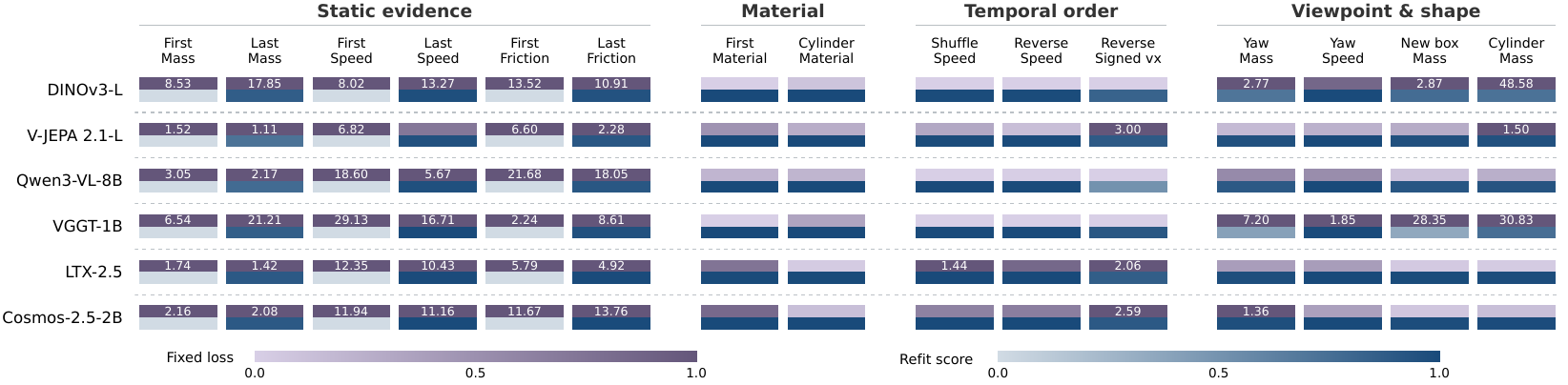}
\vspace{-2mm}
\caption{
\textbf{Physical readouts under observation changes.}
Upper strips show fixed-readout loss (Original minus Fixed);
lower strips show Refit scores.
Fixed preserves the original pipeline; Refit retrains and reselects configurations using changed-condition training and validation data.
MLP scores are averaged over three grouped splits, using balanced accuracy for material (chance $1/6$) and $R^2$ otherwise.
Color scales are clipped to $[0,1]$; values above 1 are annotated.
Yaw denotes a $35^\circ$ camera shift; reversal preserves original trajectory labels.
Full scores and protocols: Appendices~\ref{app:results_controls} and~\ref{app:input_controls}.
}
\label{fig:temporal_controls}
\vspace{-4mm}
\end{figure*}

\begin{takeawaybox}[Physical Information Accessibility]
\begin{compactitem}
    \item Models broadly encode object properties, with pixel-generative models lagging behind.

    \item Models expose position and parameters more readily than velocity.

\end{compactitem}
\end{takeawaybox}

\section{Which Cues Do Physical Readouts Use?}
\label{sec:results_factors}
We compare static and temporal inputs and vary objects
and viewpoints, evaluating both fixed and refitted readouts.

\subsection{Temporal Cues}
\label{sec:factors_temporal}
As shown in Fig.~\ref{fig:temporal_controls}, models recover material from the first frame alone, but fail to recover mass, mean speed, or friction even after refitting.
With the last frame, however, they recover mean speed at $R^2$=0.951-0.995 and mass at 0.722-0.898.
Models therefore encode cues to these quantities in the visible outcomes of motion, without necessarily representing the full dynamics.
Their motion readouts nevertheless lack consistent temporal invariance.
Although reversal preserves mean speed, Cosmos's fixed score drops by 0.655, with similar degradation in LTX.
Refitting largely restores performance, showing that speed remains encoded but its readout depends on sequence order beyond what the target requires.
The stability of DINOv3 and VGGT under temporal reordering is consistent with frame averaging.

\subsection{Viewpoint, shape, and object identity}
\label{sec:factors_conditions}
\vspace{-1mm}
Viewpoint changes disrupt transfer more than recoverability: yaw shifts reduce every model's fixed mean-speed score, while refitting largely restores it.
Shape transfer reveals sharper model differences.
V-JEPA's mass score falls from 0.946 to -0.554 on cylinders but returns to 0.949 after refitting; LTX remains stable (0.973 to 0.940).
V-JEPA therefore retains recoverable mass information but lacks a shape-stable decoding relationship.
DINOv3 and VGGT already deteriorate on matched new-box trials, so their cylinder losses cannot be attributed solely to shape.
Together, these controls show that physical readouts have identifiable observational dependencies, but recoverability does not ensure transfer across conditions.
Full results and protocols appear in Appendix~\ref{app:results_controls} and Appendix~\ref{app:input_controls}.

\begin{takeawaybox}[Observational Evidence and Transfer]
\begin{compactitem}
    \item {Models recover mass, mean speed, and friction from final-frame cues alone.}
    \item {Models retain recoverable information even when fixed readouts fail to transfer.}
\end{compactitem}
\end{takeawaybox}

\section{Can Models Judge and Predict Events?}
\label{sec:results_events_future}

Beyond individual quantities, we assess event-level consistency and interaction recognition and prediction.

\begin{table}[!htbp]
\centering
\caption{
\textbf{Physical-event judgments and future-state readouts.}
OP/PC/STC/NP denote object permanence, property consistency, spatiotemporal continuity, and non-penetration.
Angular velocity and accumulated rotation are signed quantities.
\protect\colorbox{orange!32}{\textbf{Column best}} scores are highlighted.
}
\label{tab:events_future}
\vspace{-2mm}

\begingroup
\footnotesize
\setlength{\tabcolsep}{1.25pt}
\renewcommand{\arraystretch}{0.88}

\newcommand{\EFbest}[1]{%
  {\setlength{\fboxsep}{0.4pt}%
   \colorbox{orange!28}{\strut\textbf{#1}}}%
}

\providecommand{\DynSize}[1]{}
\renewcommand{\DynSize}[1]{{\tiny #1}}

\begin{tabularx}{\columnwidth}{
  @{}>{\raggedright\arraybackslash}p{0.18\columnwidth}
  *{4}{>{\centering\arraybackslash}p{0.065\columnwidth}}
  >{\centering\arraybackslash}p{0.085\columnwidth}
  >{\centering\arraybackslash}p{0.105\columnwidth}
  >{\centering\arraybackslash}p{0.145\columnwidth}
  >{\centering\arraybackslash}X@{}
}
\toprule

& \multicolumn{5}{c}{
    \scriptsize\textbf{Event judgments (AUROC $\uparrow$)}
  }
& \multicolumn{3}{c@{}}{
    \scriptsize\textbf{Future states ($R^2$ $\uparrow$)}
  } \\
\cmidrule(lr){2-6}
\cmidrule(l){7-9}

\rowcolor{gray!16}
\cellcolor{white}& \multicolumn{4}{>{\columncolor{gray!16}}c}{\textbf{IntPhys2}}
& \textbf{SSv2}
& \multicolumn{3}{>{\columncolor{gray!16}}c@{}}{\textbf{Genesis}} \\
\cmidrule(lr){2-5}
\cmidrule(lr){6-6}
\cmidrule(l){7-9}

\rowcolor{gray!16}
\textbf{Model}
& \textbf{OP}
& \textbf{PC}
& \textbf{STC}
& \textbf{NP}
& {\scriptsize\textbf{Collision}}
& {\scriptsize\textbf{Displacement}}
& {\scriptsize\textbf{Angular velocity}}
& {\scriptsize\textbf{Accumulated rotation}} \\
\midrule

DINOv3\DynSize{L/16}
& 0.492 & 0.487 & 0.522 & 0.518 & 0.856
& 0.535 & 0.058 & 0.104 \\

V-JEPA 2.1\DynSize{L}
& 0.707 & 0.714 & 0.700 & 0.547 & \EFbest{0.969}
& 0.896 & \EFbest{0.852} & 0.906 \\

\shortstack[l]{Qwen3-VL}\DynSize{8B}
& 0.504 & 0.516 & 0.513 & 0.540 & 0.815
& 0.881 & 0.471 & 0.583 \\

VGGT\DynSize{1B}
& 0.503 & 0.503 & 0.518 & 0.549 & 0.826
& 0.656 & 0.036 & 0.061 \\

LTX-2.5
& \EFbest{0.751} & 0.749 & \EFbest{0.770} & 0.552 & 0.904
& \EFbest{0.971} & 0.848 & 0.909 \\

\shortstack[l]{Cosmos-Predict2.5}\DynSize{2B}
& 0.747 & \EFbest{0.786} & 0.745 & \EFbest{0.585} & 0.886
& 0.962 & 0.846 & \EFbest{0.925} \\

\bottomrule
\end{tabularx}

\endgroup
\vspace{-2mm}
\end{table}

\subsection{Physical Consistency and Interaction}
\label{sec:results_judgment_prediction}

For IntPhys2, all six models use supervised possible/impossible classification readouts trained separately on frozen temporal features.
Each readout scores features concatenated with their preceding-step differences using a shared MLP, then applies log-sum-exp pooling over time and, where applicable, spatial cells (Appendix~\ref{app:readout_training}).
Strong object-property and position readouts do not consistently extend to physical-event judgments (Table~\ref{tab:events_future}).
DINOv3, Qwen3-VL, and VGGT remain near chance on IntPhys2 despite their strong property or geometry readouts.
V-JEPA~2.1, LTX, and Cosmos perform better on object permanence, property consistency, and spatiotemporal continuity (0.700-0.786), but struggle with non-penetration (0.547-0.585).
Collision recognition is more widely accessible: all six models achieve 0.815-0.969 AUROC on SSv2, led by V-JEPA~2.1.
Even models with near-chance consistency judgments recognize collisions, separating interaction recognition from sensitivity to physical violations.

\subsection{Future Prediction} 
\label{sec:results_future_states}
On Genesis, we train readouts on observed-prefix features to predict future displacement, signed angular velocity, and signed accumulated rotation.
Among the models in Table~\ref{tab:events_future}, LTX has the highest mean test score for displacement, V-JEPA~2.1 for angular velocity, and Cosmos for accumulated rotation. 
DINOv3, Qwen3-VL, and VGGT each score higher on displacement than on either rotational target.
These future targets also allow us to test how representation edits affect predictions in Section~\ref{sec:results_interventions}.

\begin{takeawaybox}[Physical Judgments and Future States]
\begin{compactitem}
    \item {LTX and Cosmos lead consistency judgments, but non-penetration remains near chance.}
    \item {The strongest readouts differ across future targets.}
\end{compactitem}
\end{takeawaybox}

\section{Is Decodable Information Used?}
\label{sec:results_interventions}
We test prediction dependence by deleting or exchanging variable-associated components in pooled features, keeping readouts and predictors fixed.
Effects are normalized against future-target edits
(Appendices~\ref{app:interventions} and~\ref{app:intervention_metrics}).

\begin{figure*}[!t]
    \centering
    \includegraphics[width=0.99\textwidth]{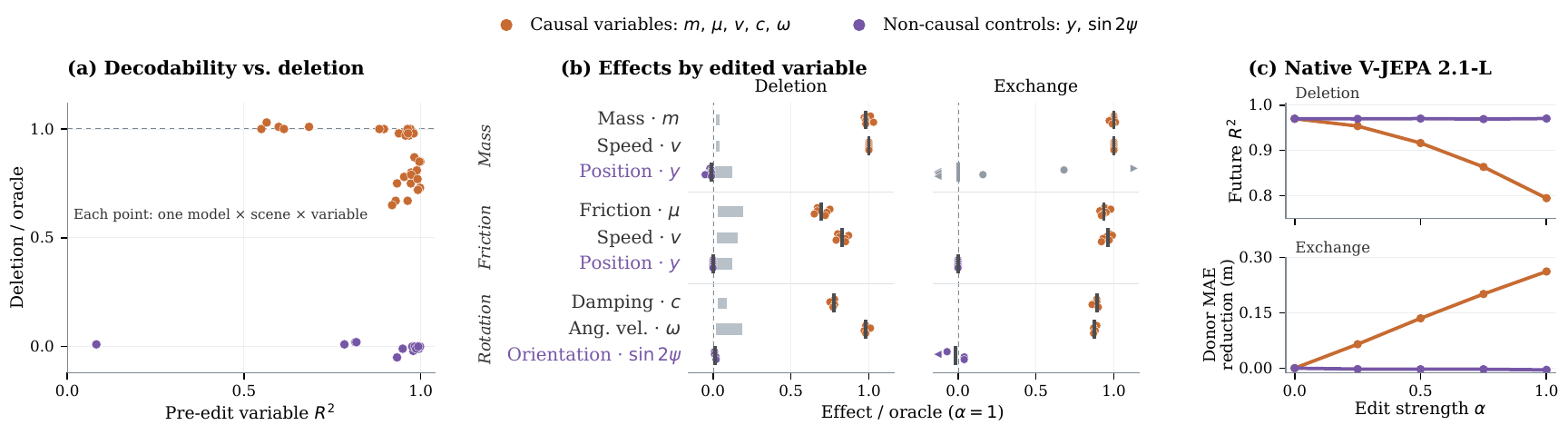}
    \vspace{-2mm}
    \caption{
        \textbf{Decodability versus prediction dependence.}
Orange/purple indicate physical variables/controls; all readouts remain fixed.
(a) Variable decodability versus oracle-normalized deletion effects across 48 eligible model--scene--variable combinations.
(b) Oracle-normalized deletion and exchange effects: dots denote models and ticks medians.
Gray segments span the two random-control medians; gray exchange points indicate near-zero oracles.
Triangles indicate clipping to $[-0.13,1.13]$.
(c) Context edits through frozen V-JEPA~2.1-L: future-displacement $R^2$ after deletion (top) and donor-target MAE reduction after exchange (bottom).
Positive reduction indicates movement toward the donor.
Results are averaged over three splits.
Eligibility and normalization: Appendix~\ref{app:intervention_metrics};
full scores: Appendix~\ref{app:results_interventions}.
    }
    \label{fig:deletion_friction}
    \vspace{-2mm}
\end{figure*}

\subsection{Dependence of Fixed Future Readouts}
\label{sec:results_fixed_readouts}

Across six models and three scenes (mass, friction, and rotation), we edit governing parameters and terminal speeds, with position or orientation as decodable controls.

\textbf{Decodability Does Not Determine Dependence.}
Parameter and speed deletion yields at least 64\% of the oracle performance drop, versus at most 2\% for controls (Fig.~\ref{fig:deletion_friction}(a)).
Strongly decodable position and orientation components barely affect prediction, whereas moderately decodable mass and speed components can produce the full oracle drop.
Decoding accuracy therefore does not determine predictive dependence.

\textbf{Specificity and Direction.}
Norm-matched random edits have smaller effects (Fig.~\ref{fig:deletion_friction}(b)).
Parameter and speed exchange moves predictions toward donor outcomes by 86-101\% of the exchange oracle, whereas control exchange has negligible directional effects.
Friction and terminal speed covary in the original friction trajectories, so these edits do not isolate their individual contributions.

\subsection{Interventions on Native Predictions}
\label{sec:results_native_predictions}

To test whether these effects extend beyond external readouts, we edit context tokens before the frozen V-JEPA~2.1 ViT-L predictor.
On friction trajectories, friction-associated deletion reduces future-displacement $R^2$ from 0.97 to 0.79, whereas position deletion changes it by less than 0.01 (Fig.~\ref{fig:deletion_friction}(c)).
Friction exchange moves predictions toward the donor with the correct sign in every pair, whereas position exchange produces little donor-directed change.
The same selective dependence therefore persists through the model's native prediction process.
Additional native interventions and before-and-after context readout scores are reported in Appendix~\ref{app:results_interventions}.

\begin{takeawaybox}[Representation Interventions]
\begin{compactitem}
     \item {Predictors rely on parameter and speed components despite strongly decodable controls.}
    \item {Parameter and speed exchange redirects predictions toward donor outcomes.}
    \item {Frozen V-JEPA~2.1 shows the same selective dependence on friction trajectories.}
\end{compactitem}
\end{takeawaybox}

\section{Conclusion}

We evaluated the physical information in foundation-model representations through probing, observation controls, and interventions.
Models broadly encode object properties and position but differ in motion recovery and event judgment and prediction.
Observation changes often break fixed readouts although the information remains recoverable, and prediction dependence follows a variable's causal role rather than its decodability, also through a frozen native predictor.
Probing accuracy alone thus overstates physical understanding: encoding, transfer, and use must be assessed separately.

\clearpage
{
    \small
    \bibliographystyle{plainnat}
    \bibliography{main}
}

\newpage
\appendix
\raggedbottom

\section{Open Challenges}
\label{app:open_challenges}

Our experiments highlight three open challenges in how foundation models represent and use physical information.

\paragraph{The Physical World Is Three-Dimensional.}
Gravity, friction, and other forces act in three-dimensional space.
To avoid collisions or catch moving objects, we need to judge whether they are approaching or receding.
A camera records only a two-dimensional projection of this world.
Motion along the line of sight must be inferred from projected cues such as changes in apparent size, occlusion, and perspective.
The same trajectory in the image can therefore correspond to very different motions in space.
Humans recover depth by combining binocular disparity, motion parallax, occlusion, and prior knowledge of object size.
A model that understands physics must likewise recover depth from the cues available to it.
It must know not only how an object moves in the image, but also how it moves in space.
Current models have not yet taken this step.
All evaluated models localize objects accurately, including along the depth axis.
Video models recover lateral motion well but are clearly weaker on depth velocity, and most of them cannot read depth acceleration at all (Sec.~\ref{sec:results_states_dynamics}).
Only the multi-view geometry model VGGT stands out on depth motion, while its lateral and rotational readouts are weak; the monocular geometry model MoGe-2 shows no such advantage.
Current video models thus seem to encode motion mainly in the image plane.
Depth-motion cues appear in a multi-view geometry model, and temporal cues live in video models.
No model we evaluated combines the two.
Recovering true three-dimensional dynamics from monocular video remains an open problem.

\paragraph{Making Physical Information Accessible: Scale Is Not Enough.}
Scaling has become a central strategy in foundation-model research.
Scaling laws show that language models improve smoothly with more parameters, data, and compute~\citep{kaplan2020scaling}.
Vision has followed the same path.
Self-supervised image encoders now reach billions of parameters and still have not saturated~\citep{simeoni2025dinov3,fan2025scaling}.
Video generators also keep growing.
Their increasing scale has encouraged the expectation that they could learn physical properties and become world simulators~\citep{videoworldsimulators2024}.
Other studies find that larger video models still struggle to discover basic physical laws~\citep{kang2024far}.
Our results show that gains depend on both network depth and the physical target.
Physical readout performance varies across layers.
Mass readouts in generative models peak at intermediate layers.
Material readouts peak at a shallow layer in a geometry model.
In a vision--language model, material readout performance drops at the final layer (Sec.~\ref{sec:results_probing}).
The benefits of model size also vary across physical targets.
In the DINOv3 family, mass readouts improve steadily with size, whereas V-JEPA~2.1 gains little on mass beyond ViT-L.
Material and motion readouts often plateau at medium model sizes, with some declining in larger models.
Pretraining objectives matter as well: discriminative and latent-predictive models expose object properties more readily than pixel generators (Sec.~\ref{sec:results_properties}).
These patterns raise two questions.
How is physical information distributed inside a model?
Which training objectives and architectures make this information easier to recover, independent of scale?

\paragraph{Information Is Entangled Across Tokens and Features.}
A model has a limited number of tokens and feature dimensions.
The physical quantities it must represent, and their combinations, are far more numerous.
A single token or feature direction therefore often carries several kinds of information.
Likewise, a single physical quantity may be spread across several tokens and dimensions.
Our deletion and exchange experiments use LEACE (LEAst-squares Concept Erasure)~\citep{belrose2023leace}.
Suppose we want to erase a physical quantity, such as the friction coefficient, from the features.
LEACE fits an affine transformation that removes the linear correlation between the features and that quantity.
The best linear readout under squared error then performs no better than a constant predictor.
LEACE selects the transformation that achieves this erasure with the smallest change to the features.
Deletion applies this transformation to the features.
Exchange replaces the removed component with its counterpart from another video, called the donor, and measures how the prediction changes.

Our experiments reveal two kinds of entanglement (Sec.~\ref{sec:results_interventions} and Appendix~\ref{app:results_interventions}).
The first comes from the observations.
In the original friction trajectories, friction and terminal speed covary, and deleting or exchanging either one produces nearly identical effects on the future readout.
This is consistent with the two quantities sharing the same components, and no linear erasure can separate them from such data.
The second comes from the representation itself.
When friction varies independently of speed, it becomes much less linearly accessible in the context tokens, and LEACE deletion barely reduces that accessibility.
Erasing the future target itself also leaves part of the future information readable from the context in the friction scenes.
LEACE is fitted per token class while the readout pools across tokens, so information carried by token combinations survives.
Both observations indicate that physical information is encoded nonlinearly or distributed across tokens, beyond what a linear erasure removes.
Several questions remain open.
How is physical information combined across tokens?
What does a single component carry under different analyses?
How can we locate and edit this information more precisely?

\makeatletter
\providecommand{\AppEdgeColor}[3]{%
  \gdef\CT@cell@color{%
    \CT@color{#1}%
    \@tempdimb=#2\relax
    \@tempdimc=#3\relax
    \global\let\CT@cell@color\relax}}
\makeatother

\section{Model Configurations and Input Processing}
\label{app:models}

This section specifies the evaluated components, visual input processing, and audio and tactile inputs for the models introduced in Sec.~\ref{sec:models}.

\subsection{Evaluated Components}
\label{app:components}

All models are evaluated with pretrained parameters frozen.
Table~\ref{tab:app_visual_models} lists the visual models, their feature locations, and the analyses in which they appear; Table~\ref{tab:app_audio_tactile_models} lists the audio and tactile models.
Qwen3-VL~\citep{bai2025qwen3} features are extracted from visual-block outputs before the merger, and generative and world-model features from intermediate denoising blocks.
Native evaluations use the existing Video Depth Anything~\citep{chen2025video} depth head and V-JEPA~2.1~\citep{mur2026v} predictor.

Object-property comparisons cover sixteen visual models (Table~\ref{tab:properties}), and Genesis~\citep{Genesis} state and parameter comparisons cover ten (Table~\ref{tab:dynamics}).
The readout, layer, observation-control, event, and intervention analyses use six models: DINOv3 ViT-L/16~\citep{simeoni2025dinov3}, V-JEPA~2.1 ViT-L, Qwen3-VL-8B, LTX-2.5~\citep{hacohen2025ltx2}, VGGT-1B~\citep{wang2025vggt}, and Cosmos-Predict2.5-2B~\citep{ali2025world}.
Fig.~\ref{fig:model_size} compares backbone sizes within the DINOv3 and V-JEPA~2.1 families.
The Genesis comparison in Table~\ref{tab:dynamics} uses V-JEPA~2 ViT-g~\citep{assran2025v} with 384-pixel inputs, where 256 denotes the pretraining resolution of this checkpoint.

\begin{table*}[!htbp]
\centering
\caption{
\textbf{Visual models and analysis coverage.}
Groups follow Sec.~\ref{sec:models}; all parameters remain frozen.
Prop.: ABO~\citep{collins2022abo} and PACO~\citep{ramanathan2023paco} object properties (Table~\ref{tab:properties}).
Genesis: physical states and parameters (Table~\ref{tab:dynamics}).
Six-model: readout, layer, observation-control, event, and intervention analyses.
Physion++~\citep{tung2023physion++}: mass and mean-speed readouts (Tables~\ref{tab:app_physion_mass} and~\ref{tab:app_physion_speed}).
DINOv2~\citep{oquab2023dinov2}, I-JEPA~\citep{assran2023self}, MAE ViT-B/16~\citep{he2022masked}, and V-JEPA~1~\citep{bardes2024revisiting} serve as controls on tactile inputs (Table~\ref{tab:app_audio_tactile_models}).
}
\label{tab:app_visual_models}
\vspace{-2mm}

\begingroup
\footnotesize
\setlength{\tabcolsep}{4pt}
\renewcommand{\arraystretch}{0.88}
\setlength{\aboverulesep}{0.6pt}
\setlength{\belowrulesep}{0.6pt}

\begin{tabularx}{\textwidth}{
    @{}
    >{\raggedright\arraybackslash}p{0.30\textwidth}
    >{\raggedright\arraybackslash}p{0.20\textwidth}
    cccc
    >{\raggedright\arraybackslash}X
    @{}
}
\toprule
\mbox{\textbf{Model}}
& \textbf{Feature location}
& \textbf{Prop.}
& \textbf{Genesis}
& \textbf{Six-model}
& \textbf{Physion++}
& \textbf{Other} \\
\midrule

\rowcolor{black!12}[\tabcolsep][\dimexpr\tabcolsep+0.4pt\relax]
\multicolumn{7}{@{}l@{}}{\AppEdgeColor{black!12}{0pt}{0pt}
    $\bullet$ \textit{Image foundation models}
} \\

DINOv3 ViT-L/16~\citep{simeoni2025dinov3}
& Transformer blocks
& $\checkmark$ & $\checkmark$ & $\checkmark$ &
& Scaling: ViT-S/16 to ViT-7B/16 \\

MAE ViT-L/16~\citep{he2022masked}
& Transformer blocks
& $\checkmark$ & & & & \\

SigLIP~2 Base (512)~\citep{tschannen2025siglip}
& Transformer blocks
& $\checkmark$ & & & & \\

\rowcolor{black!12}[\tabcolsep][\dimexpr\tabcolsep+0.4pt\relax]
\multicolumn{7}{@{}l@{}}{\AppEdgeColor{black!12}{0pt}{0pt}
    $\bullet$ \textit{Video foundation models}
} \\

V-JEPA~2 ViT-L~\citep{assran2025v}
& Encoder blocks
& & & & $\checkmark$ & \\

V-JEPA~2 ViT-g (256)~\citep{assran2025v}
& Encoder blocks
& & $\checkmark$ & & & \\

V-JEPA~2.1 ViT-L~\citep{mur2026v}
& Encoder blocks
& $\checkmark$ & & $\checkmark$ & $\checkmark$
& Scaling: ViT-B to ViT-G; native predictor \\

VideoMAEv2 ViT-g~\citep{wang2023videomae}
& Encoder blocks
& $\checkmark$ & $\checkmark$ & & $\checkmark$ & \\

VideoPrism Large~\citep{zhao2024videoprism}
& Encoder blocks
& $\checkmark$ & & & $\checkmark$ & \\

\rowcolor{black!12}[\tabcolsep][\dimexpr\tabcolsep+0.4pt\relax]
\multicolumn{7}{@{}l@{}}{\AppEdgeColor{black!12}{0pt}{0pt}
    $\bullet$ \textit{Generative models}
} \\

FLUX.1-schnell~\citep{bfl2024flux}
& Double- and single-stream blocks
& $\checkmark$ & & & & \\

MiniMax-H3~\citep{minimax2026h3}
& Transformer blocks (video tokens)
& $\checkmark$ & $\checkmark$ & & & \\

LTX-2.5~\citep{hacohen2025ltx2}
& Video-branch Transformer blocks
& $\checkmark$ & & $\checkmark$ & & \\

\rowcolor{black!12}[\tabcolsep][\dimexpr\tabcolsep+0.4pt\relax]
\multicolumn{7}{@{}l@{}}{\AppEdgeColor{black!12}{0pt}{0pt}
    $\bullet$ \textit{World models}
} \\

WoW-1-Wan-1.3B~\citep{chi2025wow}
& Denoising Transformer blocks
& $\checkmark$ & $\checkmark$ & & & \\

Cosmos-Predict2.5-2B~\citep{ali2025world}
& Denoising Transformer blocks
& $\checkmark$ & $\checkmark$ & $\checkmark$ & & \\

\rowcolor{black!12}[\tabcolsep][\dimexpr\tabcolsep+0.4pt\relax]
\multicolumn{7}{@{}l@{}}{\AppEdgeColor{black!12}{0pt}{0pt}
    $\bullet$ \textit{Vision-language models}
} \\

Qwen3-VL-8B (visual)~\citep{bai2025qwen3}
& Visual blocks before the merger
& $\checkmark$ & $\checkmark$ & $\checkmark$ & $\checkmark$ & \\

\rowcolor{black!12}[\tabcolsep][\dimexpr\tabcolsep+0.4pt\relax]
\multicolumn{7}{@{}l@{}}{\AppEdgeColor{black!12}{0pt}{0pt}
    $\bullet$ \textit{Geometry and segmentation models}
} \\

Video Depth Anything-B~\citep{chen2025video}
& Temporal modules in the depth head
& $\checkmark$ & & & & Native depth \\

MoGe-2 ViT-L~\citep{wang2026moge}
& Encoder blocks
& $\checkmark$ & $\checkmark$ & & & \\

VGGT-1B~\citep{wang2025vggt}
& Encoder output; aggregator layers
& $\checkmark$ & $\checkmark$ & $\checkmark$ & & \\

SAM3~\citep{carion2026sam}
& Vision-backbone blocks
& $\checkmark$ & $\checkmark$ & & & \\

\bottomrule
\end{tabularx}

\endgroup
\vspace{-2mm}
\end{table*}

\subsection{Visual Input Settings}
\label{app:visual_inputs}

\paragraph{Single-Image Inputs.}
For object-property evaluation, each image is centered on a square white canvas with its aspect ratio preserved and then resized; the object mask is transformed identically to provide pooling weights.
DINOv3 and MAE use 256-pixel inputs for ABO mass and 512-pixel inputs for material recognition, and SigLIP~2 Base uses its fixed 512-pixel input for both.
MoGe-2 uses 252-pixel inputs for ABO mass and 504-pixel inputs for material recognition; Video Depth Anything uses 504 pixels, VGGT 518 pixels, and SAM3 1008 pixels for both.
FLUX.1-schnell, WoW-1-Wan, and Cosmos-Predict2.5 use 256-pixel inputs for ABO mass and 512-pixel inputs for material recognition.
For PACO, VideoMAEv2 ViT-g uses 448-pixel inputs, VideoPrism Large uses 576 pixels, and LTX-2.5 and MiniMax-H3 use 512 pixels.
V-JEPA~2.1 and Qwen3-VL use their single-image paths, VideoMAEv2 and VideoPrism receive repeated images, and Video Depth Anything receives a length-one sequence.

\vspace{-2mm}
\paragraph{Object-Masked Pooling.}
Let $h_j$ denote the feature at grid cell $j$ and $a_j\in[0,1]$ the fraction of that cell covered by the object mask.
Mass features use coverage-weighted pooling:
\begin{equation}
h_{\mathrm{mass}}
=
\frac{\sum_j a_j h_j}{\sum_j a_j}.
\label{eq:app_mass_pool}
\end{equation}
Material features average the cells with $a_j\geq0.5$.
At a 512-pixel input, LTX-2.5 and MiniMax-H3 produce $16\times16$ feature grids, whereas VideoMAEv2 and VideoPrism produce $32\times32$ grids at their PACO input sizes.
For some instances, the maximum cell coverage falls below 0.5, particularly on the coarser grids.
To keep the PACO instance set shared across models, these instances use the cell with the most extensive positive coverage, averaging tied cells.

\vspace{-4mm}
\paragraph{Video Features.}
Image encoders and VGGT process frames independently, whereas video encoders process each observed clip jointly; Qwen3-VL packs adjacent frames into one temporal step.
VGGT aggregator-layer features concatenate the frame-attention and global-attention outputs.
In the Genesis observation-control experiments, DINOv3 and VGGT average pooled frame features over time.
On IntPhys2~\citep{bordes2025intphys}, each complete clip is uniformly sampled to a shared 65-frame cache.
DINOv3 and VGGT retain frame-wise features from indices $0,2,\ldots,62$, yielding 32 temporal positions for temporal scoring and aggregation (Appendix~\ref{app:readout_training}).
V-JEPA~2.1 and Qwen3-VL use the first 64 frames, and LTX-2.5 and Cosmos-Predict2.5 use all 65 frames.
For LTX-2.5 and Cosmos-Predict2.5, the IntPhys2 configuration search includes noise strengths $\sigma\in\{0,0.255,0.671\}$, selected within the outer training partition.
Genesis inputs generally use 384-pixel frames.
MoGe-2 uses 378 pixels, and VideoMAEv2 ViT-g uses 392 pixels; VGGT and SAM3 upsample the frames to 518 and 1008 pixels, respectively.
Video Depth Anything reflection-pads the 384-pixel frames to 392 pixels, and VideoPrism pads them to 396 pixels.
Observation windows and frame indices for each analysis are specified in Appendix~\ref{app:input_controls}.

\paragraph{Generative Feature Extraction.}
For flow-based models, the encoded visual latent $z_0$ is perturbed as
\begin{equation}
z_{\sigma}
=
(1-\sigma)z_0+\sigma\epsilon,
\qquad
\epsilon\sim\mathcal{N}(0,I),
\label{eq:app_noise}
\end{equation}
where $\sigma$ is the noise strength and $I$ is the identity matrix.
For mass, configurations are selected from five candidate noise strengths, $\sigma\in\{0,0.150,0.255,0.420,0.671\}$.
These levels are determined by signal-to-noise-ratio matching to a reference DiT noise schedule; noise strength and feature layer are jointly selected by validation performance.
Material recognition excludes $0.671$ from this grid.
Nonzero-noise features average four noise realizations (seeds 1000--1003), whereas zero noise uses a single forward pass.
Text conditioning is empty for all text-conditioned generators.

LTX-2.5 features are extracted from its video branch; a 33-frame, 384-pixel input yields five latent frames on a $12\times12$ spatial grid.
For MiniMax-H3, a 33-frame input is padded to 39 frames by repeating the last frame, and latent positions consisting entirely of padding are removed.
Only the video tokens of its packed sequence are retained, and the audio stream uses a fixed noise sample.
WoW-1-Wan uses no image conditioning: the conditioning mask is zero, and the conditioning latent is a fixed, image-independent latent obtained by encoding an all-black video.
Cosmos-Predict2.5 uses the post-trained checkpoint in Text2World mode without conditioning frames.

\subsection{Audio and Tactile Inputs}
\label{app:audio_tactile_inputs}

Table~\ref{tab:app_audio_tactile_models} lists the audio and tactile feature extractors used in these analyses.
The audio encoders comprise BEATs~\citep{chen2022beats}, AudioMAE~\citep{huang2022masked}, AST~\citep{gong2021ast}, Whisper~\citep{radford2023robust}, and Qwen2.5-Omni~\citep{xu2025qwen25omni}.
The tactile encoders comprise SPARSH~\citep{higuera2024sparsh}, TVL~\citep{fu2024touch}, UniTouch~\citep{yang2024binding}, AnyTouch~\citep{feng2025anytouch}, and T3~\citep{zhao2024transferable}.

\begin{table*}[!t]
\centering
\caption{
\textbf{Audio and tactile feature extractors.}
The Dimension column gives the number of features in each input vector.
All audio encoders receive the same two-second RealImpact~\citep{clarke2023realimpact} clip; token counts give the mean/onset pooling regions.
Tactile rows use final-layer patch-token averages by default; SPARSH inputs are background-subtracted.
}
\label{tab:app_audio_tactile_models}
\vspace{-2mm}

\begingroup
\footnotesize
\setlength{\tabcolsep}{4pt}
\renewcommand{\arraystretch}{0.88}
\setlength{\aboverulesep}{0.6pt}
\setlength{\belowrulesep}{0.6pt}

\begin{tabularx}{\textwidth}{
    @{}
    >{\raggedright\arraybackslash}p{0.25\textwidth}
    l
    >{\raggedright\arraybackslash}p{0.13\textwidth}
    >{\raggedright\arraybackslash}X
    @{}
}
\toprule
\textbf{Model}
& \textbf{Dimension}
& \textbf{Layers}
& \textbf{Input settings} \\
\midrule

\rowcolor{black!12}[\tabcolsep][\dimexpr\tabcolsep+0.4pt\relax]
\multicolumn{4}{@{}l@{}}{\AppEdgeColor{black!12}{0pt}{0pt}
    $\bullet$ \textit{Audio encoders}
} \\

BEATs
& 768 & 4, 8, 12
& Kaldi filter bank; 96/24 tokens. \\

AudioMAE
& 768 & 4, 8, 12
& Filter bank padded to 1,024 frames; 96/24 tokens. \\

AST
& 768 & 4, 8, 12
& Filter bank padded to 1,024 frames; 228/48 tokens. \\

Whisper-large-v3
& 1280 & 8, 16, 24, 32
& Log-mel with 30-s padding; 100/25 tokens. \\

Qwen2.5-Omni (audio)
& 1280 & 8, 16, 24, 32
& Log-mel with 200 valid frames; 100/25 tokens. \\

Random BEATs
& 768 & 4, 8, 12
& BEATs input and architecture; random initialization (seed 0). \\

\rowcolor{black!12}[\tabcolsep][\dimexpr\tabcolsep+0.4pt\relax]
\multicolumn{4}{@{}l@{}}{\AppEdgeColor{black!12}{0pt}{0pt}
    $\bullet$ \textit{Tactile encoders}
} \\

SPARSH-DINO ViT-S
& 384 & Final
& Two frames concatenated into six channels; $224\times224$. \\

SPARSH-DINO ViT-B
& 768 & Final
& Two frames concatenated into six channels; $224\times224$. \\

SPARSH-DINOv2 ViT-B
& 768 & Final
& Two frames concatenated into six channels; $224\times224$. \\

SPARSH-MAE ViT-B
& 768 & Final
& Two frames concatenated into six channels; $224\times224$. \\

SPARSH-IJEPA ViT-B
& 768 & Final
& Two frames concatenated into six channels; $224\times224$. \\

SPARSH-VJEPA ViT-B
& 768 & Final
& Four-frame clip; $320\times240$. \\

TVL ViT-B
& 768 & Final
& Single image; raw, background-subtracted, and rotated inputs. \\

UniTouch ViT-L/14
& 1024 & Final
& Single image; CLIP preprocessing. \\

AnyTouch ViT-L/14
& 768 & Final
& Single image; $224\times224$ with a DIGIT sensor token. \\

T3-Large
& 1024 & Final
& Single image; DIGIT encoder and trunk. \\

\rowcolor{black!12}[\tabcolsep][\dimexpr\tabcolsep+0.4pt\relax]
\multicolumn{4}{@{}l@{}}{\AppEdgeColor{black!12}{0pt}{0pt}
    $\bullet$ \textit{Image and video encoders on tactile inputs}
} \\

Image DINOv2 ViT-B/14
& 768 & Final
& Single image; $224\times224$; no register tokens. \\

Image MAE ViT-B/16
& 768 & Final
& Single image; $224\times224$; masking disabled. \\

Image I-JEPA ViT-H/14
& 1280 & Final
& Single image; $224\times224$. \\

V-JEPA~1 ViT-L/16
& 1024 & Final
& Single image repeated 16 times. \\

\rowcolor{black!12}[\tabcolsep][\dimexpr\tabcolsep+0.4pt\relax]
\multicolumn{4}{@{}l@{}}{\AppEdgeColor{black!12}{0pt}{0pt}
    $\bullet$ \textit{Tactile baselines}
} \\

Random SPARSH-DINO ViT-B
& 768 & Final
& SPARSH-DINO ViT-B input and architecture; random initialization (seed 0). \\

Pixel baseline
& 768 & --
& Two $32\times32$ grayscale frames; training-material PCA. \\

\bottomrule
\end{tabularx}

\endgroup
\vspace{-2mm}
\end{table*}

\paragraph{Audio Waveforms.}
All audio models receive the first two seconds of each 48-kHz RealImpact \texttt{hit0} recording, resampled from 96,000 samples to 32,000 samples at 16~kHz.
The raw-amplitude condition applies a common gain of $2.36\times10^{-4}$ to every segment, preserving relative recording amplitudes.
The peak-normalized condition instead rescales each segment independently so that its peak absolute amplitude equals 0.95 regardless of the recording level.

\paragraph{Audio Frontends.}
BEATs uses 128-bin Kaldi filter-bank features with a 25-ms window and a 10-ms frame shift.
Its waveform is multiplied by $2^{15}$, and filter-bank features $f$ are normalized as $(f-15.4166)/(2\times6.5558)$.
AudioMAE and AST use floating-point waveforms without this multiplier; their 198 valid filter-bank frames are padded to 1,024 frames and normalized as $(f+4.2677)/(2\times4.5690)$.
Whisper and Qwen2.5-Omni use 128-bin log-mel features with a 400-sample FFT and a 160-sample hop.
The frontend applies a $10^{-10}$ power floor, clips log-mel values $x$ below the segment maximum minus eight, and applies $(x+4)/4$.
Whisper retains its 30-second input padding.
Qwen2.5-Omni receives 200 valid mel frames and produces 100 encoder tokens; its shortened frontend padding retains the same frames as the official processor.

\paragraph{Audio Pooling.}
For the same encoder input, mean pooling covers the valid two-second token region and onset pooling covers approximately the first half second (token counts in Table~\ref{tab:app_audio_tactile_models}).
AudioMAE and AST prefix tokens are excluded.
Whisper features are taken before the final encoder normalization, and Qwen2.5-Omni features before its terminal pooling, normalization, and projection.

\paragraph{Tactile Frames.}
Each RCT~\citep{he2026rct} press is represented by the mean of vectors extracted from frames 1, 5, 9, 12, and 16 (one-based indexing).
The image-based SPARSH models concatenate the current frame with the frame two steps earlier, after subtracting the same sensor's non-contact background.
SPARSH-VJEPA uses four-frame clips under the same background subtraction.
UniTouch uses its CLIP preprocessing; AnyTouch resizes to 224 pixels and uses ImageNet normalization; T3 resizes to 256 pixels, center-crops to 224 pixels, and uses its RCT pixel normalization.
The image-pretrained controls use $224\times224$ inputs, and the V-JEPA~1 control repeats the current image 16 times.

\paragraph{Tactile Pooling and Baselines.}
Tactile features default to patch-token averages; additional comparisons use the available CLS, register, or output-head features.
The register representations of SPARSH-IJEPA and SPARSH-VJEPA are untrained during pretraining and are excluded.
The pixel baseline concatenates two background-subtracted $32\times32$ grayscale images and fits PCA to 768 dimensions using training materials only.

\section{Datasets, Targets, and Splits}
\label{app:datasets}

This section describes the datasets, physical targets, and data partitions summarized in Table~\ref{tab:datasets_tasks}.

\subsection{Controlled Genesis Data}
\label{app:genesis}

\paragraph{Scenarios and Grouped Splits.}
Genesis~\citep{Genesis} trajectories show a blue cube as the target object under a fixed camera, rendered at 32 frames per second and $384\times384$ resolution.
The original collection contains 1,332 trajectories in 364 base-condition groups across nine scenarios (Table~\ref{tab:app_genesis_scenarios}).
Trajectories within a group share initial and nuisance conditions and differ only in the designated generating factor; each group is assigned wholly to training, validation, or testing.
Three partitions use seeds 91801, 91802, and 91803, with approximately half of the groups in each scenario for training and one quarter each for validation and testing.
The direction scenario additionally fixes 128 test trajectories containing held-out directions across all partitions.
The resulting training, validation, and test sets contain 622/306/404, 622/314/396, and 606/322/404 trajectories for the three partitions, respectively.

\begin{table*}[!htbp]
\centering
\caption{
\textbf{Genesis scenarios.}
Traj.\ and Groups count trajectories and base-condition groups.
Obs.\ and Future give the observation and prediction windows in seconds.
Trajectories within a group vary only the listed factor.
}
\label{tab:app_genesis_scenarios}
\vspace{-2mm}

\begingroup
\footnotesize
\setlength{\tabcolsep}{4pt}
\renewcommand{\arraystretch}{0.88}
\setlength{\aboverulesep}{0.6pt}
\setlength{\belowrulesep}{0.6pt}

\begin{tabularx}{\textwidth}{
    @{}
    >{\raggedright\arraybackslash}p{0.17\textwidth}
    r r r r
    >{\raggedright\arraybackslash}X
    @{}
}
\toprule
\textbf{Scenario}
& \textbf{Traj.}
& \textbf{Groups}
& \textbf{Obs.}
& \textbf{Future}
& \textbf{Varied conditions} \\
\midrule

Varying mass
& 100 & 25 & 1 & 1
& Mass of 0.5, 0.75, 1, or 1.5~kg under the same 3-N horizontal push. \\

Varying force
& 116 & 29 & 1 & 1
& Horizontal force of 2.5, 4, 5.5, or 7.5~N. \\

Varying friction
& 128 & 32 & 1 & 1
& Friction coefficient of 0.12, 0.20, 0.30, or 0.40; initial speeds of about 3.2--3.5~m/s. \\

Free fall
& 128 & 32 & 0.5 & 0.5
& Gravitational acceleration of 4, 6, 9, or 12~m/s$^2$. \\

Rotation
& 192 & 48 & 1 & 1
& Rotational damping of 0.025, 0.09, 0.18, or 0.34 and varied initial angular velocity. \\

Wall approach
& 124 & 62 & 1 & 1.25
& Wall position and friction; half of the trajectories first contact the wall after observation. \\

Varying direction
& 224 & 56 & 1 & 1
& 56 horizontal directions at four speeds. \\

Constant velocity
& 192 & 48 & 1 & 1
& Constant three-dimensional velocity without acceleration; four starting heights. \\

Sustained push
& 128 & 32 & 1 & 0.75
& Continuous horizontal force of 0.6, 1.2, 1.8, or 2.4~N. \\

\midrule
\textbf{Total}
& 1,332 & 364 & & & \\

\bottomrule
\end{tabularx}

\endgroup
\vspace{-2mm}
\end{table*}

\paragraph{Physical Targets.}
Simulator ground truth defines end targets at the last observed frame, mean targets over the observation window, and constant parameters for each trajectory.
Mass targets use $\log_{10}$ of mass in kilograms, and mean speed averages the velocity magnitude over observed frames.
Position, velocity, and acceleration use fixed simulator world coordinates across camera views.
Window-dependent targets follow the observation sampling in Appendix~\ref{app:input_controls}, and Table~\ref{tab:genesis_per_target} reports readout scores for all 26 state and parameter targets.

\paragraph{Friction Trajectories.}
The mean-speed and friction comparisons use the 128 varying-friction trajectories in 32 groups, each containing friction coefficients of 0.12, 0.20, 0.30, and 0.40.
Each partition assigns 16 groups to training, eight to validation, and eight to testing.

\paragraph{Viewpoint and Shape Transfer.}
Viewpoint experiments rerender the same trajectories with a 35$^\circ$ azimuth shift or a 15$^\circ$ elevation increase, preserving simulator states, labels, and partitions.
Shape experiments use paired blocks and cylinders with 100 mass, 128 friction, and 192 constant-velocity trajectories per shape.
Blocks match the original cube, and cylinders share its height, base area, volume, and mass.
Paired shapes share physical parameters and partitions, whereas their initial conditions are newly sampled relative to the original trajectories.
New blocks therefore test transfer to new conditions, while cylinders additionally change object geometry.

\paragraph{Synthetic Materials.}
The classification target is the material label.
The six Genesis materials---metal, wood, plastic, rubber, glass, and stone---have specified appearances and overlapping density and friction ranges.
Objects slide after an initial horizontal velocity, as in the friction scenario.
Two designs each contain 48 groups with one trajectory per material.
The original-shape design is rendered from three viewpoints, and the new-shape design contains paired blocks and cylinders, yielding five video sets of 288 clips each.
Each design uses three grouped partitions with 24 training, 12 validation, and 12 test groups.
Glass is rendered with alpha transparency and casts no shadow.

\paragraph{Future-State Targets.}
The original future-state protocol observes the first second and predicts the following second.
Future displacement is the Euclidean distance between the object's positions at the prediction-window endpoints, measured in meters.
It is evaluated in the varying-mass trajectories for future-state comparisons and in the varying-mass and varying-friction trajectories for interventions.
Future angular velocity is the signed angular velocity about the vertical axis at the end of the prediction window, measured in radians per second.
Accumulated rotation is the signed angle traversed about this axis during the prediction window, measured in radians; both are evaluated in the rotation trajectories.
Rotation interventions additionally evaluate absolute accumulated rotation where specified.
Observed-prefix features use only frames from the observation window.

\paragraph{Decorrelated Friction.}
The supplementary design independently specifies the friction coefficient and the terminal speed, adjusting the launch speed so that the object reaches the specified speed at the observation endpoint.
All coefficient--terminal-speed combinations occur equally often across 32 groups of four trajectories.
Each partition assigns 15 groups to training, seven to validation, and ten to testing.
The full collection decorrelates the two variables, while individual grouped test subsets can retain some residual correlation between them.

\subsection{ABO and PACO}
\label{app:abo_paco}

\paragraph{ABO Mass.}
ABO~\citep{collins2022abo} contains 2,049 product images from 50 categories, with annotated product mass converted to kilograms and $\log_2$ mass as the regression target.
Object masks are generated by SAM3~\citep{carion2026sam} with category prompts.
The random split contains 1,627 training, 206 validation, and 216 test images.
Category holdouts evaluate the 49 categories with at least 15 images, yielding 2,045 held-out predictions.
For each holdout, images from the remaining categories are hashed into 90\% training and 10\% validation, and metrics pool the held-out predictions across categories.

\paragraph{Material-Pair Tasks.}
Pairs indicate whether two object instances share a material.
ABO contains 3,183 product instances with eight materials; PACO~\citep{ramanathan2023paco} contains 41,249 object and part instances, of which seven materials enter pair construction.
Images are partitioned before pair construction, and positive and negative pairs are balanced.
The seen-material setting splits images 70/10/20 into training, validation, and test sets, with all materials represented in training.
Material holdouts reserve two materials per fold, train and validate on the remaining materials, and test on pairs whose instances both belong to the held-out materials.
Scores average four folds for ABO and three for PACO, whose fourth fold has no balanced held-out pairs.
Same-category comparisons restrict each pair to two instances drawn from the same object category.

\paragraph{Common PACO Instance Set.}
The common manifest contains 41,249 instances, of which 40,561 remain after the shared exclusion of 688 invalid instances.
The seen-material and same-category tests contain 13,893 and 9,686 pairs, respectively; the three material-holdout folds contain 3,889, 3,900, and 3,869 pairs.
VideoMAEv2, VideoPrism, LTX-2.5, and MiniMax-H3 are evaluated on these common instance and pair sets.
The pooling fallback in Appendix~\ref{app:visual_inputs} retains 17 VideoMAEv2 instances, 21 VideoPrism instances, and 9,287 instances each for LTX-2.5 and MiniMax-H3.
Every retained instance has at least one feature cell with positive mask coverage.

\subsection{Physion++}
\label{app:physion}

Physion++~\citep{tung2023physion++} readouts use 32 uniformly sampled frames before the prediction boundary, excluding outcome frames and the flashing target markers used in the human experiment.
The choice among full-image features, target-mask features, and their concatenation is made by cross-validation on the readout set.

Mass regression targets $\log_{10}$ of the target object's mass in kilograms in the mass-collision and mass-water scenes, with 133 readout and 128 official test videos.
Mean speed averages the target object's simulator-recorded velocity magnitude over the observed prefix, using all ten scenes with 800 readout and 768 official test videos.
Speed scores are reported both over all test videos and as scene-demeaned $R^2$, which subtracts scene means from targets and predictions before scoring.

\subsection{RealImpact and RCT}
\label{app:realimpact_rct}

\paragraph{RealImpact Distance.}
Each RealImpact~\citep{clarke2023realimpact} object is recorded at four horizontal distances, ten angles, and 15 microphones mounted at different heights.
Horizontal source--microphone distance is classified into four bins centered at approximately 0.23, 0.56, 0.90, and 1.23 meters.
The task uses 34 objects and five object-disjoint test folds; three seeds vary validation-object selection and readout initialization while keeping test folds fixed.
The single-microphone setting uses the central microphone (microphone 7), and the all-microphone setting treats the recordings from all 15 microphones as separate samples.

\paragraph{RealImpact Material.}
Material evaluation uses 28 objects: 14 ceramic, eight metal, four plastic, and two glass.
Pairs contain recordings from different objects, with balanced positive and negative classes.
For material holdouts, positive pairs contain two objects of the held-out material, and negative pairs combine one held-out-material object with an object of another material.
Object holdouts use five material-stratified folds, with both endpoints of each test pair drawn from test objects.
Four-class material classification uses the same 28 objects and five object-holdout folds.
All encoders share the same object splits and pairs.

\paragraph{RCT.}
RCT~\citep{he2026rct} contains 1,819 valid presses from 122 materials, each recorded as 16 tactile images from initial contact to 1.5~mm indentation.
Evaluation uses three material partitions of five test folds each.
Each fold uses disjoint training, validation, and test sets of 82--83, 15, and 24--25 materials, respectively.
The main table pools predictions from the five folds of the first partition, which contain 13,770 positive and 68,850 negative pairs.
Positive pairs use different presses of the same material; negative pairs use different materials, outnumber positives five to one, and match the proportion of same-sensor pairs.
Press representations average the five selected frames, while frame-level comparisons pair individual frames.

\subsection{Physical Consistency and Collision Recognition}
\label{app:consistency_data}

\paragraph{IntPhys2.}
The IntPhys2~\citep{bordes2025intphys} Main set contains 1,012 clips in 253 matched quadruplets, each with two physically possible and two impossible clips.
The four laws are object permanence (240 clips), property consistency (240), spatiotemporal continuity (240), and non-penetration (292).
The quadruplets form 126 groups sharing layout, environment, and difficulty; cross-validation folds keep these groups intact.
Each model uses a separately trained supervised possible/impossible readout on frozen temporal features from complete clips.
Evaluation uses five outer folds stratified by law, label, and difficulty and repeated with three seeds, with four-fold inner cross-validation selecting readout configurations within each outer training partition.
Predictions are pooled across the five outer test folds before computing each repetition's metrics.
Appendices~\ref{app:visual_inputs} and~\ref{app:readout_training} specify the temporal sampling and the readout aggregation.

\paragraph{SSv2.}
On Something-Something V2 (SSv2)~\citep{goyal2017something}, observed-collision labels are determined by ten action templates: six whose descriptions entail a collision and four involving two objects without contact.
Clips whose object names refer to body parts or people, or that lack two specific object names, are removed.
The balanced subsets contain 1,600 training and 320 validation clips from the official training split and 400 test clips from the official validation split.
Models observe the complete sampled clip and classify whether a collision occurs within it.

\subsection{Bonn and TUM RGB-D}
\label{app:depth_data}

Bonn~\citep{palazzolo2019refusion} evaluation uses balloon2, crowd2, crowd3, person\_tracking, and synchronous, scoring both frames 30--139 and the complete sequences.
TUM RGB-D~\citep{sturm2012benchmark} evaluation uses the complete fr3 sequences sitting\_xyz, walking\_halfsphere, walking\_static, and walking\_xyz.
The prediction target is per-pixel metric depth from the RGB-D sensor.
RGB and depth frames are matched by nearest timestamps within 20 milliseconds, with one-to-one associations for TUM.
Valid ground-truth depth is greater than 0.001 meters and at most 10 meters.
Unmatched frames remain model inputs and are omitted from scoring.
Depth alignment and temporal inference are specified in Appendix~\ref{app:native_depth_inference}.

\section{Metric Definitions and Reporting}
\label{app:metrics}

This section defines the metrics listed in Table~\ref{tab:datasets_tasks} and describes how scores are aggregated and compared.

\subsection{Mass and Continuous Variables}
\label{app:continuous_metrics}

For $N$ test samples with targets $y_i$ and predictions $\hat y_i$, mean absolute error (MAE) and the coefficient of determination are
\begin{equation}
\mathrm{MAE}
=
\frac{1}{N}\sum_{i=1}^{N}|\hat y_i-y_i|,
\label{eq:app_mae}
\end{equation}
\begin{equation}
R^2
=
1-
\frac{\sum_i(\hat y_i-y_i)^2}
     {\sum_i(y_i-\bar y)^2},
\label{eq:app_r2}
\end{equation}
where $\bar y$ is the test-set target mean.
Lower MAE and higher $R^2$ indicate better prediction; negative $R^2$ indicates a larger squared error than predicting $\bar y$.

ABO mass MAE uses $\log_2$ mass in kilograms and is reported in bits, so an error of one corresponds to a factor of two.
Genesis and Physion++ mass use $\log_{10}$ targets.
Genesis state, parameter, and future-state readouts report test $R^2$.
Physion++ reports test $R^2$ for mass and mean speed on the official test clips.
For mean speed, scene-demeaned $R^2$ subtracts the within-scene means of the targets and of the predictions separately, then computes $R^2$ over the centered samples pooled across all ten scenes.

\subsection{Material Recognition and Classification}
\label{app:classification_metrics}

Balanced accuracy is the unweighted mean recall across classes:
\begin{equation}
\mathrm{BA}
=
\frac{1}{C}\sum_{c=1}^{C}
\frac{\mathrm{TP}_c}{\mathrm{TP}_c+\mathrm{FN}_c}.
\label{eq:app_ba}
\end{equation}
Here $C$ is the number of classes, and $\mathrm{TP}_c$ and $\mathrm{FN}_c$ are the true-positive and false-negative counts for class $c$.
The binary material-pair tasks have chance-balanced accuracy of $1/2$, and the six-class Genesis material task has chance-balanced accuracy of $1/6$.

The area under the receiver operating characteristic curve (AUROC) uses continuous scores without selecting a classification threshold and has chance level $0.5$.
For IntPhys2, overall AUROC pools clips across all laws, whereas law-specific AUROC uses the clips of one law.
RealImpact distance classification reports accuracy, with chance accuracy of $0.25$.
Multiclass material classification reports accuracy and macro-F1, where macro-F1 averages the class-specific F1 scores equally.

\subsection{Motion Direction}
\label{app:direction_metrics}

The direction readout predicts the sine and cosine of the horizontal direction angle.
The predicted angle $\hat\theta_i$ is recovered with $\operatorname{atan2}$ from the predicted components, and $\theta_i$ denotes the target angle.
Angular MAE measures the shortest circular distance:
\begin{equation}
\mathrm{MAE}_{\theta}
=
\frac{180}{\pi N}
\sum_i
\left|
\operatorname{wrap}_{[-\pi,\pi)}
(\hat\theta_i-\theta_i)
\right|.
\label{eq:app_angular_mae}
\end{equation}
The wrap operator maps angular differences to $[-\pi,\pi)$, and multiplication by $180/\pi$ converts radians to degrees.
A constant direction prediction yields an angular MAE of approximately $90^\circ$ on uniformly distributed directions.

\subsection{Depth Accuracy and Temporal Consistency}
\label{app:depth_metrics}

For $N$ valid pixels in a frame with predicted and ground-truth depths $\hat d_i$ and $d_i$, absolute relative error and threshold accuracy are
\begin{equation}
\mathrm{AbsRel}
=
\frac{1}{N}\sum_i\frac{|\hat d_i-d_i|}{d_i},
\label{eq:app_absrel}
\end{equation}
\begin{equation}
\delta_1
=
\frac{1}{N}\sum_i
\mathbf{1}\left[
\max\left(
\frac{\hat d_i}{d_i},
\frac{d_i}{\hat d_i}
\right)<1.25
\right],
\label{eq:app_delta1}
\end{equation}
where the indicator $\mathbf{1}[\cdot]$ is one when its condition holds and zero otherwise.
Both metrics average valid pixels within a frame, then frames within a sequence, and finally sequences with equal weights.

Temporal alignment error (TAE), the reprojection error in Table~\ref{tab:datasets_tasks}, reprojects aligned predictions between adjacent scored frames using ground-truth camera poses and intrinsics.
The relative errors of the two reprojection directions are averaged and then averaged over frame pairs.
The primary metric excludes pixels whose ground-truth reprojection discrepancy exceeds $5\%$, so the mask depends only on ground-truth geometry, and it uses a prediction-depth floor of 0.1 meters.

\subsection{Representation Interventions}
\label{app:intervention_metrics}

\paragraph{Deletion Effects.}
Let $R^2_0$ denote the unedited future-target score and $R^2_{q,\alpha}$ the score after deleting the component associated with variable $q$ at strength $\alpha$.
The raw deletion effect, the $R^2$ drop, is $R^2_0-R^2_{q,\alpha}$.
The oracle-normalized effect is
\begin{equation}
D_q(\alpha)
=
\frac{R^2_0-R^2_{q,\alpha}}
     {R^2_0-R^2_{z,1}},
\label{eq:app_deletion_effect}
\end{equation}
where $z$ is the evaluated future target.
The denominator uses full-strength erasure fitted to that future target through the same intervention pathway.
Normalization is performed separately within each partition before averaging.
Because the oracle is an empirical reference, normalized effects can exceed one.

\paragraph{Exchange Effects.}
For donor target $z_{d,i}$, source prediction $\hat z_{s,i}$, and edited prediction $\hat z_{q,\alpha,i}$, the donor-target MAE reduction is
\begin{equation}
I_q(\alpha)
=
\frac{1}{N}\sum_i
\left(
|\hat z_{s,i}-z_{d,i}|
-
|\hat z_{q,\alpha,i}-z_{d,i}|
\right).
\label{eq:app_exchange_effect}
\end{equation}
Positive values indicate movement toward the donor target.
The normalized exchange effect divides this reduction by the corresponding future-target exchange-oracle reduction on the same pairs.
Near-zero oracle reductions make this ratio unstable, and the affected entries are marked separately.

\paragraph{Native Exchange Direction.}
For native-predictor exchange, let $z_{s,i}$ and $z_{d,i}$ denote source and donor targets, $\Delta\hat z_i$ the edited-minus-original prediction, and $\Delta z_i=z_{d,i}-z_{s,i}$ the donor-minus-source target difference.
The donor-redirection slope is
\begin{equation}
\beta
=
\frac{\sum_i\Delta\hat z_i\,\Delta z_i}
     {\sum_i(\Delta z_i)^2}.
\label{eq:app_exchange_slope}
\end{equation}
Its normalized version divides $\beta$ by the corresponding exchange-oracle slope.
Direction accuracy is the fraction of nonzero desired changes $\Delta z_i$ for which the prediction changes in the same direction.

\paragraph{Readout Diagnostics.}
The edited-variable readout measures the accessibility of the targeted variable before and after the edit.
The non-target readout measures another specified variable, as defined for each scene in Appendix~\ref{app:interventions}.
The future readout measures the change in the evaluated prediction output.
These readouts remain fixed, and their before-and-after scores are reported directly.

\paragraph{Summary Eligibility.}
Across-model dependence summaries include model--scene combinations whose mean unedited future $R^2$ over the three partitions is at least $0.3$.
This criterion excludes DINOv3 and VGGT in the rotation scene and yields the 48 model--scene--variable combinations in Fig.~\ref{fig:deletion_friction}(a).
The full result tables retain all combinations and their baseline scores.

\subsection{Aggregation and Uncertainty}
\label{app:aggregation}

\paragraph{Score Aggregation.}
Genesis scores are arithmetic means of the test scores obtained on the three grouped partitions of one trajectory collection.
Physical targets are reported separately, and target-group averages are used only where explicitly defined.
IntPhys2 pools held-out predictions across the five outer folds within each repetition and averages the three repetition-level metrics.
For SSv2 MLP and attention readouts, test probabilities are averaged across three training initializations before AUROC is computed.
RCT AUROC pools held-out pair scores across the five material folds of a partition.

\paragraph{Variability and Confidence Intervals.}
RealImpact learned material projections report the mean and standard deviation (SD) over material holdouts and initializations.
The four material holdouts and three initializations produce 12 scores, whereas untrained cosine comparisons use the four holdouts without repeated training.
Distance results summarize five object folds and three training repetitions.
Multiclass results pool out-of-fold predictions before computing accuracy and macro-F1.
RCT 95\% confidence intervals use 1,000 bootstrap resamples over material clusters.
ABO mass confidence intervals use 2,000 image bootstrap resamples.
ABO and PACO material-pair confidence intervals use 2,000 image bootstrap resamples, in which each pair is weighted by the product of the bootstrap counts of its two endpoint images.

\paragraph{Retained Gain.}
Retained gain compares the improvement over the corresponding baseline under held-out and in-distribution conditions:
\begin{equation}
\mathrm{Retained}
=
\frac{G_{\mathrm{held\mbox{-}out}}}
     {G_{\mathrm{in\mbox{-}dist}}}.
\label{eq:app_retained}
\end{equation}
For MAE, $G$ is the constant-baseline error minus the model error within the same split.
For balanced accuracy, $G$ is the model accuracy minus chance accuracy.
Retained therefore measures the fraction of the in-distribution baseline-relative gain preserved under the held-out condition.
Gray Retained entries flag weak in-distribution performance: ABO random-split MAE above 1.2 or PACO seen-material balanced accuracy below 0.70.

\paragraph{Ranking and Rank Agreement.}
Model ranks are computed within the comparison set of each table.
When a table aggregates several targets or settings, it averages the per-target ranks; tied scores receive average ranks.
Pearson $r$ measures the correlation between linear and MLP scores, and Spearman $\rho$ measures the agreement between their model rankings.

\section{Additional Implementation Details}
\label{app:implementation}

\begingroup
\makeatletter
\renewcommand\paragraph{\@startsection{paragraph}{4}{\z@}{1.25ex plus .5ex minus .2ex}{-1em}{\normalfont\normalsize\bfseries}}
\makeatother
\subsection{Readout Training and Configuration Selection}
\label{app:readout_training}

\paragraph{General Procedure.}
Preprocessing uses each selection procedure's training portion.
Development data select layers, hyperparameters, and thresholds; each selected configuration is evaluated once on test data.
Regression pipelines are refitted on training and validation data where specified.

\paragraph{ABO Mass.}
Ridge regression uses standardized full-dimensional features and searches 13 regularization values, $\{10^{-6},10^{-5},\ldots,10^{6}\}$, by validation log-mass MAE; ties favor stronger regularization.
Layer and noise configurations are selected by the same validation MAE, with ties favoring lower noise.
Category-holdout folds reserve validation images from the non-held-out categories and refit preprocessing within each fold.
The mass multilayer perceptron (MLP) uses two hidden layers with widths of 256 or 1,024, dropout of 0 or 0.3, and weight decay of $10^{-4}$ or $10^{-2}$.
Each of the eight configurations uses three initialization seeds.
Training uses an absolute-error objective, AdamW with a cosine learning-rate schedule, gradient clipping, and early stopping on the validation set.
Predictions from the selected configuration's three seeds are ensembled.

\paragraph{ABO and PACO Material.}
The linear discriminant analysis (LDA) readout applies $\ell_2$ feature normalization, principal component analysis (PCA) whitening to 64 dimensions, and a discriminant projection fitted to training-instance material labels.
Cosine similarity of projected features scores pairs; a validation-selected threshold gives same-material decisions.
Layer and noise configurations are selected by the mean LDA balanced accuracy on the validation folds of the material holdouts.
The MLP alternative learns a shared projection with a supervised contrastive objective (temperature 0.1) and compares projected features by cosine similarity.
Its search uses eight architectural and regularization configurations with three initializations each.
The LDA and MLP readouts of a model use the same instance and pair sets, and the common-instance pooling rule is defined in Appendix~\ref{app:visual_inputs}.

\paragraph{Genesis Regression and Classification.}
Features are standardized and reduced to 16 principal components.
Ridge regularization is selected from a grid spanning $10^{-3}$ to $10^{3}$.
The MLP has architecture $16\rightarrow128\rightarrow1$ and uses full-batch AdamW with learning rate $10^{-3}$.
Weight decay is selected from $\{0.01,0.1,1\}$ and training duration from $\{100,200,400,800,1600\}$ epochs, using validation mean squared error as the criterion.

The six-class material MLP uses architecture $16\rightarrow128\rightarrow6$ with cross-entropy loss and the same weight-decay and duration grids.
Its linear comparison uses one-hot Ridge regression followed by an argmax decision.
Material configurations are selected by validation balanced accuracy.

Readout and model-size comparisons use final-block features, whereas layer analyses report every block output.
For observation controls, each model, target, condition, and readout uses a common layer selected by mean validation performance across the three grouped partitions.
In the ABO and PACO layer analyses, LTX-2.5 and Cosmos use the noise levels 0.420 and 0.255, respectively.
Their Genesis friction layer analyses and observation-control features use noise level 0.671, whereas Genesis material features use a noise level of 0.420.

\paragraph{Physion++ Regression.}
Ridge regression searches 15 regularization values from $10^{-1}$ to $10^{6}$ at half-decade intervals.
Layer, pooling, and regularization are selected by five-fold cross-validation on the readout set.
The selected configuration is refitted on the complete readout set before evaluation on the official test clips.

\paragraph{Audio Classification.}
Linear distance and multiclass readouts use standardized features and multinomial logistic regression.
The inverse-regularization parameter is selected from $C\in\{0.01,0.1,1,10\}$ by validation accuracy, with ties favoring the smaller value.
Optimization uses double-precision L-BFGS with tolerance $10^{-9}$ and at most 20,000 iterations.
The selected linear readout is refitted on training and validation objects.
For feature dimension $D$, the audio classification MLP has architecture $D\rightarrow256\rightarrow\mathrm{ReLU}\rightarrow4$.
It uses Adam with learning rate $10^{-3}$, batch size 256, and at most 200 epochs.
Early stopping uses validation accuracy with patience of 10, and the checkpoint with the best validation accuracy is retained.

\paragraph{Audio Material Projections.}
The linear material head maps $D$-dimensional features to 256 dimensions, and the nonlinear head uses $D\rightarrow512\rightarrow\mathrm{ReLU}\rightarrow256$.
Both apply the same head to the two recordings of a pair.
The pair logit is the cosine similarity divided by a learned temperature, initialized to 0.1, plus a learned bias, and training minimizes binary cross-entropy.
Optimization uses Adam with learning rate $10^{-3}$, weight decay 0, batch size 8,192, and at most 100 epochs.
Validation AUROC controls early stopping with patience of 10, and training uses seeds 0, 1, and 2.
Layer and pooling are selected by validation AUROC, with ties favoring the shallower layer and then complete-clip mean pooling.
The nonlinear head uses the layer selected for the corresponding linear projection.

\paragraph{Tactile Material Projections.}
The primary tactile readout is a bias-free linear projection to 128 dimensions trained with a supervised contrastive loss at temperature 0.1.
Each training batch samples 32 materials, four presses per material, and one frame per press.
AdamW uses learning rate $10^{-3}$ and weight decay $10^{-4}$.
Training runs for at most 50 epochs, with the epoch selected by validation AUROC.
The additional pairwise-loss projection uses a negative-pair cosine margin of 0.3.

\paragraph{Physical Consistency.}
IntPhys2 evaluation trains a separate supervised possible/impossible readout for each model.
Features retain their temporal indices, including the frame-wise features of DINOv3 and VGGT.
Global and $4\times4$ spatial pooling supply one and 16 instances per time step, respectively.
Each instance concatenates its feature with the difference from the preceding time step at the same spatial location; the first-step difference is zero.
A shared scoring MLP processes these instances, and the clip score is the log-sum-exp of the scores of all temporal and spatial instances.

Within each outer training fold, four-fold inner cross-validation first screens layer and spatial-pooling configurations with the temporally averaged linear readout and retains the three highest-scoring configurations.
The scoring MLP is then selected among these configurations on the same inner folds, with hidden widths of 128 and 256 and dropout rates of 0.3 and 0.5.
Training uses AdamW with learning rate $10^{-3}$, weight decay $10^{-2}$, and batch size 64.
The readout is refitted on each complete outer training partition for the inner folds' median best epoch.
Additional comparisons use linear readouts of temporal means, MLPs of temporal statistics, and attentive aggregation under the same grouped outer folds.

\paragraph{Observed Collisions and Future States.}
SSv2 uses attentive aggregation with one or four learned queries over spatial and temporal features.
Layer and query configurations are selected by validation AUROC averaged over three initializations, and test probabilities are averaged over the same three initializations.
Genesis future-state prediction uses standardized features, PCA to 16 dimensions, and Ridge regression.
Layer and regularization are selected separately for each future target and partition using development data.

\subsection{Input Controls and Generalization}
\label{app:input_controls}

\paragraph{Observation Windows.}
The Genesis observation prefix contains frames 0--32.
The readout, layer, and model-size comparisons sample frames 0--15 and 17--32 for the 32-frame models, whereas LTX-2.5 and Cosmos use all 33 frames.
Observation-control and transfer comparisons use consecutive frames 0--31 for the 32-frame models and frames 0--32 for LTX-2.5 and Cosmos.
Window-dependent targets are recomputed from simulator states over the corresponding observation window.

\paragraph{Temporal Transformations.}
First-frame and last-frame controls repeat the first or last frame of the observation window.
Two-frame block shuffling permutes adjacent frame pairs while preserving their internal order.
The 32-frame input uses a fixed permutation of 16 blocks generated with seed 92321.
For 33-frame inputs, frame 16 remains in place, and the remaining frames follow the same block permutation.
Reversal inverts the observed frame order.
All transformed conditions retain the targets of the original, untransformed forward trajectory.

\paragraph{Fixed and Refit.}
Fixed evaluation retains the original layer, preprocessing, readout parameters, and classification threshold where applicable.
Refit evaluation trains on the transformed-condition training inputs and reselects the layer and hyperparameters on that condition's validation data.
The same distinction applies to viewpoint and shape transfer.
Camera shifts preserve the world-coordinate labels, and shape comparisons keep the paired physical conditions of both shapes unchanged.

\subsection{Concept Deletion and Exchange}
\label{app:interventions}

\paragraph{Pooled-Representation Edits.}
Pooled interventions use observation frames 0--15 and 17--32 for DINOv3, V-JEPA~2.1, Qwen3-VL, and VGGT, and frames 0--32 for LTX-2.5 and Cosmos-Predict2.5.
We fit LEACE~\citep{belrose2023leace} maps to scalar-variable labels using development features in the PCA16 representation of the fixed future readout.
For erasure map $R_q$ targeting variable $q$, the removed component of feature vector $h$ is $c_q(h)=h-R_q(h)$.
For source and donor features $h_s$ and $h_d$, deletion and exchange are
\begin{equation}
\begin{aligned}
\widetilde h_{\mathrm{del}}
&=h_s-\alpha c_q(h_s),\\
\widetilde h_{\mathrm{swap}}
&=h_s+\alpha\bigl[c_q(h_d)-c_q(h_s)\bigr],
\end{aligned}
\label{eq:app_pooled_edits}
\end{equation}
which reduce to Eq.~\eqref{eq:feature_intervention} at $\alpha=1$.
Strengths are $\alpha\in\{0,0.25,0.5,0.75,1\}$.
The layer, preprocessing, and evaluated readout remain fixed.
Within each test base-condition group, trajectories ordered by the edited variable are paired from the outside in (smallest with largest, second smallest with second largest), and each serves as the other's donor.

\paragraph{Edited and Evaluated Variables.}
In the mass and friction scenes, edits target the scene parameter, terminal speed, or terminal $y$-position, and the future output is displacement over the prediction window.
For parameter and speed edits, the non-target diagnostic reads out terminal $y$-position; for position edits, it reads out the scene parameter.
In the rotation scene, edits target damping $c$, signed terminal angular velocity $\omega$, or orientation encoded by $\sin(2\psi)$, where $\psi$ is the orientation angle.
For damping and angular-velocity edits, the non-target diagnostic is $\sin(2\psi)$; for orientation edits, it is damping.
Damping edits evaluate absolute accumulated rotation, whereas angular-velocity and orientation edits evaluate signed accumulated rotation.

\paragraph{Control Interventions.}
Pooled controls use norm-matched random directions, global label permutations, and within-group label shuffling, each with 100 realizations per partition.
Random perturbations match the per-sample feature displacement of the corresponding LEACE edit.
Full-space random directions are sampled in the same PCA16 coordinates as the variable-associated edit, and support-restricted random directions remain within the subspace occupied by development features.
Controls are summarized by their median within each partition.
Global permutation is the main label control; within-group shuffling is reported separately because it can preserve associations between groups.

\paragraph{Native-Predictor Edits.}
For V-JEPA~2.1 ViT-L, edits are applied to context tokens before the frozen native predictor.
LEACE maps are fitted to object and background tokens using development data.
Object-token statistics are weighted by target-mask coverage, background statistics use zero-coverage tokens, and each map acts on its token class.
The statistics include 16 temporal tubelets.
Context readouts evaluate edited-variable accessibility and non-target preservation, with non-target variables listed in Table~\ref{tab:native_prediction_interventions}.
Fixed readouts on predicted future tokens evaluate the effect propagated through the native predictor.
The encoder, predictor, and readouts remain unchanged.
The original and decorrelated friction conditions are evaluated separately, and the native rotation rows evaluate signed accumulated rotation.
For every condition, oracle edits use the same prediction pathway as the variable edit.

\endgroup
\subsection{Native Depth Inference}
\label{app:native_depth_inference}

\paragraph{Inference Modes.}
Video Depth Anything-B~\citep{chen2025video} uses its official transform with a short side of 518 pixels and half-precision inference.
Predicted relative disparity is bilinearly resized to the original $640\times480$ resolution.
Offline inference uses 32-frame windows with an overlap of ten frames.
Streaming inference processes one frame at a time while retaining its temporal state, and single-frame inference processes each frame independently.
Reversed and shuffled sequences are restored to the original time order before scoring, and shuffling uses NumPy permutations with seeds 0, 1, and 2.
Warm-up comparisons score a common suffix beginning at frame 32 while varying the amount of preceding context supplied to the model.

\paragraph{Disparity Calibration.}
For sequence-level oracle alignment, one affine transformation is fitted by least squares in disparity space using all scored frames:
\begin{equation}
s\hat q+b\approx d_{\mathrm{GT}}^{-1}.
\label{eq:app_disparity_alignment}
\end{equation}
Here $\hat q$ is the predicted relative disparity, $d_{\mathrm{GT}}$ is the ground-truth depth, and $s$ and $b$ are the fitted scale and offset.
Raw and aligned disparities are floored at $10^{-3}$, and aligned depth is obtained by inversion and clipped to $[0.001,10]$ meters.
Prefix-calibrated comparisons estimate the transformation from the first 1, 8, or 32 scored frames and keep it fixed thereafter; post-prefix scores exclude the calibration frames.

\raggedbottom
\setcounter{topnumber}{3}
\setcounter{bottomnumber}{2}
\setcounter{totalnumber}{5}
\renewcommand{\topfraction}{0.95}
\renewcommand{\bottomfraction}{0.90}
\renewcommand{\textfraction}{0.05}
\renewcommand{\floatpagefraction}{0.80}
\setlength{\intextsep}{8pt plus 2pt minus 2pt}
\setlength{\textfloatsep}{10pt plus 2pt minus 2pt}
\setlength{\floatsep}{8pt plus 2pt minus 2pt}

\section{Detailed Results and Analysis}
\label{app:results}

This section expands the main-text comparisons of physical-information readout, observational evidence, and prediction dependence.
Each subsection reports complementary tasks, complete control results, and diagnostic readouts under the protocols in Appendices~\ref{app:datasets}--\ref{app:implementation}.

\subsection{Physical Property Readout}
\label{app:results_properties}

\paragraph{Mass Readouts on Physion++.}
We additionally evaluate target-mass readouts in the mass-collision and mass-water scenes of Physion++ (Table~\ref{tab:app_physion_mass}).
Ridge readouts predict $\log_{10}$ mass from frozen features of the observed video, with layer, pooling, and regularization selected by cross-validation on the readout set.
All five video encoders reach test $R^2$ of 0.652--0.689, whereas the scene-mean control remains at 0.000 on the same videos.
However, a control using only simulator-measured speed and scene identity reaches 0.721, exceeding every encoder.
Observed motion therefore provides a strong mass cue in these scenes.

\begin{table}[!t]
\begingroup
\centering
\captionsetup{type=table}
\caption{
\textbf{Target-mass readouts on Physion++.}
Results use 133 readout clips and 128 official test clips; confidence intervals (CIs) bootstrap the test clips.
The scene control predicts readout-set scene means.
The speed control regresses log mass on log observed mean speed, scene identity, and their interaction, using simulator-measured speed.
V-JEPA~2 uses the 256-resolution checkpoint with 384-pixel inputs.
CIs are reported for encoder readouts; the scene-mean score is rounded to three decimals.
Orange marks the highest $R^2$ overall; bold marks the best encoder readout.
}
\label{tab:app_physion_mass}

\begingroup
\footnotesize
\newcommand{\MassBest}[1]{{\setlength{\fboxsep}{0.5pt}\colorbox{orange!32}{\rule[-0.35ex]{0pt}{1.85ex}\textbf{#1}}}}
\setlength{\tabcolsep}{2.5pt}
\renewcommand{\arraystretch}{0.88}
\setlength{\aboverulesep}{0.6pt}
\setlength{\belowrulesep}{0.6pt}

\begin{tabularx}{\linewidth}{
    @{}
    >{\raggedright\arraybackslash}p{0.36\linewidth}
    *{2}{>{\centering\arraybackslash}X}
    @{}
}
\arrayrulecolor{black}
\specialrule{\heavyrulewidth}{\abovetopsep}{0pt}
\arrayrulecolor{black!12}
\specialrule{\belowrulesep}{0pt}{0pt}
\arrayrulecolor{black}
\rowcolor{black!12}[\tabcolsep][\dimexpr\tabcolsep+0.4pt\relax]
\AppEdgeColor{black!12}{0pt}{\dimexpr\tabcolsep+0.4pt\relax}\textbf{Model / control}
& \textbf{$R^2\uparrow$}
& \AppEdgeColor{black!12}{\tabcolsep}{0pt}\textbf{95\% CI} \\
\arrayrulecolor{black!12}
\specialrule{\aboverulesep}{0pt}{0pt}
\arrayrulecolor{black}
\specialrule{\lightrulewidth}{0pt}{\belowrulesep}
V-JEPA~2 ViT-L
& \textbf{0.689} & [0.587, 0.762] \\
V-JEPA~2.1 ViT-L
& 0.666 & [0.545, 0.744] \\
VideoMAEv2 ViT-g
& 0.681 & [0.587, 0.757] \\
VideoPrism Large
& 0.672 & [0.571, 0.748] \\
Qwen3-VL-8B (visual)
& 0.652 & [0.567, 0.724] \\
\midrule
Scene mean
& 0.000 & -- \\
Simulator speed + scene
& \MassBest{0.721} & -- \\
\bottomrule
\end{tabularx}

\endgroup
\endgroup

\end{table}

\paragraph{Material-Pair Readouts on ABO.}
Table~\ref{tab:app_abo_material} reports ABO material-pair classification with LDA on common test pairs.
Above-chance performance on same-category pairs shows that the features distinguish material-related differences among categorically similar objects.
Performance drops on held-out materials, indicating that discrimination among familiar materials transfers only partially to materials that were not seen during training.

\begin{table}[!t]
\begingroup
\centering
\captionsetup{type=table}
\caption{
\textbf{ABO material-pair balanced accuracy ($\uparrow$).}
Seen, Held-out, and Same-cat.\ denote seen materials, held-out materials, and same-category pairs.
Layers are selected on validation data, and held-out scores average four material folds.
The common test sets contain 3,158 seen-material, 12,695 held-out-material, and 1,455 same-category pairs.
Chance is 0.500.
Layer indices follow each model's extraction convention; VGGT layer 6 denotes its sixth aggregator layer.
Orange marks the best score in each accuracy column.
}
\label{tab:app_abo_material}

\begingroup
\footnotesize
\newcommand{\MaterialBest}[1]{{\setlength{\fboxsep}{0.5pt}\colorbox{orange!32}{\rule[-0.35ex]{0pt}{1.85ex}\textbf{#1}}}}
\setlength{\tabcolsep}{2.5pt}
\renewcommand{\arraystretch}{0.88}
\setlength{\aboverulesep}{0.6pt}
\setlength{\belowrulesep}{0.6pt}

\begin{tabularx}{\linewidth}{
    @{}
    >{\raggedright\arraybackslash}p{0.30\linewidth}
    *{4}{>{\centering\arraybackslash}X}
    @{}
}
\arrayrulecolor{black}
\specialrule{\heavyrulewidth}{\abovetopsep}{0pt}
\arrayrulecolor{black!12}
\specialrule{\belowrulesep}{0pt}{0pt}
\arrayrulecolor{black}
\rowcolor{black!12}[\tabcolsep][\dimexpr\tabcolsep+0.4pt\relax]
\AppEdgeColor{black!12}{0pt}{\dimexpr\tabcolsep+0.4pt\relax}\textbf{Model}
& \textbf{Layer}
& \textbf{Seen}
& \textbf{Held-out}
& \AppEdgeColor{black!12}{\tabcolsep}{0pt}\textbf{Same-cat.} \\
\arrayrulecolor{black!12}
\specialrule{\aboverulesep}{0pt}{0pt}
\arrayrulecolor{black}
\specialrule{\lightrulewidth}{0pt}{\belowrulesep}
Chance
& -- & \textcolor{black!50}{0.500} & \textcolor{black!50}{0.500} & \textcolor{black!50}{0.500} \\
\midrule
DINOv3 ViT-L/16
& 24 & 0.749 & 0.594 & 0.674 \\
MAE ViT-L/16
& 18 & 0.643 & 0.561 & 0.592 \\
SigLIP~2 Base (512)
& 12 & \MaterialBest{0.763} & 0.592 & 0.707 \\
V-JEPA~2.1 ViT-L
& 24 & 0.714 & 0.585 & 0.662 \\
VideoMAEv2 ViT-g
& 40 & 0.659 & 0.558 & 0.640 \\
Qwen3-VL-8B (visual)
& 27 & 0.753 & \MaterialBest{0.614} & \MaterialBest{0.708} \\
MoGe-2 ViT-L
& 24 & 0.702 & 0.580 & 0.676 \\
VGGT-1B
& 6 & 0.718 & 0.581 & 0.683 \\
SAM3
& 24 & 0.717 & 0.605 & 0.678 \\
\bottomrule
\end{tabularx}

\endgroup
\endgroup

\end{table}

\paragraph{Audio Material Readouts.}
Table~\ref{tab:properties_audio} reports learned linear projections on raw-amplitude RealImpact recordings under material holdouts.

\begin{table}[!t]
\par\medskip
\begingroup
\captionsetup{type=table}
\centering
\begin{minipage}{\linewidth}
\centering
\caption{
\textbf{Audio material comparison on RealImpact.}
We report mean AUROC ($\uparrow$) and standard deviation over four material holdouts and three initializations for linear projections on raw audio.
Gray values mark the random-weight BEATs baseline.
Red changes and bars indicate improvement relative to this baseline, scaled within the AUROC column.
Orange marks the highest mean AUROC among all models.
}
\label{tab:properties_audio}

\begingroup
\footnotesize

\colorlet{ReadoutBetter}{red!75!black}
\colorlet{ReadoutWorse}{green!50!black}
\colorlet{ReadoutBest}{orange!32}

\ifdefined\ReadoutBarWidth\else
    \newlength{\ReadoutBarWidth}
\fi

\providecommand{\ReadoutBestScore}[1]{}
\renewcommand{\ReadoutBestScore}[1]{%
    \begingroup
    \setlength{\fboxsep}{0.5pt}%
    \colorbox{ReadoutBest}{%
        \rule[-0.35ex]{0pt}{1.85ex}\textbf{#1}}%
    \endgroup
}

\providecommand{\ReadoutScore}[4]{}
\renewcommand{\ReadoutScore}[4]{%
    \makebox[2.65em][l]{#1}%
    \hspace{0.20em}%
    \textcolor{#2}{%
        \makebox[3.10em][r]{\scriptsize $#3$}%
        \hspace{0.15em}%
        \makebox[\ReadoutBarWidth][l]{%
            \rule{#4\ReadoutBarWidth}{0.65ex}}%
    }%
}

\providecommand{\ReadoutHead}[1]{}
\renewcommand{\ReadoutHead}[1]{%
    \textbf{#1}%
}

\providecommand{\ReadoutBaseline}[1]{}
\renewcommand{\ReadoutBaseline}[1]{%
    \makebox[2.65em][l]{\textcolor{black!50}{#1}}%
}

\setlength{\tabcolsep}{2pt}
\setlength{\ReadoutBarWidth}{7em}
\renewcommand{\arraystretch}{1.04}

\begin{tabularx}{\columnwidth}{
    @{}
    >{\raggedright\arraybackslash}p{0.32\columnwidth}
    >{\raggedright\arraybackslash}X
    >{\centering\arraybackslash}p{0.20\columnwidth}
    @{}
}
\arrayrulecolor{black}
\specialrule{\heavyrulewidth}{\abovetopsep}{0pt}
\arrayrulecolor{black!12}
\specialrule{\belowrulesep}{0pt}{0pt}
\arrayrulecolor{black}
\rowcolor{black!12}[\tabcolsep][\dimexpr\tabcolsep+0.4pt\relax]
\AppEdgeColor{black!12}{0pt}{\dimexpr\tabcolsep+0.4pt\relax}\ReadoutHead{Model}
& \ReadoutHead{Mean AUROC $\uparrow$}
& \AppEdgeColor{black!12}{\tabcolsep}{0pt}\ReadoutHead{Standard deviation} \\
\arrayrulecolor{black!12}
\specialrule{\aboverulesep}{0pt}{0pt}
\arrayrulecolor{black}
\specialrule{\lightrulewidth}{0pt}{\belowrulesep}
\textbf{Random BEATs}
& \ReadoutBaseline{0.704}
& \ReadoutBaseline{0.104} \\
\midrule
BEATs
& \ReadoutScore{0.734}{ReadoutBetter}{+0.030}{0.938}
& 0.093 \\
AudioMAE
& \ReadoutScore{\ReadoutBestScore{0.736}}{ReadoutBetter}{+0.032}{1.000}
& 0.125 \\
AST
& \ReadoutScore{0.709}{ReadoutBetter}{+0.005}{0.156}
& 0.156 \\
Whisper-large-v3
& \ReadoutScore{0.735}{ReadoutBetter}{+0.031}{0.969}
& 0.129 \\
Qwen2.5-Omni (audio)
& \ReadoutScore{0.730}{ReadoutBetter}{+0.026}{0.813}
& 0.110 \\
\bottomrule
\end{tabularx}

\endgroup
\end{minipage}
\endgroup\par

\end{table}

\paragraph{Four-Class Audio Material Classification.}
We also evaluate direct classification of ceramic, metal, plastic, and glass on RealImpact (Table~\ref{tab:app_audio_material_classification}).
Test objects are held out, while all four material classes are represented in training.
Under the common raw-amplitude, linear-readout setting, every pretrained encoder exceeds random-weight BEATs in both accuracy and macro-F1.
This experiment demonstrates material classification across unseen objects within familiar classes, complementing the material-held-out comparison.

\begin{table}[!t]
\par\medskip
\begingroup
\captionsetup{type=table}
\centering
\begin{minipage}{\linewidth}
\centering
\caption{
\textbf{RealImpact four-class material classification.}
Frozen encoders receive raw-amplitude recordings and use linear readouts.
Accuracy and macro-F1 are computed from pooled predictions across five object-held-out folds, covering 28 objects and 16,800 recordings.
Layer and pooling are selected by validation accuracy; Mean and Onset pool the valid two-second region and approximately the first half second, respectively.
The majority baseline always predicts ceramic.
Orange marks the best score in each metric column.
}
\label{tab:app_audio_material_classification}

\begingroup
\footnotesize
\newcommand{\AudioClassBest}[1]{{\setlength{\fboxsep}{0.5pt}\colorbox{orange!32}{\rule[-0.35ex]{0pt}{1.85ex}\textbf{#1}}}}
\setlength{\tabcolsep}{2.5pt}
\renewcommand{\arraystretch}{1.04}

\begin{tabularx}{\columnwidth}{
    @{}
    >{\raggedright\arraybackslash}p{0.30\columnwidth}
    *{4}{>{\centering\arraybackslash}X}
    @{}
}
\arrayrulecolor{black}
\specialrule{\heavyrulewidth}{\abovetopsep}{0pt}
\arrayrulecolor{black!12}
\specialrule{\belowrulesep}{0pt}{0pt}
\arrayrulecolor{black}
\rowcolor{black!12}[\tabcolsep][\dimexpr\tabcolsep+0.4pt\relax]
\AppEdgeColor{black!12}{0pt}{\dimexpr\tabcolsep+0.4pt\relax}\textbf{Model / control}
& \textbf{Pool}
& \textbf{Layer}
& \textbf{Accuracy $\uparrow$}
& \AppEdgeColor{black!12}{\tabcolsep}{0pt}\textbf{Macro-F1$\uparrow$} \\
\arrayrulecolor{black!12}
\specialrule{\aboverulesep}{0pt}{0pt}
\arrayrulecolor{black}
\specialrule{\lightrulewidth}{0pt}{\belowrulesep}
BEATs
& Onset & 4 & 0.716 & 0.615 \\
AudioMAE
& Onset & 12 & 0.687 & 0.573 \\
AST
& Mean & 12 & 0.676 & 0.595 \\
Whisper-large-v3
& Mean & 32 & \AudioClassBest{0.765} & \AudioClassBest{0.622} \\
Qwen2.5-Omni (audio)
& Onset & 8 & 0.759 & 0.615 \\
\midrule
Random BEATs
& Onset & 8 & 0.625 & 0.553 \\
Log-mel statistics
& -- & -- & 0.600 & 0.458 \\
Majority class
& -- & -- & 0.500 & 0.167 \\
\bottomrule
\end{tabularx}

\endgroup
\end{minipage}
\endgroup\par

\end{table}

\subsection{Physical States and Dynamical Factors}
\label{app:results_states}

Table~\ref{tab:genesis_per_target} reports all 26 Genesis state and parameter targets underlying Table~\ref{tab:dynamics}.
End, Mean, and Param.\ distinguish endpoint states, observation-window averages, and trajectory-level parameters.
Some target formulations coincide under the controlled dynamics: under constant velocity, mean speed equals the magnitude of the mean velocity, and in free fall, mean vertical acceleration corresponds to gravitational acceleration.
These formulations therefore yield identical scores within their scenarios.

\begin{table*}[!htbp]
\centering
\caption{
\textbf{Per-target physical-state and parameter readouts on Genesis.}
Each entry is the test $R^2$ ($\uparrow$) for one target, averaged over three grouped partitions.
Rows are grouped by scenario.
Type denotes end-of-window states (End), window-averaged states (Mean), and trajectory-level parameters (Param.).
Symbols ($\ast$ or $\dagger$) mark equivalent target formulations within their scenarios.
Lateral, depth, and vertical refer to the simulator world-coordinate $x$, $y$, and $z$ axes, respectively.
Columns follow Table~\ref{tab:dynamics}; orange marks the best score for each target, including ties.
Model configurations follow Table~\ref{tab:dynamics}.
All entries use Ridge readouts on frozen features, with the feature layer selected using validation data separately for each target and partition.
}
\label{tab:genesis_per_target}

\begingroup
\footnotesize
\newcommand{\GenesisBest}[1]{{\setlength{\fboxsep}{0.5pt}\colorbox{orange!32}{\rule[-0.35ex]{0pt}{1.85ex}\textbf{#1}}}}
\setlength{\tabcolsep}{2.5pt}
\renewcommand{\arraystretch}{1.06}

\providecommand{\GPAHead}[1]{}
\renewcommand{\GPAHead}[1]{{\scriptsize\textbf{#1}}}

\providecommand{\GPAGroup}[1]{}
\renewcommand{\GPAGroup}[1]{%
  \multicolumn{12}{@{}l@{}}{%
    \AppEdgeColor{black!8}{0pt}{0pt}$\bullet$ \textit{#1}%
  } \\%
}

\begin{tabularx}{\textwidth}{
  @{}
  >{\raggedright\arraybackslash}X
  c
  *{10}{r}
  @{}
}
\toprule

\textbf{Readout target}
& \GPAHead{Type}
& \GPAHead{WoW-1}
& \GPAHead{Cosmos}
& \GPAHead{MiniMax}
& \GPAHead{V-JEPA}
& \GPAHead{VideoMAE}
& \GPAHead{VGGT}
& \GPAHead{SAM3}
& \GPAHead{Qwen3-VL}
& \GPAHead{MoGe-2}
& \GPAHead{DINOv3} \\

\midrule
\GPAGroup{Free fall}

Height at the end of observation & End
& \GenesisBest{1.000} & \GenesisBest{1.000} & \GenesisBest{1.000} & 0.997 & 0.998 & 0.990 & 0.980 & 0.997 & 0.991 & 0.988 \\

Mean vertical acceleration$^{\dagger}$ & Mean
& \GenesisBest{0.998} & \GenesisBest{0.998} & 0.997 & 0.987 & 0.986 & 0.916 & 0.915 & 0.983 & 0.969 & 0.924 \\

Gravitational acceleration magnitude$^{\dagger}$ & Param.
& \GenesisBest{0.998} & \GenesisBest{0.998} & 0.997 & 0.987 & 0.986 & 0.916 & 0.915 & 0.983 & 0.969 & 0.924 \\

\midrule
\GPAGroup{Constant velocity}

Lateral position at the end of observation & End
& 0.986 & 0.986 & 0.985 & \GenesisBest{0.987} & 0.985 & 0.984 & 0.982 & 0.979 & 0.979 & 0.973 \\

Depth position at the end of observation & End
& 0.950 & 0.947 & 0.942 & 0.942 & 0.934 & \GenesisBest{0.974} & 0.943 & 0.919 & 0.940 & 0.938 \\

Height at the end of observation & End
& 0.993 & 0.993 & 0.993 & 0.993 & 0.991 & \GenesisBest{0.995} & 0.983 & 0.979 & 0.991 & 0.990 \\

Mean lateral velocity & Mean
& \GenesisBest{0.874} & 0.835 & 0.825 & 0.826 & 0.804 & 0.314 & 0.270 & 0.101 & 0.079 & 0.092 \\

Mean depth velocity & Mean
& 0.419 & 0.385 & 0.396 & 0.307 & 0.301 & \GenesisBest{0.726} & 0.285 & $-0.091$ & 0.388 & 0.309 \\

Mean vertical velocity & Mean
& 0.888 & 0.890 & 0.880 & 0.896 & 0.894 & \GenesisBest{0.904} & 0.617 & 0.386 & 0.842 & 0.799 \\

Mean horizontal speed & Mean
& \GenesisBest{0.550} & 0.449 & 0.439 & 0.462 & 0.405 & $-0.333$ & 0.045 & 0.380 & $-0.225$ & $-0.268$ \\

Mean vertical speed & Mean
& 0.519 & \GenesisBest{0.548} & 0.462 & 0.447 & 0.369 & $-0.180$ & $-0.247$ & 0.108 & $-0.025$ & 0.012 \\

Mean speed$^{\ast}$ & Mean
& \GenesisBest{0.560} & 0.454 & 0.529 & 0.463 & 0.397 & $-0.454$ & $-0.048$ & 0.519 & $-0.271$ & $-0.179$ \\

Magnitude of the mean velocity vector$^{\ast}$ & Mean
& \GenesisBest{0.560} & 0.454 & 0.529 & 0.463 & 0.397 & $-0.454$ & $-0.048$ & 0.519 & $-0.271$ & $-0.179$ \\

\midrule
\GPAGroup{Varying direction}

Mean speed & Mean
& \GenesisBest{0.962} & 0.955 & 0.828 & 0.832 & 0.840 & 0.755 & 0.460 & 0.588 & 0.868 & 0.337 \\

\midrule
\GPAGroup{Varying friction}

Mean speed & Mean
& \GenesisBest{1.000} & \GenesisBest{1.000} & \GenesisBest{1.000} & 0.996 & 0.998 & 0.995 & 0.991 & 0.995 & 0.996 & 0.989 \\

Friction coefficient & Param.
& 0.992 & 0.996 & \GenesisBest{0.997} & 0.970 & 0.959 & 0.937 & 0.952 & 0.967 & 0.931 & 0.923 \\

\midrule
\GPAGroup{Sustained push}

Mean lateral acceleration & Mean
& 0.769 & \GenesisBest{0.821} & 0.522 & 0.628 & 0.645 & 0.803 & 0.721 & 0.655 & 0.715 & 0.722 \\

Mean depth acceleration & Mean
& $-0.055$ & 0.409 & $-0.690$ & $-0.665$ & $-0.513$ & \GenesisBest{0.702} & $-0.006$ & $-0.727$ & 0.148 & $-0.323$ \\

Mean vertical acceleration & Mean
& \GenesisBest{0.895} & 0.865 & 0.779 & 0.876 & 0.753 & 0.861 & 0.762 & 0.667 & 0.814 & 0.664 \\

Magnitude of the mean acceleration vector & Mean
& 0.758 & 0.770 & 0.744 & \GenesisBest{0.778} & 0.677 & 0.430 & 0.526 & 0.717 & 0.435 & 0.572 \\

\midrule
\GPAGroup{Varying force}

Applied force magnitude & Param.
& 0.953 & \GenesisBest{0.957} & 0.953 & 0.935 & 0.935 & 0.758 & 0.820 & 0.897 & 0.799 & 0.687 \\

\midrule
\GPAGroup{Varying mass}

Object mass ($\log_{10}$) & Param.
& 0.980 & \GenesisBest{0.982} & 0.977 & 0.966 & 0.975 & 0.710 & 0.677 & 0.931 & 0.509 & 0.593 \\

\midrule
\GPAGroup{Rotation}

Mean angular speed & Mean
& \GenesisBest{0.999} & 0.998 & 0.997 & 0.998 & 0.998 & 0.054 & 0.113 & 0.998 & 0.088 & 0.100 \\

Mean signed angular velocity & Mean
& 0.994 & 0.991 & \GenesisBest{0.997} & 0.990 & 0.995 & 0.051 & 0.143 & 0.797 & 0.077 & 0.088 \\

Signed angular velocity at the end of observation & End
& 0.970 & 0.964 & 0.953 & 0.958 & \GenesisBest{0.978} & 0.089 & 0.181 & 0.682 & 0.115 & 0.118 \\

Rotational damping coefficient & Param.
& \GenesisBest{0.996} & 0.989 & 0.974 & 0.978 & 0.976 & 0.024 & 0.077 & 0.928 & 0.063 & 0.076 \\

\bottomrule
\end{tabularx}

\endgroup
\end{table*}

\noindent

\paragraph{Motion-Direction Readouts on Genesis.}
Table~\ref{tab:app_genesis_direction} reports horizontal motion-direction readouts for the six models used in the readout, layer, and intervention analyses.
Direction features subtract pooled features from the first half of the observation window from those of the second half.
Ridge predicts the sine and cosine of the direction angle, with layer and regularization selected on validation data for each partition.
Angular errors differ across model families: LTX-2.5 and Cosmos stay near 2$^\circ$, V-JEPA~2.1 and VGGT near 4$^\circ$, and Qwen3-VL reaches 13.5$^\circ$, against about 90$^\circ$ for a constant prediction.
The direction readouts show that ordered changes in frame-wise features can carry useful motion information.
Together with the velocity results, they distinguish access to motion direction from accurate recovery of velocity components.

\begin{table}[!t]
\par\medskip
\begingroup
\captionsetup{type=table}
\centering
\begin{minipage}{\linewidth}
\centering
\caption{
\textbf{Genesis motion-direction readouts.}
Angular mean absolute error (MAE) and 95\% CIs are reported in degrees; lower is better.
Means average three partitions sharing 128 test trajectories, with 64 training and 32 validation trajectories per partition.
Orange marks the lowest MAE.
}
\label{tab:app_genesis_direction}

\begingroup
\footnotesize
\newcommand{\DirectionBest}[1]{{\setlength{\fboxsep}{0.5pt}\colorbox{orange!32}{\rule[-0.35ex]{0pt}{1.85ex}\textbf{#1}}}}
\setlength{\tabcolsep}{3pt}
\renewcommand{\arraystretch}{1.04}

\begin{tabularx}{\columnwidth}{
    @{}
    >{\raggedright\arraybackslash}p{0.32\columnwidth}
    *{2}{>{\centering\arraybackslash}X}
    @{}
}
\arrayrulecolor{black}
\specialrule{\heavyrulewidth}{\abovetopsep}{0pt}
\arrayrulecolor{black!12}
\specialrule{\belowrulesep}{0pt}{0pt}
\arrayrulecolor{black}
\rowcolor{black!12}[\tabcolsep][\dimexpr\tabcolsep+0.4pt\relax]
\AppEdgeColor{black!12}{0pt}{\dimexpr\tabcolsep+0.4pt\relax}\textbf{Model}
& \textbf{MAE (${}^\circ$)$\downarrow$}
& \AppEdgeColor{black!12}{\tabcolsep}{0pt}\textbf{95\% CI} \\
\arrayrulecolor{black!12}
\specialrule{\aboverulesep}{0pt}{0pt}
\arrayrulecolor{black}
\specialrule{\lightrulewidth}{0pt}{\belowrulesep}
DINOv3 ViT-L/16
& 7.114 & [6.530, 7.670] \\
V-JEPA~2.1 ViT-L
& 4.013 & [3.639, 4.450] \\
Qwen3-VL-8B (visual)
& 13.519 & [12.064, 14.993] \\
VGGT-1B
& 4.350 & [3.924, 4.770] \\
LTX-2.5
& \DirectionBest{1.378} & [1.282, 1.483] \\
Cosmos-Predict2.5-2B
& 2.126 & [1.918, 2.331] \\
\bottomrule
\end{tabularx}

\endgroup
\end{minipage}
\endgroup\par

\end{table}

\paragraph{Observed Mean Speed on Physion++.}
We predict the target object's average speed during the observed portion of each Physion++ video (Table~\ref{tab:app_physion_speed}).
Because typical speeds differ strongly across scenes, the scene-mean control alone reaches an overall $R^2$ of 0.865.
We therefore also report scene-demeaned $R^2$, which subtracts within-scene means from targets and predictions separately before pooling the ten scenes (Appendix~\ref{app:continuous_metrics}).
All displayed encoders exceed the scene-mean control overall and retain scene-demeaned scores of 0.614--0.778, so part of the within-scene speed variation is also recoverable.

\begin{table}[!t]
\par\medskip
\begingroup
\captionsetup{type=table}
\centering
\begin{minipage}{\linewidth}
\centering
\caption{
\textbf{Observed mean-speed readouts on Physion++.}
Ridge configurations are selected by cross-validation on 800 readout clips and evaluated on 768 official test clips across ten scenes.
Both metrics use the same predictions.
The scene-mean control uses means estimated from the readout set.
V-JEPA~2 uses the 256-resolution checkpoint with 384-pixel inputs.
Orange marks the best score in each metric column.
}
\label{tab:app_physion_speed}

\begingroup
\footnotesize
\newcommand{\SpeedBest}[1]{{\setlength{\fboxsep}{0.5pt}\colorbox{orange!32}{\rule[-0.35ex]{0pt}{1.85ex}\textbf{#1}}}}
\setlength{\tabcolsep}{3pt}
\renewcommand{\arraystretch}{1.04}

\begin{tabularx}{\columnwidth}{
    @{}
    >{\raggedright\arraybackslash}p{0.32\columnwidth}
    *{2}{>{\centering\arraybackslash}X}
    @{}
}
\arrayrulecolor{black}
\specialrule{\heavyrulewidth}{\abovetopsep}{0pt}
\arrayrulecolor{black!12}
\specialrule{\belowrulesep}{0pt}{0pt}
\arrayrulecolor{black}
\rowcolor{black!12}[\tabcolsep][\dimexpr\tabcolsep+0.4pt\relax]
\AppEdgeColor{black!12}{0pt}{\dimexpr\tabcolsep+0.4pt\relax}\textbf{Model / control}
& \textbf{Overall $R^2\uparrow$}
& \AppEdgeColor{black!12}{\tabcolsep}{0pt}\textbf{Scene-demeaned $R^2\uparrow$} \\
\arrayrulecolor{black!12}
\specialrule{\aboverulesep}{0pt}{0pt}
\arrayrulecolor{black}
\specialrule{\lightrulewidth}{0pt}{\belowrulesep}
V-JEPA~2 ViT-L
& 0.966 & 0.744 \\
V-JEPA~2.1 ViT-L
& 0.964 & 0.746 \\
VideoMAEv2 ViT-g
& \SpeedBest{0.970} & \SpeedBest{0.778} \\
VideoPrism Large
& 0.958 & 0.712 \\
Qwen3-VL-8B (visual)
& 0.939 & 0.614 \\
\midrule
Scene mean
& 0.865 & 0.000 \\
\bottomrule
\end{tabularx}

\endgroup
\end{minipage}
\endgroup\par

\end{table}

\paragraph{Audio Distance Classification.}
We classify four horizontal source--microphone distance bins from central-microphone RealImpact recordings, using raw amplitudes and object-held-out evaluation (Table~\ref{tab:app_audio_distance_classification}).
All pretrained encoders exceed random-weight BEATs under the same linear-readout protocol.
The stronger encoders also outperform the RMS-level control, showing the value of acoustic features beyond a single loudness statistic, while log-mel statistics remain competitive with several encoders.

\begin{table}[!htbp]
\centering

\centering
\caption{
\textbf{RealImpact four-bin distance classification.}
The distance bins are approximately 0.23, 0.56, 0.90, and 1.23~m, and the central microphone provides 1,360 recordings from 34 objects.
All rows use raw amplitudes and linear readouts, with layer and pooling selected by validation accuracy.
Accuracy is the mean $\pm$ standard deviation (SD) over five object-held-out folds and three seeds.
Mean and Onset pool the valid two-second region and approximately the first half second, respectively; chance accuracy is 0.250.
Orange marks the highest mean accuracy.
}
\label{tab:app_audio_distance_classification}
\vspace{-2mm}

\begingroup
\footnotesize
\newcommand{\DistanceBest}[1]{{\setlength{\fboxsep}{0.5pt}\colorbox{orange!32}{\rule[-0.35ex]{0pt}{1.85ex}\textbf{#1}}}}
\setlength{\tabcolsep}{4pt}
\renewcommand{\arraystretch}{0.88}
\setlength{\aboverulesep}{0.6pt}
\setlength{\belowrulesep}{0.6pt}

\begin{tabularx}{\columnwidth}{
    @{}
    >{\raggedright\arraybackslash}p{0.32\columnwidth}
    >{\centering\arraybackslash}p{0.16\columnwidth}
    >{\centering\arraybackslash}p{0.14\columnwidth}
    >{\centering\arraybackslash}X
    @{}
}
\arrayrulecolor{black}
\specialrule{\heavyrulewidth}{\abovetopsep}{0pt}
\arrayrulecolor{black!12}
\specialrule{\belowrulesep}{0pt}{0pt}
\arrayrulecolor{black}
\rowcolor{black!12}[\tabcolsep][\dimexpr\tabcolsep+0.4pt\relax]
\AppEdgeColor{black!12}{0pt}{\dimexpr\tabcolsep+0.4pt\relax}\textbf{Model / control}
& \textbf{Pool}
& \textbf{Layer}
& \AppEdgeColor{black!12}{\tabcolsep}{0pt}\textbf{Accuracy$\uparrow$} \\
\arrayrulecolor{black!12}
\specialrule{\aboverulesep}{0pt}{0pt}
\arrayrulecolor{black}
\specialrule{\lightrulewidth}{0pt}{\belowrulesep}
BEATs
& Mean & 8 & $0.487 \pm 0.041$ \\
AudioMAE
& Onset & 4 & $0.394 \pm 0.026$ \\
AST
& Onset & 4 & $0.438 \pm 0.039$ \\
Whisper-large-v3
& Mean & 24 & $\text{\DistanceBest{0.540}} \pm 0.049$ \\
Qwen2.5-Omni (audio)
& Mean & 32 & $0.535 \pm 0.080$ \\
\midrule
Random BEATs
& Mean & 8 & $0.316 \pm 0.038$ \\
Log-mel statistics
& -- & -- & $0.418 \pm 0.051$ \\
RMS level
& -- & -- & $0.349 \pm 0.038$ \\
\bottomrule
\end{tabularx}

\endgroup

\end{table}

\subsection{Physical Events and Future Prediction}
\label{app:results_consistency}

This subsection examines how temporal aggregation and feature geometry relate to the IntPhys2 results in Table~\ref{tab:events_future}.

\paragraph{Temporal Readout Design.}
Table~\ref{tab:app_intphys_readouts} compares four supervised readouts on frozen IntPhys2 features under the same grouped outer evaluation.
The summary-statistics MLP remains near chance for every model.
Attentive aggregation improves LTX-2.5, Cosmos, and Qwen3-VL over log-sum-exp, while V-JEPA~2.1 favors log-sum-exp.
Thus, temporal aggregation affects the accessibility of physical-consistency information differently across models; DINOv3 and VGGT remain near chance across all four designs.

\begin{table}[!t]
\centering

\centering
\caption{
\textbf{IntPhys2 overall AUROC under different temporal readouts.}
For each repetition, predictions are pooled across outer folds and physical laws before computing AUROC, and entries average three repetitions.
Mean linear uses temporally averaged features; Stats MLP uses temporal summary statistics; LSE denotes the primary log-sum-exp readout; Attention denotes attentive aggregation.
The main-text consistency comparison (Table~\ref{tab:events_future}) uses LSE for all six models.
}
\label{tab:app_intphys_readouts}

\begingroup
\footnotesize
\setlength{\tabcolsep}{2pt}
\renewcommand{\arraystretch}{1.06}
\setlength{\aboverulesep}{0.6pt}
\setlength{\belowrulesep}{0.6pt}

\begin{tabularx}{\linewidth}{@{}>{\raggedright\arraybackslash}p{.30\linewidth}*{4}{>{\centering\arraybackslash}X}@{}}
\arrayrulecolor{black}
\specialrule{\heavyrulewidth}{\abovetopsep}{0pt}
\arrayrulecolor{black!12}
\specialrule{\belowrulesep}{0pt}{0pt}
\arrayrulecolor{black}
\rowcolor{black!12}[\tabcolsep][\dimexpr\tabcolsep+0.4pt\relax]
\AppEdgeColor{black!12}{0pt}{\dimexpr\tabcolsep+0.4pt\relax}\textbf{Model}
& \textbf{Mean linear}
& \textbf{Stats MLP}
& \textbf{LSE}
& \AppEdgeColor{black!12}{\tabcolsep}{0pt}\textbf{Attention} \\
\arrayrulecolor{black!12}
\specialrule{\aboverulesep}{0pt}{0pt}
\arrayrulecolor{black}
\specialrule{\lightrulewidth}{0pt}{\belowrulesep}
DINOv3 ViT-L/16 & 0.511 & 0.499 & 0.506 & 0.504 \\
V-JEPA~2.1 ViT-L & 0.564 & 0.500 & 0.666 & 0.596 \\
Qwen3-VL-8B (visual) & 0.510 & 0.500 & 0.519 & 0.603 \\
VGGT-1B & 0.505 & 0.501 & 0.519 & 0.523 \\
LTX-2.5 & 0.639 & 0.505 & 0.707 & 0.769 \\
Cosmos-Predict2.5-2B & 0.621 & 0.513 & 0.716 & 0.757 \\
\bottomrule
\end{tabularx}

\endgroup

\end{table}

\begin{figure*}[!t]
\centering
\begin{minipage}[t]{.48\textwidth}
\vspace{0pt}
\centering
\includegraphics[width=\linewidth]{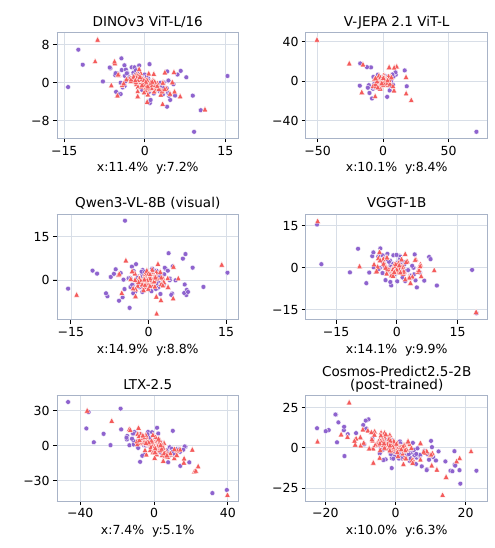}
\captionsetup{skip=3pt}
\caption{\textbf{PCA visualization of object permanence in IntPhys2.}
Each panel shows one model; purple circles and red triangles denote possible and impossible clips. Axes are PC1 and PC2; $x/y$ report explained variance.
}
\label{fig:intphys2_pca_01}
\end{minipage}
\hfill
\begin{minipage}[t]{.48\textwidth}
\vspace{0pt}
\centering
\includegraphics[width=\linewidth]{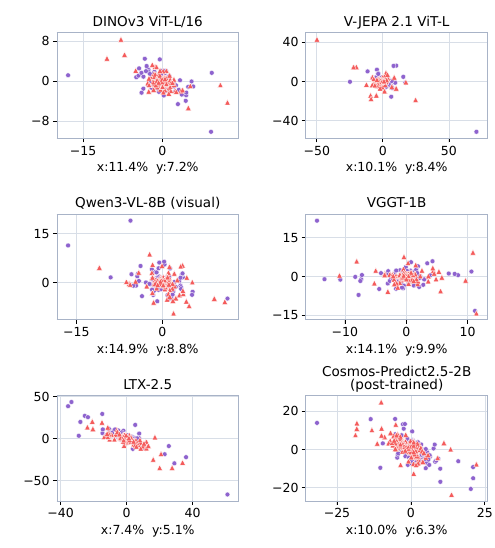}
\captionsetup{skip=3pt}
\caption{\textbf{PCA visualization of property consistency in IntPhys2.}
Panels, markers, and axes follow Fig.~\ref{fig:intphys2_pca_01}.
}
\label{fig:intphys2_pca_02}
\end{minipage}
\end{figure*}

\begin{figure*}[!htbp]
\centering
\begin{minipage}[t]{.48\textwidth}
\vspace{0pt}
\centering
\includegraphics[width=\linewidth]{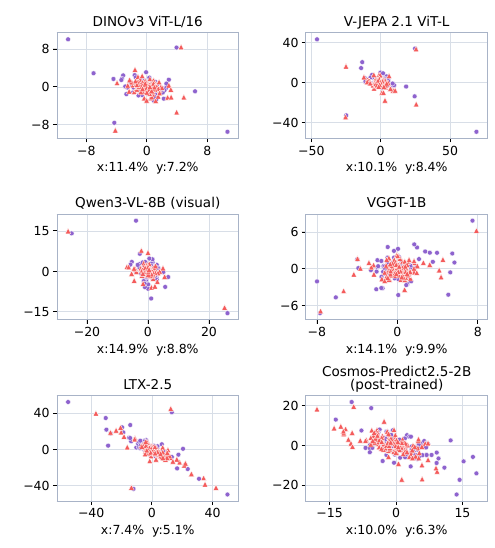}
\captionsetup{skip=3pt}
\caption{\textbf{PCA visualization of spatiotemporal continuity in IntPhys2.}
Panels, markers, and axes follow Fig.~\ref{fig:intphys2_pca_01}.
}
\label{fig:intphys2_pca_03}
\end{minipage}
\hfill
\begin{minipage}[t]{.48\textwidth}
\vspace{0pt}
\centering
\includegraphics[width=\linewidth]{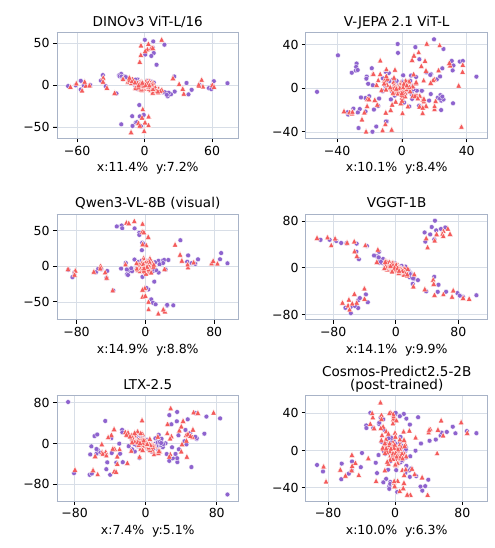}
\captionsetup{skip=3pt}
\caption{\textbf{PCA visualization of non-penetration in IntPhys2.}
Panels, markers, and axes follow Fig.~\ref{fig:intphys2_pca_01}.
}
\label{fig:intphys2_pca_04}
\end{minipage}
\end{figure*}

\paragraph{Feature-Space Visualizations.}
\label{app:intphys2_features}
Figs.~\ref{fig:intphys2_pca_01}-\ref{fig:intphys2_pca_04} visualize frozen clip representations for object permanence, property consistency, spatiotemporal continuity, and non-penetration in IntPhys2.
Each panel uses the layer most often selected by the LSE readout, averages features over time, and subtracts the mean of each matched quadruplet, removing the layout and appearance variance shared by the four clips of a scene and leaving only the within-scene differences between possible and impossible events.
The centered features are projected onto the first two principal components (PCs) fitted on all 1,012 clips; the two PCs retain 12.5-24.0\% of the feature variance.
Even in this favorable setting, possible and impossible clips overlap substantially.
The best single PC axis, with its sign chosen freely, separates them with an AUROC of at most 0.672 (Cosmos, property consistency) and below 0.57 for DINOv3, Qwen3-VL, and VGGT across all laws; this is an optimistic bound on the separation visible in the plots.
The overlap agrees with the Mean linear column of Table~\ref{tab:app_intphys_readouts}, where supervised linear readouts on the same time-averaged features reach only 0.505--0.639.
The temporal readouts in the same table show where this information resides.
Scoring and aggregating features over time raises LTX-2.5, Cosmos, and V-JEPA~2.1 to 0.666-0.769 and Qwen3-VL to 0.603, whereas DINOv3 and VGGT remain within 0.03 of chance under every readout.
Physical-consistency information is present only in the temporally pretrained models, since DINOv3 and VGGT stay at chance under every readout. 
Within those models, averaging features over time hides this information, whereas scoring each time step and aggregating the scores exposes it.
The representations themselves thus do not make the violating moments prominent; isolating them is left to the readout, which points to a limited level of understanding of the underlying physics.

\subsection{Observation Controls and Generalization}
\label{app:results_controls}

\begin{table*}[!t]
\centering
\begingroup
\newcommand{\SGroup}[1]{\underline{\makebox[\dimexpr2\Svaluewidth+2\tabcolsep-4pt\relax]{\shortstack{#1}}}}
\fontsize{8.5}{10.2}\selectfont
\setlength{\tabcolsep}{2pt}
\renewcommand{\arraystretch}{1.02}

\ifdefined\Sfullwidth\else\newlength{\Sfullwidth}\fi
\ifdefined\Slabelwidth\else\newlength{\Slabelwidth}\fi
\ifdefined\Svaluewidth\else\newlength{\Svaluewidth}\fi
\setlength{\Sfullwidth}{\textwidth}
\setlength{\Slabelwidth}{0.16\Sfullwidth}
\setlength{\Svaluewidth}{\dimexpr(\Sfullwidth-\Slabelwidth-24\tabcolsep)/12\relax}

\newcommand{\Sscore}[1]{{\fontencoding{OT1}\fontfamily{ptm}\mdseries\upshape\selectfont #1}}
\newcommand{\Sbaseline}[1]{\Sscore{\textcolor{black!50}{#1}}}

\newcommand{\SHeader}{%
\arrayrulecolor{black}
\specialrule{\heavyrulewidth}{\abovetopsep}{0pt}
\arrayrulecolor{black!12}
\specialrule{\belowrulesep}{0pt}{0pt}
\arrayrulecolor{black}
\rowcolor{black!12}[\tabcolsep][\dimexpr\tabcolsep+0.4pt\relax]
\AppEdgeColor{black!12}{0pt}{\dimexpr\tabcolsep+0.4pt\relax}& \multicolumn{2}{c}{\SGroup{\textbf{Mass}\\$R^2\uparrow$}}
& \multicolumn{2}{c}{\SGroup{\textbf{Material}\\BA $\uparrow$}}
& \multicolumn{2}{c}{\SGroup{\textbf{Mean speed}\\$R^2\uparrow$}}
& \multicolumn{2}{c}{\SGroup{\textbf{Friction $\mu$}\\$R^2\uparrow$}}
& \multicolumn{2}{c}{\SGroup{\textbf{Signed $v_x$}\\$R^2\uparrow$}}
& \multicolumn{2}{c@{}}{\AppEdgeColor{black!12}{\tabcolsep}{0pt}\SGroup{\textbf{Signed $v_y$}\\$R^2\uparrow$}} \\
\rowcolor{black!12}[\tabcolsep][\dimexpr\tabcolsep+0.4pt\relax]
\AppEdgeColor{black!12}{0pt}{\dimexpr\tabcolsep+0.4pt\relax}\textbf{Observation}
& \multicolumn{1}{c}{Fixed} & \multicolumn{1}{c}{Refit}
& \multicolumn{1}{c}{Fixed} & \multicolumn{1}{c}{Refit}
& \multicolumn{1}{c}{Fixed} & \multicolumn{1}{c}{Refit}
& \multicolumn{1}{c}{Fixed} & \multicolumn{1}{c}{Refit}
& \multicolumn{1}{c}{Fixed} & \multicolumn{1}{c}{Refit}
& \multicolumn{1}{c}{Fixed} & \multicolumn{1}{c@{}}{\AppEdgeColor{black!12}{\tabcolsep}{0pt}Refit} \\
\arrayrulecolor{black!12}
\specialrule{\aboverulesep}{0pt}{0pt}
\arrayrulecolor{black}
\specialrule{\lightrulewidth}{0pt}{\belowrulesep}}

\caption{\textbf{Physical readouts under observation changes on Genesis.}
All results use MLP readouts and are averaged over three grouped partitions.
Fixed keeps the original selected layer, preprocessing, and trained readout; Refit selects and trains the readout pipeline on the corresponding changed-condition training and validation data.
Material uses six-class balanced accuracy (BA; chance $1/6$); other targets use test $R^2$.
Inputs use frames 0--31 (0--32 for LTX-2.5 and Cosmos).
Higher values are better.
}
\label{tab:observational_cues_mlp}

\begin{tabular}{%
  @{}>{\raggedright\arraybackslash}p{\Slabelwidth}%
  *{12}{>{\raggedleft\arraybackslash}p{\Svaluewidth}}@{}%
}
\SHeader

\multicolumn{13}{@{}l}{$\bullet$ \textbf{DINOv3 ViT-L/16}} \\*
\rowcolor{black!8}[\tabcolsep][\dimexpr\tabcolsep+0.4pt\relax]
\AppEdgeColor{black!8}{0pt}{\dimexpr\tabcolsep+0.4pt\relax}Original & \Sbaseline{0.492} & \Sbaseline{0.492} & \Sbaseline{1.000} & \Sbaseline{1.000} & \Sbaseline{0.988} & \Sbaseline{0.988} & \Sbaseline{0.959} & \Sbaseline{0.959} & \Sbaseline{0.832} & \Sbaseline{0.832} & \Sbaseline{0.183} & \AppEdgeColor{black!8}{\tabcolsep}{0pt}\Sbaseline{0.183} \\*
First frame & \Sscore{-8.036} & \Sscore{0.000} & \Sscore{1.000} & \Sscore{1.000} & \Sscore{-7.031} & \Sscore{-0.012} & \Sscore{-12.561} & \Sscore{0.000} & \Sscore{-0.747} & \Sscore{-0.125} & \Sscore{-4.829} & \Sscore{-0.026} \\*
Last frame & \Sscore{-17.359} & \Sscore{0.869} & \Sscore{1.000} & \Sscore{1.000} & \Sscore{-12.281} & \Sscore{0.969} & \Sscore{-9.953} & \Sscore{0.946} & \Sscore{-0.482} & \Sscore{0.307} & \Sscore{-3.676} & \Sscore{-0.053} \\*
Two-frame block shuffle & \Sscore{0.492} & \Sscore{0.492} & \Sscore{1.000} & \Sscore{1.000} & \Sscore{0.988} & \Sscore{0.988} & \Sscore{0.959} & \Sscore{0.959} & \Sscore{0.832} & \Sscore{0.832} & \Sscore{0.183} & \Sscore{0.183} \\*
Reversed & \Sscore{0.492} & \Sscore{0.492} & \Sscore{1.000} & \Sscore{1.000} & \Sscore{0.988} & \Sscore{0.988} & \Sscore{0.959} & \Sscore{0.959} & \Sscore{0.832} & \Sscore{0.832} & \Sscore{0.183} & \Sscore{0.183} \\*
Yaw $35^\circ$ & \Sscore{-2.273} & \Sscore{0.708} & \Sscore{1.000} & \Sscore{1.000} & \Sscore{0.131} & \Sscore{0.992} & \Sscore{-0.857} & \Sscore{0.930} & \Sscore{-0.863} & \Sscore{-0.031} & \Sscore{-14.910} & \Sscore{0.729} \\*
Elev.\ $15^\circ$ & \Sscore{-0.623} & \Sscore{-0.463} & \Sscore{1.000} & \Sscore{1.000} & \Sscore{0.520} & \Sscore{0.991} & \Sscore{0.438} & \Sscore{0.948} & \Sscore{-4.448} & \Sscore{0.858} & \Sscore{-8.267} & \Sscore{0.411} \\*
Box: new trials & \Sscore{-2.377} & \Sscore{0.766} & \Sscore{1.000} & \Sscore{1.000} & \Sscore{0.679} & \Sscore{0.990} & \Sscore{-1.337} & \Sscore{0.966} & \Sscore{-5.220} & \Sscore{0.791} & \Sscore{-7.886} & \Sscore{0.389} \\*
Cylinder & \Sscore{-48.088} & \Sscore{0.726} & \Sscore{0.912} & \Sscore{1.000} & \Sscore{-0.737} & \Sscore{0.993} & \Sscore{-27.382} & \Sscore{0.931} & \Sscore{-49.298} & \Sscore{0.794} & \Sscore{-43.964} & \Sscore{0.381} \\
\addlinespace[4pt]
\multicolumn{13}{@{}l}{$\bullet$ \textbf{V-JEPA 2.1 ViT-L}} \\*
\rowcolor{black!8}[\tabcolsep][\dimexpr\tabcolsep+0.4pt\relax]
\AppEdgeColor{black!8}{0pt}{\dimexpr\tabcolsep+0.4pt\relax}Original & \Sbaseline{0.946} & \Sbaseline{0.946} & \Sbaseline{1.000} & \Sbaseline{1.000} & \Sbaseline{0.992} & \Sbaseline{0.992} & \Sbaseline{0.970} & \Sbaseline{0.970} & \Sbaseline{0.844} & \Sbaseline{0.844} & \Sbaseline{0.478} & \AppEdgeColor{black!8}{\tabcolsep}{0pt}\Sbaseline{0.478} \\*
First frame & \Sscore{-0.570} & \Sscore{0.000} & \Sscore{0.528} & \Sscore{1.000} & \Sscore{-5.825} & \Sscore{-0.012} & \Sscore{-5.634} & \Sscore{0.000} & \Sscore{-1.209} & \Sscore{-0.125} & \Sscore{-7.504} & \Sscore{-0.027} \\*
Last frame & \Sscore{-0.168} & \Sscore{0.722} & \Sscore{0.690} & \Sscore{1.000} & \Sscore{0.275} & \Sscore{0.951} & \Sscore{-1.312} & \Sscore{0.908} & \Sscore{-1.209} & \Sscore{0.366} & \Sscore{-10.779} & \Sscore{-0.066} \\*
Two-frame block shuffle & \Sscore{-1.350} & \Sscore{0.969} & \Sscore{1.000} & \Sscore{1.000} & \Sscore{0.680} & \Sscore{0.989} & \Sscore{0.391} & \Sscore{0.962} & \Sscore{0.062} & \Sscore{0.854} & \Sscore{-2.655} & \Sscore{0.316} \\*
Reversed & \Sscore{0.772} & \Sscore{0.946} & \Sscore{1.000} & \Sscore{1.000} & \Sscore{0.855} & \Sscore{0.992} & \Sscore{0.710} & \Sscore{0.974} & \Sscore{-2.160} & \Sscore{0.889} & \Sscore{-2.869} & \Sscore{0.458} \\*
Yaw $35^\circ$ & \Sscore{0.781} & \Sscore{0.954} & \Sscore{0.991} & \Sscore{1.000} & \Sscore{0.753} & \Sscore{0.997} & \Sscore{-3.128} & \Sscore{0.981} & \Sscore{0.256} & \Sscore{0.421} & \Sscore{-0.045} & \Sscore{0.773} \\*
Elev.\ $15^\circ$ & \Sscore{0.686} & \Sscore{0.950} & \Sscore{1.000} & \Sscore{1.000} & \Sscore{0.951} & \Sscore{0.995} & \Sscore{0.913} & \Sscore{0.981} & \Sscore{0.705} & \Sscore{0.919} & \Sscore{0.084} & \Sscore{0.655} \\*
Box: new trials & \Sscore{0.666} & \Sscore{0.959} & \Sscore{1.000} & \Sscore{1.000} & \Sscore{0.955} & \Sscore{0.994} & \Sscore{0.927} & \Sscore{0.992} & \Sscore{0.771} & \Sscore{0.871} & \Sscore{-0.526} & \Sscore{0.661} \\*
Cylinder & \Sscore{-0.554} & \Sscore{0.949} & \Sscore{0.731} & \Sscore{1.000} & \Sscore{0.783} & \Sscore{0.996} & \Sscore{-0.247} & \Sscore{0.990} & \Sscore{0.604} & \Sscore{0.929} & \Sscore{-0.890} & \Sscore{0.469} \\
\addlinespace[4pt]
\multicolumn{13}{@{}l}{$\bullet$ \textbf{Qwen3-VL-8B (visual)}} \\*
\rowcolor{black!8}[\tabcolsep][\dimexpr\tabcolsep+0.4pt\relax]
\AppEdgeColor{black!8}{0pt}{\dimexpr\tabcolsep+0.4pt\relax}Original & \Sbaseline{0.929} & \Sbaseline{0.929} & \Sbaseline{1.000} & \Sbaseline{1.000} & \Sbaseline{0.997} & \Sbaseline{0.997} & \Sbaseline{0.984} & \Sbaseline{0.984} & \Sbaseline{0.484} & \Sbaseline{0.484} & \Sbaseline{-0.001} & \AppEdgeColor{black!8}{\tabcolsep}{0pt}\Sbaseline{-0.001} \\*
First frame & \Sscore{-2.122} & \Sscore{-0.001} & \Sscore{0.796} & \Sscore{1.000} & \Sscore{-17.598} & \Sscore{-0.012} & \Sscore{-20.701} & \Sscore{0.000} & \Sscore{-1.713} & \Sscore{-0.127} & \Sscore{-1.763} & \Sscore{-0.028} \\*
Last frame & \Sscore{-1.240} & \Sscore{0.776} & \Sscore{0.977} & \Sscore{1.000} & \Sscore{-4.674} & \Sscore{0.962} & \Sscore{-17.065} & \Sscore{0.913} & \Sscore{-1.732} & \Sscore{-0.046} & \Sscore{-2.345} & \Sscore{-0.312} \\*
Two-frame block shuffle & \Sscore{0.929} & \Sscore{0.929} & \Sscore{1.000} & \Sscore{1.000} & \Sscore{0.997} & \Sscore{0.997} & \Sscore{0.984} & \Sscore{0.984} & \Sscore{0.484} & \Sscore{0.484} & \Sscore{-0.001} & \Sscore{-0.007} \\*
Reversed & \Sscore{0.920} & \Sscore{0.945} & \Sscore{1.000} & \Sscore{1.000} & \Sscore{0.989} & \Sscore{0.996} & \Sscore{0.974} & \Sscore{0.982} & \Sscore{0.505} & \Sscore{0.510} & \Sscore{-0.002} & \Sscore{-0.032} \\*
Yaw $35^\circ$ & \Sscore{0.377} & \Sscore{0.896} & \Sscore{0.995} & \Sscore{1.000} & \Sscore{0.468} & \Sscore{0.997} & \Sscore{0.387} & \Sscore{0.977} & \Sscore{-2.250} & \Sscore{0.058} & \Sscore{-6.406} & \Sscore{0.357} \\*
Elev.\ $15^\circ$ & \Sscore{0.860} & \Sscore{0.876} & \Sscore{1.000} & \Sscore{1.000} & \Sscore{0.957} & \Sscore{0.997} & \Sscore{0.891} & \Sscore{0.983} & \Sscore{-5.513} & \Sscore{0.626} & \Sscore{-1.455} & \Sscore{0.309} \\*
Box: new trials & \Sscore{0.826} & \Sscore{0.917} & \Sscore{1.000} & \Sscore{1.000} & \Sscore{0.760} & \Sscore{0.997} & \Sscore{0.665} & \Sscore{0.989} & \Sscore{0.364} & \Sscore{0.533} & \Sscore{-0.339} & \Sscore{-0.099} \\*
Cylinder & \Sscore{0.671} & \Sscore{0.931} & \Sscore{0.792} & \Sscore{1.000} & \Sscore{0.537} & \Sscore{0.995} & \Sscore{0.282} & \Sscore{0.990} & \Sscore{-0.721} & \Sscore{0.481} & \Sscore{-41.046} & \Sscore{0.070} \\

\bottomrule
\end{tabular}
\endgroup
\end{table*}

\begin{table*}[!htbp]
\centering
\begingroup
\newcommand{\SGroup}[1]{\underline{\makebox[\dimexpr2\Svaluewidth+2\tabcolsep-4pt\relax]{\shortstack{#1}}}}
\fontsize{8.5}{10.2}\selectfont
\setlength{\tabcolsep}{2pt}
\renewcommand{\arraystretch}{1.02}

\ifdefined\Sfullwidth\else\newlength{\Sfullwidth}\fi
\ifdefined\Slabelwidth\else\newlength{\Slabelwidth}\fi
\ifdefined\Svaluewidth\else\newlength{\Svaluewidth}\fi
\setlength{\Sfullwidth}{\textwidth}
\setlength{\Slabelwidth}{0.16\Sfullwidth}
\setlength{\Svaluewidth}{\dimexpr(\Sfullwidth-\Slabelwidth-24\tabcolsep)/12\relax}

\newcommand{\Sscore}[1]{{\fontencoding{OT1}\fontfamily{ptm}\mdseries\upshape\selectfont #1}}
\newcommand{\Sbaseline}[1]{\Sscore{\textcolor{black!50}{#1}}}

\newcommand{\SHeader}{%
\arrayrulecolor{black}
\specialrule{\heavyrulewidth}{\abovetopsep}{0pt}
\arrayrulecolor{black!12}
\specialrule{\belowrulesep}{0pt}{0pt}
\arrayrulecolor{black}
\rowcolor{black!12}[\tabcolsep][\dimexpr\tabcolsep+0.4pt\relax]
\AppEdgeColor{black!12}{0pt}{\dimexpr\tabcolsep+0.4pt\relax}& \multicolumn{2}{c}{\SGroup{\textbf{Mass}\\$R^2\uparrow$}}
& \multicolumn{2}{c}{\SGroup{\textbf{Material}\\BA $\uparrow$}}
& \multicolumn{2}{c}{\SGroup{\textbf{Mean speed}\\$R^2\uparrow$}}
& \multicolumn{2}{c}{\SGroup{\textbf{Friction $\mu$}\\$R^2\uparrow$}}
& \multicolumn{2}{c}{\SGroup{\textbf{Signed $v_x$}\\$R^2\uparrow$}}
& \multicolumn{2}{c@{}}{\AppEdgeColor{black!12}{\tabcolsep}{0pt}\SGroup{\textbf{Signed $v_y$}\\$R^2\uparrow$}} \\
\rowcolor{black!12}[\tabcolsep][\dimexpr\tabcolsep+0.4pt\relax]
\AppEdgeColor{black!12}{0pt}{\dimexpr\tabcolsep+0.4pt\relax}\textbf{Observation}
& \multicolumn{1}{c}{Fixed} & \multicolumn{1}{c}{Refit}
& \multicolumn{1}{c}{Fixed} & \multicolumn{1}{c}{Refit}
& \multicolumn{1}{c}{Fixed} & \multicolumn{1}{c}{Refit}
& \multicolumn{1}{c}{Fixed} & \multicolumn{1}{c}{Refit}
& \multicolumn{1}{c}{Fixed} & \multicolumn{1}{c}{Refit}
& \multicolumn{1}{c}{Fixed} & \multicolumn{1}{c@{}}{\AppEdgeColor{black!12}{\tabcolsep}{0pt}Refit} \\
\arrayrulecolor{black!12}
\specialrule{\aboverulesep}{0pt}{0pt}
\arrayrulecolor{black}
\specialrule{\lightrulewidth}{0pt}{\belowrulesep}}

\ContinuedFloat
\caption[]{\textbf{Physical readouts under observation changes on Genesis (continued).}}

\begin{tabular}{%
  @{}>{\raggedright\arraybackslash}p{\Slabelwidth}%
  *{12}{>{\raggedleft\arraybackslash}p{\Svaluewidth}}@{}%
}
\SHeader

\multicolumn{13}{@{}l}{$\bullet$ \textbf{VGGT-1B}} \\*
\rowcolor{black!8}[\tabcolsep][\dimexpr\tabcolsep+0.4pt\relax]
\AppEdgeColor{black!8}{0pt}{\dimexpr\tabcolsep+0.4pt\relax}Original & \Sbaseline{0.424} & \Sbaseline{0.424} & \Sbaseline{1.000} & \Sbaseline{1.000} & \Sbaseline{0.995} & \Sbaseline{0.995} & \Sbaseline{0.958} & \Sbaseline{0.958} & \Sbaseline{0.910} & \Sbaseline{0.910} & \Sbaseline{0.848} & \AppEdgeColor{black!8}{\tabcolsep}{0pt}\Sbaseline{0.848} \\*
First frame & \Sscore{-6.119} & \Sscore{-0.001} & \Sscore{1.000} & \Sscore{1.000} & \Sscore{-28.132} & \Sscore{-0.012} & \Sscore{-1.279} & \Sscore{0.000} & \Sscore{-0.629} & \Sscore{-0.125} & \Sscore{-1.082} & \Sscore{-0.026} \\*
Last frame & \Sscore{-20.783} & \Sscore{0.858} & \Sscore{1.000} & \Sscore{1.000} & \Sscore{-15.718} & \Sscore{0.992} & \Sscore{-7.650} & \Sscore{0.953} & \Sscore{0.146} & \Sscore{0.644} & \Sscore{-0.954} & \Sscore{0.640} \\*
Two-frame block shuffle & \Sscore{0.424} & \Sscore{0.424} & \Sscore{1.000} & \Sscore{1.000} & \Sscore{0.995} & \Sscore{0.995} & \Sscore{0.958} & \Sscore{0.958} & \Sscore{0.910} & \Sscore{0.910} & \Sscore{0.848} & \Sscore{0.848} \\*
Reversed & \Sscore{0.424} & \Sscore{0.424} & \Sscore{1.000} & \Sscore{1.000} & \Sscore{0.995} & \Sscore{0.995} & \Sscore{0.958} & \Sscore{0.958} & \Sscore{0.910} & \Sscore{0.910} & \Sscore{0.848} & \Sscore{0.848} \\*
Yaw $35^\circ$ & \Sscore{-6.773} & \Sscore{0.404} & \Sscore{1.000} & \Sscore{1.000} & \Sscore{-0.860} & \Sscore{0.994} & \Sscore{-2.689} & \Sscore{0.923} & \Sscore{-7.904} & \Sscore{0.394} & \Sscore{-51.411} & \Sscore{0.866} \\*
Elev.\ $15^\circ$ & \Sscore{-16.294} & \Sscore{-0.001} & \Sscore{1.000} & \Sscore{1.000} & \Sscore{-1.478} & \Sscore{0.994} & \Sscore{0.400} & \Sscore{0.941} & \Sscore{-5.894} & \Sscore{0.920} & \Sscore{-17.538} & \Sscore{0.697} \\*
Box: new trials & \Sscore{-27.925} & \Sscore{0.356} & \Sscore{1.000} & \Sscore{1.000} & \Sscore{-4.397} & \Sscore{0.994} & \Sscore{-22.737} & \Sscore{0.933} & \Sscore{-0.727} & \Sscore{0.879} & \Sscore{-20.162} & \Sscore{0.788} \\*
Cylinder & \Sscore{-30.410} & \Sscore{0.753} & \Sscore{0.657} & \Sscore{1.000} & \Sscore{-8.263} & \Sscore{0.996} & \Sscore{-29.765} & \Sscore{0.959} & \Sscore{-23.696} & \Sscore{0.857} & \Sscore{-26.918} & \Sscore{0.664} \\
\addlinespace[4pt]
\multicolumn{13}{@{}l}{$\bullet$ \textbf{LTX-2.5}} \\*
\rowcolor{black!8}[\tabcolsep][\dimexpr\tabcolsep+0.4pt\relax]
\AppEdgeColor{black!8}{0pt}{\dimexpr\tabcolsep+0.4pt\relax}Original & \Sbaseline{0.973} & \Sbaseline{0.973} & \Sbaseline{1.000} & \Sbaseline{1.000} & \Sbaseline{1.000} & \Sbaseline{1.000} & \Sbaseline{0.999} & \Sbaseline{0.999} & \Sbaseline{0.863} & \Sbaseline{0.863} & \Sbaseline{0.382} & \AppEdgeColor{black!8}{\tabcolsep}{0pt}\Sbaseline{0.382} \\*
First frame & \Sscore{-0.772} & \Sscore{-0.001} & \Sscore{0.255} & \Sscore{0.995} & \Sscore{-11.354} & \Sscore{-0.012} & \Sscore{-4.789} & \Sscore{0.000} & \Sscore{-0.294} & \Sscore{-0.127} & \Sscore{-1.160} & \Sscore{-0.029} \\*
Last frame & \Sscore{-0.442} & \Sscore{0.898} & \Sscore{0.273} & \Sscore{1.000} & \Sscore{-9.426} & \Sscore{0.990} & \Sscore{-3.925} & \Sscore{0.995} & \Sscore{-0.605} & \Sscore{0.459} & \Sscore{-0.809} & \Sscore{-0.234} \\*
Two-frame block shuffle & \Sscore{-0.204} & \Sscore{0.976} & \Sscore{0.611} & \Sscore{1.000} & \Sscore{-0.439} & \Sscore{1.000} & \Sscore{-1.672} & \Sscore{0.998} & \Sscore{-0.331} & \Sscore{0.864} & \Sscore{-2.203} & \Sscore{0.358} \\*
Reversed & \Sscore{0.784} & \Sscore{0.972} & \Sscore{0.565} & \Sscore{1.000} & \Sscore{0.153} & \Sscore{1.000} & \Sscore{0.644} & \Sscore{0.998} & \Sscore{-1.201} & \Sscore{0.863} & \Sscore{-2.072} & \Sscore{0.351} \\*
Yaw $35^\circ$ & \Sscore{0.578} & \Sscore{0.973} & \Sscore{0.764} & \Sscore{1.000} & \Sscore{0.600} & \Sscore{0.999} & \Sscore{0.937} & \Sscore{0.997} & \Sscore{0.163} & \Sscore{0.106} & \Sscore{-0.130} & \Sscore{0.612} \\*
Elev.\ $15^\circ$ & \Sscore{0.931} & \Sscore{0.960} & \Sscore{0.977} & \Sscore{1.000} & \Sscore{0.992} & \Sscore{1.000} & \Sscore{0.951} & \Sscore{0.999} & \Sscore{0.682} & \Sscore{0.890} & \Sscore{0.219} & \Sscore{0.459} \\*
Box: new trials & \Sscore{0.929} & \Sscore{0.987} & \Sscore{1.000} & \Sscore{0.995} & \Sscore{0.950} & \Sscore{1.000} & \Sscore{0.966} & \Sscore{0.999} & \Sscore{0.809} & \Sscore{0.839} & \Sscore{-0.204} & \Sscore{0.101} \\*
Cylinder & \Sscore{0.940} & \Sscore{0.981} & \Sscore{0.968} & \Sscore{0.995} & \Sscore{0.957} & \Sscore{1.000} & \Sscore{0.963} & \Sscore{0.999} & \Sscore{0.787} & \Sscore{0.838} & \Sscore{-0.188} & \Sscore{0.250} \\
\addlinespace[4pt]
\multicolumn{13}{@{}l}{$\bullet$ \textbf{Cosmos-Predict2.5-2B (post-trained)}} \\*
\rowcolor{black!8}[\tabcolsep][\dimexpr\tabcolsep+0.4pt\relax]
\AppEdgeColor{black!8}{0pt}{\dimexpr\tabcolsep+0.4pt\relax}Original & \Sbaseline{0.977} & \Sbaseline{0.977} & \Sbaseline{1.000} & \Sbaseline{1.000} & \Sbaseline{0.999} & \Sbaseline{0.999} & \Sbaseline{0.997} & \Sbaseline{0.997} & \Sbaseline{0.893} & \Sbaseline{0.893} & \Sbaseline{0.380} & \AppEdgeColor{black!8}{\tabcolsep}{0pt}\Sbaseline{0.380} \\*
First frame & \Sscore{-1.180} & \Sscore{-0.001} & \Sscore{0.167} & \Sscore{1.000} & \Sscore{-10.936} & \Sscore{-0.012} & \Sscore{-10.675} & \Sscore{0.000} & \Sscore{-0.462} & \Sscore{-0.126} & \Sscore{-1.558} & \Sscore{-0.027} \\*
Last frame & \Sscore{-1.107} & \Sscore{0.895} & \Sscore{0.167} & \Sscore{1.000} & \Sscore{-10.164} & \Sscore{0.995} & \Sscore{-12.766} & \Sscore{0.993} & \Sscore{-0.393} & \Sscore{0.686} & \Sscore{-7.137} & \Sscore{0.458} \\*
Two-frame block shuffle & \Sscore{-4.680} & \Sscore{0.973} & \Sscore{0.824} & \Sscore{1.000} & \Sscore{0.378} & \Sscore{1.000} & \Sscore{0.212} & \Sscore{0.998} & \Sscore{0.117} & \Sscore{0.890} & \Sscore{-3.242} & \Sscore{0.494} \\*
Reversed & \Sscore{0.002} & \Sscore{0.977} & \Sscore{0.986} & \Sscore{1.000} & \Sscore{0.344} & \Sscore{1.000} & \Sscore{0.801} & \Sscore{0.998} & \Sscore{-1.695} & \Sscore{0.895} & \Sscore{-2.603} & \Sscore{0.486} \\*
Yaw $35^\circ$ & \Sscore{-0.386} & \Sscore{0.968} & \Sscore{0.972} & \Sscore{1.000} & \Sscore{0.623} & \Sscore{1.000} & \Sscore{0.762} & \Sscore{0.994} & \Sscore{0.073} & \Sscore{0.333} & \Sscore{-5.685} & \Sscore{0.785} \\*
Elev.\ $15^\circ$ & \Sscore{0.912} & \Sscore{0.974} & \Sscore{1.000} & \Sscore{1.000} & \Sscore{0.977} & \Sscore{1.000} & \Sscore{0.974} & \Sscore{0.997} & \Sscore{0.695} & \Sscore{0.912} & \Sscore{-1.908} & \Sscore{0.528} \\*
Box: new trials & \Sscore{0.909} & \Sscore{0.980} & \Sscore{1.000} & \Sscore{1.000} & \Sscore{0.932} & \Sscore{1.000} & \Sscore{0.974} & \Sscore{0.999} & \Sscore{0.876} & \Sscore{0.918} & \Sscore{0.137} & \Sscore{0.613} \\*
Cylinder & \Sscore{0.848} & \Sscore{0.985} & \Sscore{0.870} & \Sscore{1.000} & \Sscore{0.884} & \Sscore{1.000} & \Sscore{0.981} & \Sscore{0.999} & \Sscore{0.843} & \Sscore{0.875} & \Sscore{-0.306} & \Sscore{0.235} \\

\bottomrule
\end{tabular}
\endgroup
\end{table*}

Table~\ref{tab:observational_cues_mlp} reports the complete MLP results underlying Fig.~\ref{fig:temporal_controls} for the six control models.
Mass uses the varying-mass trajectories, mean speed and friction use the varying-friction trajectories, signed velocities $v_x$ and $v_y$ use the constant-velocity trajectories, and material uses the synthetic-material design (Appendix~\ref{app:genesis}).
Fixed and Refit evaluations follow Appendix~\ref{app:input_controls}.

\paragraph{Temporal Cues.}
DINOv3 and VGGT process frames independently and average over time, giving identical scores under block shuffling and reversal.
Qwen3-VL packs adjacent frames, and its Fixed scores are therefore preserved under block shuffling.

\paragraph{Viewpoint and Shape.}
The signed-velocity results add a coordinate-sensitive target to the main-text observation controls.
Under the $35^\circ$ yaw shift, refitted $v_x$ scores range from $-$0.031 to 0.421, while refitted mean-speed scores remain at least 0.992.
Velocity labels remain in fixed world coordinates as the camera rotates.
These results highlight the challenge of recovering motion components consistently across changes in viewing direction.

\subsection{Readout Design and Model Comparisons}
\label{app:results_readout_factors}

\paragraph{Readout Design.}
Table~\ref{tab:probing_techniques} reports the final-block scores underlying Fig.~\ref{fig:probing_techniques_scatter}.
Within each model and target, the linear readout and the MLP use the same frozen features and data splits, and LTX-2.5 is evaluated on the common PACO instance set (Appendix~\ref{app:abo_paco}).

\begin{table*}[!htbp]
\centering
\caption{
\textbf{Final-block linear and MLP readouts.}
Mass uses ABO random-split $\log_2$-mass MAE; material uses PACO seen-material balanced accuracy.
Mean speed and friction use the same Genesis friction trajectories and report test $R^2$ averaged over three grouped partitions.
Ridge regression serves as the linear readout for mass, mean speed, and friction, and LDA for material.
Orange marks the best score in each column at the displayed precision, including ties.
}
\label{tab:probing_techniques}
\begingroup
\footnotesize
\newcommand{\FinalReadoutBest}[1]{{\setlength{\fboxsep}{0.5pt}\colorbox{orange!32}{\rule[-0.35ex]{0pt}{1.85ex}\textbf{#1}}}}
\setlength{\tabcolsep}{4pt}
\renewcommand{\arraystretch}{1.08}
\newcommand{\FinalReadoutGroup}[1]{%
  \underline{\makebox[\dimexpr(0.66\linewidth-16\tabcolsep)/4+2\tabcolsep-4pt\relax]{\textbf{#1}}}}
\begin{tabularx}{\linewidth}{@{}>{\raggedright\arraybackslash}p{0.34\linewidth}*{8}{>{\centering\arraybackslash}X}@{}}
\arrayrulecolor{black}
\specialrule{\heavyrulewidth}{\abovetopsep}{0pt}
\arrayrulecolor{black!12}
\specialrule{\belowrulesep}{0pt}{0pt}
\arrayrulecolor{black}
\rowcolor{black!12}[\tabcolsep][\dimexpr\tabcolsep+0.4pt\relax]
\AppEdgeColor{black!12}{0pt}{\dimexpr\tabcolsep+0.4pt\relax}& \multicolumn{2}{c}{\FinalReadoutGroup{Mass $\downarrow$}}
& \multicolumn{2}{c}{\FinalReadoutGroup{Material $\uparrow$}}
& \multicolumn{2}{c}{\FinalReadoutGroup{Mean speed $\uparrow$}}
& \multicolumn{2}{c@{}}{\AppEdgeColor{black!12}{\tabcolsep}{0pt}\FinalReadoutGroup{Friction $\mu$ $\uparrow$}} \\
\rowcolor{black!12}[\tabcolsep][\dimexpr\tabcolsep+0.4pt\relax]
\AppEdgeColor{black!12}{0pt}{\dimexpr\tabcolsep+0.4pt\relax}\textbf{Model}
& Ridge & MLP
& LDA & MLP
& Ridge & MLP
& Ridge & \AppEdgeColor{black!12}{\tabcolsep}{0pt}MLP \\
\arrayrulecolor{black!12}
\specialrule{\aboverulesep}{0pt}{0pt}
\arrayrulecolor{black}
\specialrule{\lightrulewidth}{0pt}{\belowrulesep}
DINOv3 ViT-L/16
& \FinalReadoutBest{0.716} & \FinalReadoutBest{0.569}
& \FinalReadoutBest{0.834} & \FinalReadoutBest{0.878}
& 0.988 & 0.993
& 0.921 & 0.954 \\
V-JEPA~2.1 ViT-L
& 0.839 & 0.579
& 0.788 & 0.852
& 0.993 & 0.994
& 0.977 & 0.981 \\
Qwen3-VL-8B (visual)
& 0.774 & 0.586
& 0.706 & 0.858
& 0.991 & 0.990
& 0.949 & 0.961 \\
LTX-2.5
& 1.577 & 1.110
& 0.533 & 0.622
& 0.995 & 0.997
& 0.979 & \FinalReadoutBest{0.992} \\
VGGT-1B
& 1.033 & 0.752
& 0.597 & 0.784
& 0.995 & 0.994
& 0.936 & 0.931 \\
Cosmos-Predict2.5-2B (post-trained)
& 1.535 & 1.064
& 0.592 & 0.708
& \FinalReadoutBest{0.999} & \FinalReadoutBest{0.998}
& \FinalReadoutBest{0.989} & \FinalReadoutBest{0.992} \\
\bottomrule
\end{tabularx}
\endgroup
\end{table*}

\begin{figure*}[!t]
\centering
\includegraphics[width=.86\textwidth]{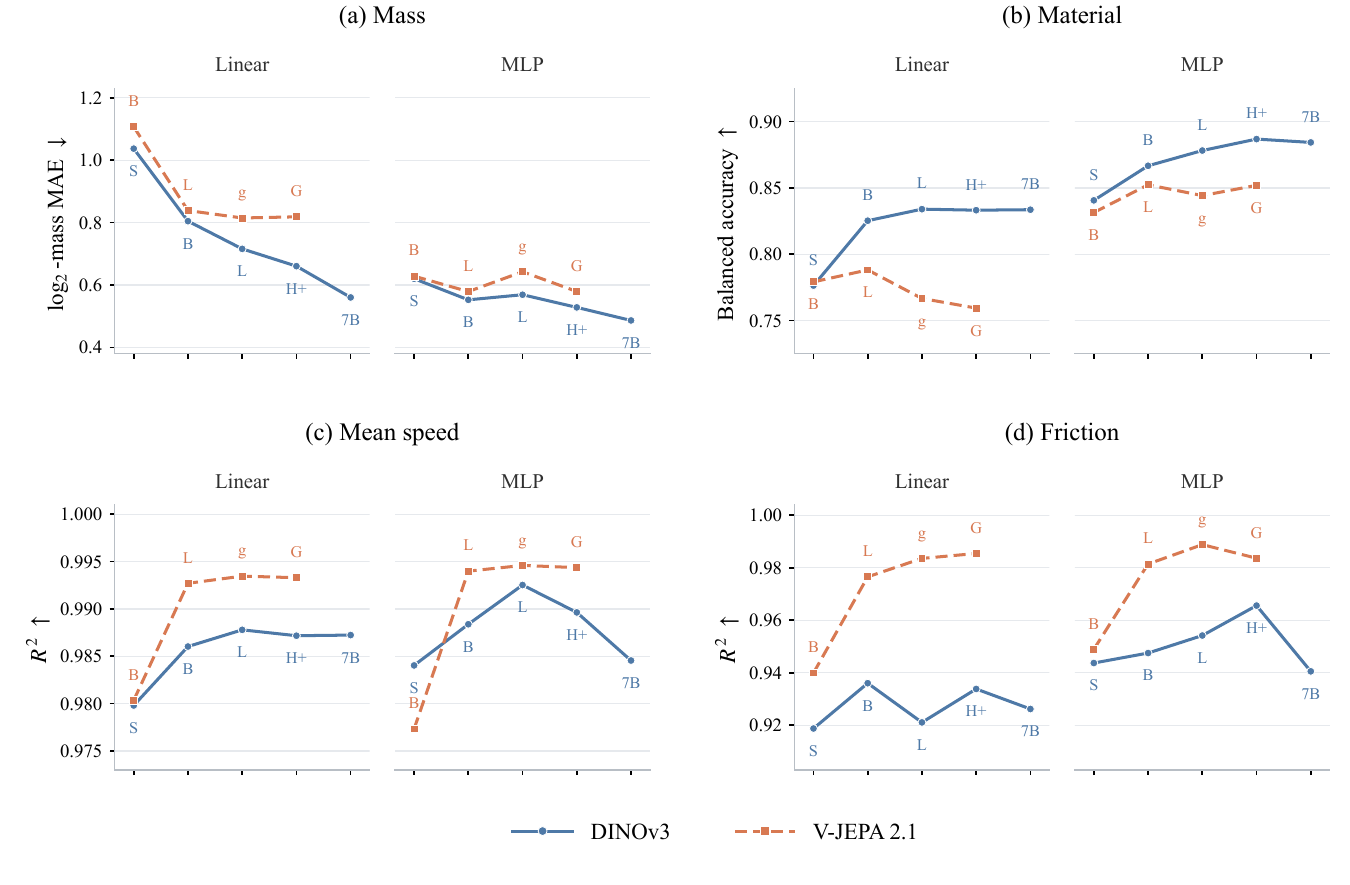}
\vspace{-4mm}
\caption{
\textbf{Model-size comparisons with linear and MLP readouts.}
The MLP curves extend the linear comparison in Fig.~\ref{fig:model_size} to test whether scale trends depend on readout capacity.
Results use final-block features and matched settings within each model family.
Mass reports ABO random-split $\log_2$-mass MAE; material reports PACO seen-material balanced accuracy.
Mean speed and friction report test $R^2$ averaged over three grouped partitions of the same Genesis friction trajectories.
Each target has a linear-readout panel on the left (Ridge, or LDA for material) and an MLP panel on the right.
Blue solid lines with circles denote DINOv3; orange dashed lines with squares denote V-JEPA~2.1.
Point labels identify backbone sizes.
Horizontal positions indicate the increasing backbone-size order within each family of models.
}
\label{fig:model_size_full}
\end{figure*}

\paragraph{Model Scale.}
Fig.~\ref{fig:model_size_full} adds MLP readouts to the linear model-size comparison in Fig.~\ref{fig:model_size}.
At matched ViT-B and ViT-L sizes, both readouts order DINOv3 and V-JEPA~2.1 identically on all four targets.
The detailed scale trends also depend on readout capacity.
For V-JEPA~2.1, ViT-g gives the lowest mass error under Ridge and the highest under the MLP.
Its material accuracy declines beyond ViT-L under LDA, while the MLP scores remain near the ViT-L level.
Thus, the MLP comparison preserves the main-text conclusion that scale gains vary across physical targets, while showing that their detailed trends depend on how information is read out.

\subsection{Deletion and Exchange}
\label{app:results_interventions}

\begin{table*}[!htbp]
\centering
\begingroup
\color{black}
\colorlet{EAOneHead}{black!12}
\colorlet{EAOneModel}{black!8}
\definecolor{EAOneGray}{HTML}{848B93}
\definecolor{EAOneAlt}{HTML}{FAFAFA}
\def\EAOnePair#1#2{\mbox{\textcolor{EAOneGray}{#1\,$\rightarrow$\,}#2}}

\newcommand{\EAOneHeader}{%
\arrayrulecolor{black}
\specialrule{\heavyrulewidth}{\abovetopsep}{0pt}
\arrayrulecolor{EAOneHead}
\specialrule{\belowrulesep}{0pt}{0pt}
\arrayrulecolor{black}
\rowcolor{EAOneHead}[\tabcolsep][\dimexpr\tabcolsep+0.4pt\relax]
 \AppEdgeColor{EAOneHead}{0pt}{\dimexpr\tabcolsep+0.4pt\relax}& & \multicolumn{3}{c}{\underline{\makebox[158pt]{\textbf{Readout $R^2$: before $\rightarrow$ after}}}}
 & \multicolumn{4}{c}{\underline{\makebox[94pt]{\textbf{Deletion / oracle}}}}
 & \multicolumn{4}{c}{\underline{\makebox[122pt]{\textbf{Controls / oracle}}}} & \AppEdgeColor{EAOneHead}{\tabcolsep}{0pt}\\
\rowcolor{EAOneHead}[\tabcolsep][\dimexpr\tabcolsep+0.4pt\relax]
\AppEdgeColor{EAOneHead}{0pt}{\dimexpr\tabcolsep+0.4pt\relax}\textbf{Scene} & \textbf{Edit}
& \shortstack{\textbf{Edited}\\\textbf{variable}} & \shortstack{\textbf{Non-target}\\\textbf{variable}} & \shortstack{\textbf{Future}\\\textbf{target}}
& $\alpha=.25$ & $.50$ & $.75$ & $1$
& \shortstack{PCA16\\full\\random}
& \shortstack{Support\\random}
& \shortstack{Global\\label\\perm.}
& \shortstack{Within-\\group\\shuffle}
& \AppEdgeColor{EAOneHead}{\tabcolsep}{0pt}\shortstack{Exchange\\/ oracle}\\
\arrayrulecolor{EAOneHead}
\specialrule{\aboverulesep}{0pt}{0pt}
\arrayrulecolor{black}
\specialrule{\lightrulewidth}{0pt}{\belowrulesep}}

\fontsize{7.5}{8.5}\selectfont
\setlength{\tabcolsep}{1pt}
\renewcommand{\arraystretch}{1.14}
\setlength{\extrarowheight}{0pt}
\setlength{\aboverulesep}{0.8pt}
\setlength{\belowrulesep}{0.8pt}
\setlength{\cmidrulesep}{0pt}
\captionsetup{skip=5pt}

\caption{
\textbf{Deletion and exchange with fixed future readouts.}
Arrows show test $R^2$ before and after full-strength deletion; pre-edit scores are gray and all readouts remain fixed.
$\alpha$ denotes deletion strength; controls use $\alpha=1$.
Deletion and control columns report future-target $R^2$ drops divided by the full-strength future-target oracle drop.
Exchange reports donor-target MAE reduction divided by the corresponding exchange-oracle reduction.
Results average three grouped partitions.
$m$: $\log_{10}$ mass; $v$: terminal speed; $y$: terminal $y$-position; $\mu$: friction coefficient; $c$: angular damping; $\omega$: terminal angular velocity; $\sin 2\psi$: orientation encoding.
$\ast$: mean baseline future $R^2<0.3$; these rows are excluded from the summaries in Fig.~\ref{fig:deletion_friction}.
$\ddagger$: unstable exchange ratio due to a near-zero oracle reduction.
Scene-specific targets, control procedures, and metric definitions appear in Appendices~\ref{app:results_interventions}, \ref{app:interventions}, and~\ref{app:intervention_metrics}, respectively.
}
\label{tab:readout_interventions}

\begin{adjustbox}{max width=\textwidth}
\begin{tabular}{@{}
>{\centering\arraybackslash}m{35pt}
>{\centering\arraybackslash}m{25pt}
*{3}{>{\centering\arraybackslash}m{54pt}}
*{4}{>{\centering\arraybackslash}m{23pt}}
*{4}{>{\centering\arraybackslash}m{30pt}}
>{\centering\arraybackslash}m{31pt}
@{}}
\EAOneHeader

\rowcolor{EAOneModel}[\tabcolsep][\dimexpr\tabcolsep+0.4pt\relax]
\multicolumn{14}{@{}l@{}}{\AppEdgeColor{EAOneModel}{0pt}{0pt}\strut$\bullet$ \textbf{DINOv3 ViT-L/16}}\\*
Mass & $m$ & \EAOnePair{0.598}{0.000} & \EAOnePair{0.979}{0.980} & \EAOnePair{0.535}{-0.036} & $-0.02$ & $0.14$ & $0.49$ & $1.01$ & $0.02$ & $0.02$ & $0.01$ & $0.62$ & $1.00$ \\*
Mass & $v$ & \EAOnePair{0.549}{-0.013} & \EAOnePair{0.979}{0.977} & \EAOnePair{0.535}{-0.025} & $-0.03$ & $0.12$ & $0.47$ & $1.00$ & $0.02$ & $0.02$ & $0.01$ & $0.29$ & $1.00$ \\*
Mass & $y$ & \EAOnePair{0.979}{-0.035} & \EAOnePair{0.598}{0.599} & \EAOnePair{0.535}{0.548} & $-0.01$ & $-0.01$ & $-0.02$ & $-0.02$ & $0.50$ & $0.56$ & $0.00$ & $0.00$ & $1.43^{\ddagger}$ \\*
\rowcolor{EAOneAlt}[\tabcolsep][\dimexpr\tabcolsep+0.4pt\relax]
\AppEdgeColor{EAOneAlt}{0pt}{\dimexpr\tabcolsep+0.4pt\relax}Friction & $\mu$ & \EAOnePair{0.929}{0.000} & \EAOnePair{0.991}{0.988} & \EAOnePair{0.905}{0.299} & $0.01$ & $0.13$ & $0.35$ & $0.67$ & $0.19$ & $0.20$ & $0.03$ & $0.03$ & \AppEdgeColor{EAOneAlt}{\tabcolsep}{0pt}$0.94$ \\*
\rowcolor{EAOneAlt}[\tabcolsep][\dimexpr\tabcolsep+0.4pt\relax]
\AppEdgeColor{EAOneAlt}{0pt}{\dimexpr\tabcolsep+0.4pt\relax}Friction & $v$ & \EAOnePair{0.973}{-0.003} & \EAOnePair{0.991}{0.990} & \EAOnePair{0.905}{0.174} & $0.02$ & $0.16$ & $0.42$ & $0.80$ & $0.17$ & $0.20$ & $0.02$ & $0.04$ & \AppEdgeColor{EAOneAlt}{\tabcolsep}{0pt}$0.97$ \\*
\rowcolor{EAOneAlt}[\tabcolsep][\dimexpr\tabcolsep+0.4pt\relax]
\AppEdgeColor{EAOneAlt}{0pt}{\dimexpr\tabcolsep+0.4pt\relax}Friction & $y$ & \EAOnePair{0.991}{-0.115} & \EAOnePair{0.929}{0.936} & \EAOnePair{0.905}{0.906} & $0.00$ & $0.00$ & $0.00$ & $0.00$ & $0.22$ & $0.18$ & $0.02$ & $0.00$ & \AppEdgeColor{EAOneAlt}{\tabcolsep}{0pt}$0.00$ \\*
Rotation$^{\ast}$ & $c$ & \EAOnePair{0.077}{0.000} & \EAOnePair{0.140}{0.137} & \EAOnePair{0.160}{0.027} & $-0.02$ & $0.10$ & $0.34$ & $0.72$ & $0.08$ & $0.06$ & $0.02$ & $0.03$ & $0.85$ \\*
Rotation$^{\ast}$ & $\omega$ & \EAOnePair{0.132}{-0.093} & \EAOnePair{0.143}{0.135} & \EAOnePair{0.104}{-0.087} & $1.22$ & $1.78$ & $1.68$ & $0.92$ & $-1.63$ & $-0.57$ & $0.04$ & $1.38$ & $1.05$ \\*
Rotation$^{\ast}$ & $\sin 2\psi$ & \EAOnePair{0.143}{-0.004} & \EAOnePair{0.059}{0.063} & \EAOnePair{0.104}{0.104} & $-0.11$ & $-0.21$ & $-0.33$ & $-0.44$ & $-0.81$ & $-0.58$ & $0.16$ & $0.04$ & $0.56$ \\
\midrule

\rowcolor{EAOneModel}[\tabcolsep][\dimexpr\tabcolsep+0.4pt\relax]
\multicolumn{14}{@{}l@{}}{\AppEdgeColor{EAOneModel}{0pt}{0pt}\strut$\bullet$ \textbf{V-JEPA~2.1 ViT-L}}\\*
Mass & $m$ & \EAOnePair{0.967}{0.000} & \EAOnePair{0.949}{0.949} & \EAOnePair{0.896}{0.017} & $0.07$ & $0.26$ & $0.56$ & $0.97$ & $0.05$ & $0.04$ & $0.02$ & $0.16$ & $1.00$ \\*
Mass & $v$ & \EAOnePair{0.896}{-0.013} & \EAOnePair{0.949}{0.949} & \EAOnePair{0.896}{-0.014} & $0.06$ & $0.25$ & $0.56$ & $1.00$ & $0.05$ & $0.05$ & $0.02$ & $0.14$ & $1.00$ \\*
Mass & $y$ & \EAOnePair{0.949}{-0.035} & \EAOnePair{0.967}{0.967} & \EAOnePair{0.896}{0.910} & $0.00$ & $-0.01$ & $-0.01$ & $-0.01$ & $0.16$ & $0.14$ & $0.02$ & $0.00$ & $0.68^{\ddagger}$ \\*
\rowcolor{EAOneAlt}[\tabcolsep][\dimexpr\tabcolsep+0.4pt\relax]
\AppEdgeColor{EAOneAlt}{0pt}{\dimexpr\tabcolsep+0.4pt\relax}Friction & $\mu$ & \EAOnePair{0.972}{0.000} & \EAOnePair{0.976}{0.973} & \EAOnePair{0.922}{0.229} & $0.04$ & $0.18$ & $0.42$ & $0.75$ & $0.21$ & $0.20$ & $0.03$ & $0.04$ & \AppEdgeColor{EAOneAlt}{\tabcolsep}{0pt}$0.98$ \\*
\rowcolor{EAOneAlt}[\tabcolsep][\dimexpr\tabcolsep+0.4pt\relax]
\AppEdgeColor{EAOneAlt}{0pt}{\dimexpr\tabcolsep+0.4pt\relax}Friction & $v$ & \EAOnePair{0.982}{-0.002} & \EAOnePair{0.976}{0.975} & \EAOnePair{0.922}{0.123} & $0.05$ & $0.21$ & $0.48$ & $0.87$ & $0.17$ & $0.20$ & $0.03$ & $0.04$ & \AppEdgeColor{EAOneAlt}{\tabcolsep}{0pt}$0.99$ \\*
\rowcolor{EAOneAlt}[\tabcolsep][\dimexpr\tabcolsep+0.4pt\relax]
\AppEdgeColor{EAOneAlt}{0pt}{\dimexpr\tabcolsep+0.4pt\relax}Friction & $y$ & \EAOnePair{0.976}{-0.115} & \EAOnePair{0.972}{0.976} & \EAOnePair{0.922}{0.923} & $0.00$ & $0.00$ & $0.00$ & $0.00$ & $0.13$ & $0.14$ & $0.02$ & $0.00$ & \AppEdgeColor{EAOneAlt}{\tabcolsep}{0pt}$0.00$ \\*
Rotation & $c$ & \EAOnePair{0.953}{0.000} & \EAOnePair{0.591}{0.589} & \EAOnePair{0.932}{0.202} & $0.04$ & $0.18$ & $0.43$ & $0.78$ & $0.07$ & $0.06$ & $0.03$ & $0.04$ & $0.89$ \\*
Rotation & $\omega$ & \EAOnePair{0.950}{-0.093} & \EAOnePair{0.784}{0.777} & \EAOnePair{0.906}{-0.057} & $0.05$ & $0.24$ & $0.54$ & $0.98$ & $0.22$ & $0.19$ & $0.02$ & $0.68$ & $0.89$ \\*
Rotation & $\sin 2\psi$ & \EAOnePair{0.784}{-0.004} & \EAOnePair{0.934}{0.934} & \EAOnePair{0.906}{0.895} & $0.00$ & $0.00$ & $0.01$ & $0.01$ & $0.01$ & $0.02$ & $0.02$ & $0.05$ & $-0.07$ \\
\midrule

\rowcolor{EAOneModel}[\tabcolsep][\dimexpr\tabcolsep+0.4pt\relax]
\multicolumn{14}{@{}l@{}}{\AppEdgeColor{EAOneModel}{0pt}{0pt}\strut$\bullet$ \textbf{Qwen3-VL-8B (visual)}}\\*
Mass & $m$ & \EAOnePair{0.938}{0.000} & \EAOnePair{0.988}{0.988} & \EAOnePair{0.881}{0.005} & $0.07$ & $0.26$ & $0.56$ & $0.98$ & $0.03$ & $0.05$ & $0.02$ & $0.26$ & $1.00$ \\*
Mass & $v$ & \EAOnePair{0.883}{-0.013} & \EAOnePair{0.988}{0.985} & \EAOnePair{0.881}{-0.016} & $0.06$ & $0.25$ & $0.56$ & $1.00$ & $0.04$ & $0.04$ & $0.02$ & $0.18$ & $1.00$ \\*
Mass & $y$ & \EAOnePair{0.988}{-0.035} & \EAOnePair{0.938}{0.938} & \EAOnePair{0.881}{0.886} & $0.00$ & $0.00$ & $0.00$ & $-0.01$ & $0.14$ & $0.14$ & $0.01$ & $0.00$ & $-0.16^{\ddagger}$ \\*
\rowcolor{EAOneAlt}[\tabcolsep][\dimexpr\tabcolsep+0.4pt\relax]
\AppEdgeColor{EAOneAlt}{0pt}{\dimexpr\tabcolsep+0.4pt\relax}Friction & $\mu$ & \EAOnePair{0.963}{0.000} & \EAOnePair{0.990}{0.987} & \EAOnePair{0.945}{0.310} & $0.02$ & $0.14$ & $0.36$ & $0.67$ & $0.11$ & $0.11$ & $0.03$ & $0.03$ & \AppEdgeColor{EAOneAlt}{\tabcolsep}{0pt}$0.91$ \\*
\rowcolor{EAOneAlt}[\tabcolsep][\dimexpr\tabcolsep+0.4pt\relax]
\AppEdgeColor{EAOneAlt}{0pt}{\dimexpr\tabcolsep+0.4pt\relax}Friction & $v$ & \EAOnePair{0.989}{-0.002} & \EAOnePair{0.990}{0.988} & \EAOnePair{0.945}{0.176} & $0.03$ & $0.18$ & $0.44$ & $0.81$ & $0.11$ & $0.09$ & $0.02$ & $0.03$ & \AppEdgeColor{EAOneAlt}{\tabcolsep}{0pt}$0.95$ \\*
\rowcolor{EAOneAlt}[\tabcolsep][\dimexpr\tabcolsep+0.4pt\relax]
\AppEdgeColor{EAOneAlt}{0pt}{\dimexpr\tabcolsep+0.4pt\relax}Friction & $y$ & \EAOnePair{0.990}{-0.115} & \EAOnePair{0.963}{0.967} & \EAOnePair{0.945}{0.946} & $0.00$ & $0.00$ & $0.00$ & $0.00$ & $0.15$ & $0.16$ & $0.02$ & $0.00$ & \AppEdgeColor{EAOneAlt}{\tabcolsep}{0pt}$0.00$ \\*
Rotation & $c$ & \EAOnePair{0.933}{0.000} & \EAOnePair{-0.007}{-0.004} & \EAOnePair{0.924}{0.214} & $0.05$ & $0.19$ & $0.42$ & $0.75$ & $0.10$ & $0.11$ & $0.03$ & $0.03$ & $0.89$ \\*
Rotation & $\omega$ & \EAOnePair{0.684}{-0.093} & \EAOnePair{0.082}{0.081} & \EAOnePair{0.583}{-0.088} & $0.08$ & $0.28$ & $0.59$ & $1.01$ & $0.21$ & $0.24$ & $0.03$ & $0.89$ & $0.87$ \\*
Rotation & $\sin 2\psi$ & \EAOnePair{0.082}{-0.004} & \EAOnePair{0.918}{0.918} & \EAOnePair{0.583}{0.576} & $0.00$ & $0.00$ & $0.01$ & $0.01$ & $0.07$ & $0.07$ & $0.03$ & $0.07$ & $-0.38$ \\
\midrule

\rowcolor{EAOneModel}[\tabcolsep][\dimexpr\tabcolsep+0.4pt\relax]
\multicolumn{14}{@{}l@{}}{\AppEdgeColor{EAOneModel}{0pt}{0pt}\strut$\bullet$ \textbf{LTX-2.5}}\\*
Mass & $m$ & \EAOnePair{0.980}{0.000} & \EAOnePair{0.995}{0.995} & \EAOnePair{0.971}{0.006} & $0.07$ & $0.26$ & $0.56$ & $0.98$ & $0.05$ & $0.05$ & $0.03$ & $0.07$ & $0.97$ \\*
Mass & $v$ & \EAOnePair{0.971}{-0.013} & \EAOnePair{0.995}{0.991} & \EAOnePair{0.971}{-0.013} & $0.07$ & $0.26$ & $0.57$ & $1.00$ & $0.04$ & $0.06$ & $0.02$ & $0.08$ & $1.00$ \\*
Mass & $y$ & \EAOnePair{0.995}{-0.035} & \EAOnePair{0.980}{0.980} & \EAOnePair{0.971}{0.978} & $0.00$ & $0.00$ & $-0.01$ & $-0.01$ & $0.05$ & $0.05$ & $0.02$ & $0.00$ & $-0.86^{\ddagger}$ \\*
\rowcolor{EAOneAlt}[\tabcolsep][\dimexpr\tabcolsep+0.4pt\relax]
\AppEdgeColor{EAOneAlt}{0pt}{\dimexpr\tabcolsep+0.4pt\relax}Friction & $\mu$ & \EAOnePair{0.998}{0.000} & \EAOnePair{0.998}{0.996} & \EAOnePair{0.988}{0.263} & $0.04$ & $0.18$ & $0.41$ & $0.73$ & $0.20$ & $0.12$ & $0.04$ & $0.05$ & \AppEdgeColor{EAOneAlt}{\tabcolsep}{0pt}$0.95$ \\*
\rowcolor{EAOneAlt}[\tabcolsep][\dimexpr\tabcolsep+0.4pt\relax]
\AppEdgeColor{EAOneAlt}{0pt}{\dimexpr\tabcolsep+0.4pt\relax}Friction & $v$ & \EAOnePair{0.999}{-0.002} & \EAOnePair{0.998}{0.997} & \EAOnePair{0.988}{0.149} & $0.05$ & $0.20$ & $0.47$ & $0.85$ & $0.15$ & $0.15$ & $0.03$ & $0.04$ & \AppEdgeColor{EAOneAlt}{\tabcolsep}{0pt}$0.93$ \\*
\rowcolor{EAOneAlt}[\tabcolsep][\dimexpr\tabcolsep+0.4pt\relax]
\AppEdgeColor{EAOneAlt}{0pt}{\dimexpr\tabcolsep+0.4pt\relax}Friction & $y$ & \EAOnePair{0.998}{-0.115} & \EAOnePair{0.998}{0.998} & \EAOnePair{0.988}{0.988} & $0.00$ & $0.00$ & $0.00$ & $0.00$ & $0.07$ & $0.06$ & $0.02$ & $0.00$ & \AppEdgeColor{EAOneAlt}{\tabcolsep}{0pt}$0.00$ \\*
Rotation & $c$ & \EAOnePair{0.953}{0.000} & \EAOnePair{0.555}{0.557} & \EAOnePair{0.967}{0.211} & $0.04$ & $0.19$ & $0.43$ & $0.78$ & $0.08$ & $0.09$ & $0.03$ & $0.04$ & $0.86$ \\*
Rotation & $\omega$ & \EAOnePair{0.957}{-0.093} & \EAOnePair{0.815}{0.821} & \EAOnePair{0.909}{-0.055} & $0.05$ & $0.22$ & $0.53$ & $0.97$ & $0.17$ & $0.13$ & $0.02$ & $0.68$ & $0.88$ \\*
Rotation & $\sin 2\psi$ & \EAOnePair{0.815}{-0.004} & \EAOnePair{0.964}{0.961} & \EAOnePair{0.909}{0.893} & $0.00$ & $0.00$ & $0.01$ & $0.02$ & $0.01$ & $0.01$ & $0.02$ & $0.04$ & $0.04$ \\
\midrule

\rowcolor{EAOneModel}[\tabcolsep][\dimexpr\tabcolsep+0.4pt\relax]
\multicolumn{14}{@{}l@{}}{\AppEdgeColor{EAOneModel}{0pt}{0pt}\strut$\bullet$ \textbf{VGGT-1B}}\\*
Mass & $m$ & \EAOnePair{0.564}{0.000} & \EAOnePair{0.933}{0.934} & \EAOnePair{0.656}{-0.081} & $0.04$ & $0.23$ & $0.56$ & $1.03$ & $0.03$ & $0.04$ & $0.02$ & $0.57$ & $1.01$ \\*
Mass & $v$ & \EAOnePair{0.613}{-0.013} & \EAOnePair{0.933}{0.936} & \EAOnePair{0.656}{-0.059} & $0.05$ & $0.23$ & $0.55$ & $1.00$ & $0.03$ & $0.05$ & $0.01$ & $0.28$ & $1.00$ \\*
Mass & $y$ & \EAOnePair{0.933}{-0.035} & \EAOnePair{0.564}{0.568} & \EAOnePair{0.656}{0.690} & $-0.01$ & $-0.02$ & $-0.03$ & $-0.05$ & $0.11$ & $0.13$ & $0.01$ & $0.00$ & $0.16^{\ddagger}$ \\*
\rowcolor{EAOneAlt}[\tabcolsep][\dimexpr\tabcolsep+0.4pt\relax]
\AppEdgeColor{EAOneAlt}{0pt}{\dimexpr\tabcolsep+0.4pt\relax}Friction & $\mu$ & \EAOnePair{0.919}{0.000} & \EAOnePair{0.983}{0.979} & \EAOnePair{0.940}{0.323} & $0.01$ & $0.12$ & $0.33$ & $0.65$ & $0.21$ & $0.21$ & $0.03$ & $0.03$ & \AppEdgeColor{EAOneAlt}{\tabcolsep}{0pt}$0.93$ \\*
\rowcolor{EAOneAlt}[\tabcolsep][\dimexpr\tabcolsep+0.4pt\relax]
\AppEdgeColor{EAOneAlt}{0pt}{\dimexpr\tabcolsep+0.4pt\relax}Friction & $v$ & \EAOnePair{0.973}{-0.003} & \EAOnePair{0.983}{0.981} & \EAOnePair{0.940}{0.192} & $0.02$ & $0.15$ & $0.41$ & $0.79$ & $0.23$ & $0.19$ & $0.02$ & $0.03$ & \AppEdgeColor{EAOneAlt}{\tabcolsep}{0pt}$0.97$ \\*
\rowcolor{EAOneAlt}[\tabcolsep][\dimexpr\tabcolsep+0.4pt\relax]
\AppEdgeColor{EAOneAlt}{0pt}{\dimexpr\tabcolsep+0.4pt\relax}Friction & $y$ & \EAOnePair{0.983}{-0.115} & \EAOnePair{0.919}{0.926} & \EAOnePair{0.940}{0.941} & $0.00$ & $0.00$ & $0.00$ & $0.00$ & $0.12$ & $0.14$ & $0.02$ & $0.00$ & \AppEdgeColor{EAOneAlt}{\tabcolsep}{0pt}$0.00$ \\*
Rotation$^{\ast}$ & $c$ & \EAOnePair{0.031}{0.000} & \EAOnePair{0.074}{0.073} & \EAOnePair{0.146}{0.057} & $-0.03$ & $0.07$ & $0.28$ & $0.62$ & $0.08$ & $0.06$ & $0.02$ & $0.03$ & $0.75$ \\*
Rotation$^{\ast}$ & $\omega$ & \EAOnePair{0.072}{-0.093} & \EAOnePair{0.075}{0.063} & \EAOnePair{0.061}{-0.080} & $0.33$ & $0.61$ & $0.83$ & $0.99$ & $-0.37$ & $-0.80$ & $0.00$ & $0.95$ & $0.98$ \\*
Rotation$^{\ast}$ & $\sin 2\psi$ & \EAOnePair{0.075}{-0.004} & \EAOnePair{-0.066}{-0.052} & \EAOnePair{0.061}{0.044} & $-0.01$ & $-0.01$ & $-0.01$ & $-0.01$ & $-0.22$ & $-0.42$ & $0.01$ & $0.07$ & $0.34$ \\

\bottomrule
\end{tabular}
\end{adjustbox}
\endgroup
\end{table*}

\begin{table*}[!htbp]
\centering
\begingroup
\color{black}
\colorlet{EAOneHead}{black!12}
\colorlet{EAOneModel}{black!8}
\definecolor{EAOneGray}{HTML}{848B93}
\definecolor{EAOneAlt}{HTML}{FAFAFA}
\def\EAOnePair#1#2{\mbox{\textcolor{EAOneGray}{#1\,$\rightarrow$\,}#2}}

\newcommand{\EAOneHeader}{%
\arrayrulecolor{black}
\specialrule{\heavyrulewidth}{\abovetopsep}{0pt}
\arrayrulecolor{EAOneHead}
\specialrule{\belowrulesep}{0pt}{0pt}
\arrayrulecolor{black}
\rowcolor{EAOneHead}[\tabcolsep][\dimexpr\tabcolsep+0.4pt\relax]
 \AppEdgeColor{EAOneHead}{0pt}{\dimexpr\tabcolsep+0.4pt\relax}& & \multicolumn{3}{c}{\underline{\makebox[158pt]{\textbf{Readout $R^2$: before $\rightarrow$ after}}}}
 & \multicolumn{4}{c}{\underline{\makebox[94pt]{\textbf{Deletion / oracle}}}}
 & \multicolumn{4}{c}{\underline{\makebox[122pt]{\textbf{Controls / oracle}}}} & \AppEdgeColor{EAOneHead}{\tabcolsep}{0pt}\\
\rowcolor{EAOneHead}[\tabcolsep][\dimexpr\tabcolsep+0.4pt\relax]
\AppEdgeColor{EAOneHead}{0pt}{\dimexpr\tabcolsep+0.4pt\relax}\textbf{Scene} & \textbf{Edit}
& \textbf{Edited} & \textbf{Non-target} & \textbf{Future}
& $\alpha=.25$ & $.50$ & $.75$ & $1$
& \shortstack{PCA16\\full\\random}
& \shortstack{Support\\random}
& \shortstack{Global\\label\\perm.}
& \shortstack{Within-\\group\\shuffle}
& \AppEdgeColor{EAOneHead}{\tabcolsep}{0pt}\shortstack{Ex. /\\oracle}\\
\arrayrulecolor{EAOneHead}
\specialrule{\aboverulesep}{0pt}{0pt}
\arrayrulecolor{black}
\specialrule{\lightrulewidth}{0pt}{\belowrulesep}}

\fontsize{7.5}{8.5}\selectfont
\setlength{\tabcolsep}{1pt}
\renewcommand{\arraystretch}{1.14}
\setlength{\extrarowheight}{0pt}
\setlength{\aboverulesep}{0.8pt}
\setlength{\belowrulesep}{0.8pt}
\setlength{\cmidrulesep}{0pt}
\captionsetup{skip=5pt}

\ContinuedFloat
\caption[]{\textbf{Deletion and exchange with fixed future readouts (continued).}}

\begin{adjustbox}{max width=\textwidth}
\begin{tabular}{@{}
>{\centering\arraybackslash}m{35pt}
>{\centering\arraybackslash}m{25pt}
*{3}{>{\centering\arraybackslash}m{54pt}}
*{4}{>{\centering\arraybackslash}m{23pt}}
*{4}{>{\centering\arraybackslash}m{30pt}}
>{\centering\arraybackslash}m{31pt}
@{}}
\EAOneHeader

\rowcolor{EAOneModel}[\tabcolsep][\dimexpr\tabcolsep+0.4pt\relax]
\multicolumn{14}{@{}l@{}}{\AppEdgeColor{EAOneModel}{0pt}{0pt}\strut$\bullet$ \textbf{Cosmos-Predict2.5-2B (post-trained)}}\\*
Mass & $m$ & \EAOnePair{0.980}{0.000} & \EAOnePair{0.987}{0.987} & \EAOnePair{0.962}{0.006} & $0.07$ & $0.26$ & $0.56$ & $0.98$ & $0.05$ & $0.06$ & $0.03$ & $0.07$ & $0.99$ \\*
Mass & $v$ & \EAOnePair{0.963}{-0.013} & \EAOnePair{0.987}{0.984} & \EAOnePair{0.962}{-0.013} & $0.07$ & $0.26$ & $0.57$ & $1.00$ & $0.05$ & $0.07$ & $0.02$ & $0.07$ & $1.00$ \\*
Mass & $y$ & \EAOnePair{0.987}{-0.035} & \EAOnePair{0.980}{0.980} & \EAOnePair{0.962}{0.969} & $0.00$ & $0.00$ & $-0.01$ & $-0.01$ & $0.05$ & $0.04$ & $0.02$ & $0.00$ & $-1.35^{\ddagger}$ \\*
\rowcolor{EAOneAlt}[\tabcolsep][\dimexpr\tabcolsep+0.4pt\relax]
\AppEdgeColor{EAOneAlt}{0pt}{\dimexpr\tabcolsep+0.4pt\relax}Friction & $\mu$ & \EAOnePair{0.992}{0.000} & \EAOnePair{0.993}{0.991} & \EAOnePair{0.978}{0.269} & $0.04$ & $0.17$ & $0.40$ & $0.72$ & $0.07$ & $0.10$ & $0.04$ & $0.05$ & \AppEdgeColor{EAOneAlt}{\tabcolsep}{0pt}$0.92$ \\*
\rowcolor{EAOneAlt}[\tabcolsep][\dimexpr\tabcolsep+0.4pt\relax]
\AppEdgeColor{EAOneAlt}{0pt}{\dimexpr\tabcolsep+0.4pt\relax}Friction & $v$ & \EAOnePair{0.996}{-0.002} & \EAOnePair{0.993}{0.992} & \EAOnePair{0.978}{0.148} & $0.05$ & $0.20$ & $0.47$ & $0.85$ & $0.08$ & $0.10$ & $0.03$ & $0.05$ & \AppEdgeColor{EAOneAlt}{\tabcolsep}{0pt}$0.92$ \\*
\rowcolor{EAOneAlt}[\tabcolsep][\dimexpr\tabcolsep+0.4pt\relax]
\AppEdgeColor{EAOneAlt}{0pt}{\dimexpr\tabcolsep+0.4pt\relax}Friction & $y$ & \EAOnePair{0.993}{-0.115} & \EAOnePair{0.992}{0.992} & \EAOnePair{0.978}{0.978} & $0.00$ & $0.00$ & $0.00$ & $0.00$ & $0.05$ & $0.07$ & $0.02$ & $0.00$ & \AppEdgeColor{EAOneAlt}{\tabcolsep}{0pt}$0.00$ \\*
Rotation & $c$ & \EAOnePair{0.991}{0.000} & \EAOnePair{0.942}{0.939} & \EAOnePair{0.983}{0.221} & $0.04$ & $0.18$ & $0.42$ & $0.77$ & $0.22$ & $0.24$ & $0.03$ & $0.04$ & $0.90$ \\*
Rotation & $\omega$ & \EAOnePair{0.964}{-0.093} & \EAOnePair{0.818}{0.814} & \EAOnePair{0.925}{-0.055} & $0.06$ & $0.24$ & $0.54$ & $0.98$ & $0.11$ & $0.11$ & $0.02$ & $0.68$ & $0.87$ \\*
Rotation & $\sin 2\psi$ & \EAOnePair{0.818}{-0.004} & \EAOnePair{0.969}{0.969} & \EAOnePair{0.925}{0.908} & $0.00$ & $0.00$ & $0.01$ & $0.02$ & $0.01$ & $0.02$ & $0.02$ & $0.05$ & $0.04$ \\

\bottomrule
\end{tabular}
\end{adjustbox}
\endgroup
\end{table*}

\paragraph{Pooled-Representation Interventions.}
Table~\ref{tab:readout_interventions} reports all 54 model--scene--edit combinations underlying Fig.~\ref{fig:deletion_friction}(a,b).
In each scene, we edit the governing parameter ($m$, $\mu$, or $c$), the terminal speed $v$ or angular velocity $\omega$, and a decodable control ($y$ or $\sin 2\psi$).
Deletion, control, and exchange effects are normalized by the matched oracles defined in Appendix~\ref{app:intervention_metrics}.
Fig.~\ref{fig:deletion_friction} summarizes the 48 combinations with mean baseline future $R^2\geq0.3$.
The six DINOv3 and VGGT rotation rows, with baseline future $R^2$ of 0.061--0.160, are marked $\ast$ and retained here.

\paragraph{Scene-Specific Readout Targets.}
In the mass and friction scenes, the future target is displacement.
The non-target variable is terminal $y$-position for parameter and speed edits, and the scene parameter ($m$ or $\mu$) for position edits.
In the rotation scene, the future target is absolute accumulated rotation for damping edits and signed accumulated rotation for angular-velocity and orientation edits.
The non-target variable is $\sin 2\psi$ for damping and angular-velocity edits, and damping $c$ for orientation edits.
The damping rows come from the absolute-rotation analysis, so their pre-edit Edited and Non-target scores can differ from those of the angular-velocity and orientation rows.

\paragraph{Deletion Strength and Controls.}
Table~\ref{tab:readout_interventions} adds the full deletion-strength sweep, global label permutation, within-group shuffling, and non-target readouts.
The smaller global label-permutation effects and stable non-target readouts support the selectivity of these edits.
Within-group shuffling can retain associations between groups, explaining its larger effects in some rows (Appendix~\ref{app:interventions}).
For position edits in the mass scene, a near-zero exchange oracle makes the ratios marked $\ddagger$ unstable.
With a positive oracle, a negative exchange value indicates a larger donor-target error than that of the unedited prediction.

\paragraph{Decodability and Prediction Dependence.}
Table~\ref{tab:readout_interventions} reports pre-edit variable readouts and full-strength deletion effects for the mass and friction scenes.

The native intervention effects are interpreted alongside the baseline future-prediction scores and the edited-variable context readouts remaining after deletion.
For the future-target oracle, context-readout $R^2$ decreases from 0.915 to 0.237 in the original friction trajectories, from 0.361 to 0.142 in the decorrelated friction trajectories, and from 0.900 to $-0.078$ in the rotation scene.
The displacement oracles therefore leave residual future-target accessibility in the context tokens, while the signed-rotation oracle reduces its fixed-readout score below zero.
Oracle-normalized effects provide empirical reference scales and can exceed one.

\begingroup
\color{black}
\colorlet{NBHead}{black!12}
\definecolor{NBGray}{HTML}{848B93}
\definecolor{NBAlt}{HTML}{F8F8F8}
\def\NBPre#1{\textcolor{NBGray}{$#1$}}
\newcommand{\NBStack}[2][c]{{%
    \renewcommand{\arraystretch}{1}%
    \begin{tabular}[c]{@{}#1@{}}#2\end{tabular}%
}}
\def\NBSpanHead#1{\raisebox{11pt}[0pt][0pt]{\NBStack{#1}}}
\begin{table*}[!t]
\captionsetup{skip=4pt}
\centering
\caption{
\textbf{Interventions on native predictions.}
Full-strength deletion and exchange on V-JEPA~2.1 ViT-L with a frozen native predictor and fixed readouts.
Context columns report edited- and non-target-variable test $R^2$; predicted-future columns report displacement (friction scenes) or signed accumulated rotation (rotation scene).
Before/After refer to deletion; pre-edit scores are gray.
Results average three grouped partitions.
Oracle-normalized effects and exchange metrics follow Appendix~\ref{app:intervention_metrics}; implementation details appear in Appendix~\ref{app:interventions}.
}
\label{tab:native_prediction_interventions}

\begingroup
\fontsize{7}{8.5}\selectfont
\setlength{\tabcolsep}{1pt}
\renewcommand{\arraystretch}{1.45}
\setlength{\aboverulesep}{0pt}
\setlength{\belowrulesep}{0pt}
\resizebox{\textwidth}{!}{%
\begin{tabular}{@{}
>{\centering\arraybackslash}m{46pt}
>{\centering\arraybackslash}m{31pt}
>{\raggedleft\arraybackslash}m{26pt}
>{\raggedleft\arraybackslash}m{29pt}
>{\centering\arraybackslash}m{34pt}
>{\raggedleft\arraybackslash}m{26pt}
>{\raggedleft\arraybackslash}m{26pt}
>{\raggedleft\arraybackslash}m{26pt}
>{\raggedleft\arraybackslash}m{26pt}
>{\raggedleft\arraybackslash}m{27pt}
>{\raggedleft\arraybackslash}m{28pt}
>{\raggedleft\arraybackslash}m{28pt}
>{\raggedleft\arraybackslash}m{30pt}
@{}}
\toprule

\rowcolor{NBHead}[\tabcolsep][\dimexpr\tabcolsep+0.4pt\relax]
 \AppEdgeColor{NBHead}{0pt}{\dimexpr\tabcolsep+0.4pt\relax}& & \multicolumn{2}{c}{\underline{\makebox[53pt]{\NBStack{\textbf{Own context}\\$R^2$}}}}
 & \multicolumn{3}{c}{\underline{\makebox[86pt]{\NBStack{\textbf{Non-target context}\\$R^2$}}}}
 & \multicolumn{2}{c}{\underline{\makebox[53pt]{\NBStack{\textbf{Predicted future}\\$R^2$}}}}
 & & & & \AppEdgeColor{NBHead}{\tabcolsep}{0pt}\\

\rowcolor{NBHead}[\tabcolsep][\dimexpr\tabcolsep+0.4pt\relax]
\AppEdgeColor{NBHead}{0pt}{\dimexpr\tabcolsep+0.4pt\relax}\NBSpanHead{\textbf{Scene}}
& \NBSpanHead{\textbf{Edit}}
& \multicolumn{1}{c}{Before}
& \multicolumn{1}{c}{After}
& \multicolumn{1}{c}{Variable}
& \multicolumn{1}{c}{Before}
& \multicolumn{1}{c}{After}
& \multicolumn{1}{c}{Before}
& \multicolumn{1}{c}{After}
& \multicolumn{1}{c}{\NBSpanHead{Deletion\\/ oracle}}
& \multicolumn{1}{c}{\NBSpanHead{Exchange\\slope}}
& \multicolumn{1}{c}{\NBSpanHead{Ex. slope\\/ oracle}}
& \multicolumn{1}{c@{}}{\AppEdgeColor{NBHead}{\tabcolsep}{0pt}\NBSpanHead{Ex.\\direction\\accuracy}} \\
\midrule

 & $\mu$
 & \NBPre{0.976} & $-0.011$
 & $y$
 & \NBPre{0.977} & $0.977$
 & \NBPre{0.970} & $0.794$
 & $0.923$ & $0.249$ & $1.076$ & $1.000$ \\

\NBStack{Friction\\(original)}
 & $v$
 & \NBPre{0.989} & $-0.001$
 & $y$
 & \NBPre{0.977} & $0.977$
 & \NBPre{0.970} & $0.781$
 & $0.995$ & $0.253$ & $1.091$ & $1.000$ \\

 & $y$
 & \NBPre{0.977} & $-0.132$
 & \NBStack[c]{$\mu$\\$v$}
 & \NBStack[r]{\NBPre{0.976}\\\NBPre{0.989}}
 & \NBStack[r]{$0.978$\\$0.989$}
 & \NBPre{0.970} & $0.970$
 & $-0.002$ & $-0.005$ & $-0.022$ & $0.375$ \\
\midrule

\rowcolor{NBAlt}[\tabcolsep][\dimexpr\tabcolsep+0.4pt\relax]
 \AppEdgeColor{NBAlt}{0pt}{\dimexpr\tabcolsep+0.4pt\relax}& $c$
 & \NBPre{0.973} & $0.039$
 & \NBStack[c]{$\omega$\\$\sin 2\psi$}
 & \NBStack[r]{\NBPre{0.942}\\\NBPre{0.896}}
 & \NBStack[r]{$0.935$\\$0.892$}
 & \NBPre{0.673} & $0.359$
 & $1.795$ & $0.036$ & $0.650$ & \AppEdgeColor{NBAlt}{\tabcolsep}{0pt}$0.556$ \\

\rowcolor{NBAlt}[\tabcolsep][\dimexpr\tabcolsep+0.4pt\relax]
\AppEdgeColor{NBAlt}{0pt}{\dimexpr\tabcolsep+0.4pt\relax}Rotation
 & $\omega$
 & \NBPre{0.942} & $-0.097$
 & \NBStack[c]{$c$\\$\sin 2\psi$}
 & \NBStack[r]{\NBPre{0.973}\\\NBPre{0.896}}
 & \NBStack[r]{$0.969$\\$0.890$}
 & \NBPre{0.673} & $0.504$
 & $1.007$ & $0.081$ & $0.805$ & \AppEdgeColor{NBAlt}{\tabcolsep}{0pt}$0.882$ \\

\rowcolor{NBAlt}[\tabcolsep][\dimexpr\tabcolsep+0.4pt\relax]
 \AppEdgeColor{NBAlt}{0pt}{\dimexpr\tabcolsep+0.4pt\relax}& $\sin 2\psi$
 & \NBPre{0.896} & $0.740$
 & \NBStack[c]{$c$\\$\omega$}
 & \NBStack[r]{\NBPre{0.973}\\\NBPre{0.942}}
 & \NBStack[r]{$0.972$\\$0.935$}
 & \NBPre{0.673} & $0.669$
 & $0.022$ & $0.004$ & $0.046$ & \AppEdgeColor{NBAlt}{\tabcolsep}{0pt}$0.556$ \\
\midrule

 & $\mu$
 & \NBPre{0.430} & $0.369$
 & $y$
 & \NBPre{0.958} & $0.956$
 & \NBPre{0.421} & $0.432$
 & $-0.399$ & $-0.002$ & $-0.017$ & $0.483$ \\

\NBStack{Friction\\(decorrelated)}
 & $v$
 & \NBPre{0.845} & $0.183$
 & $y$
 & \NBPre{0.958} & $0.957$
 & \NBPre{0.421} & $0.381$
 & $1.638$ & $0.179$ & $1.585$ & $0.775$ \\

 & $y$
 & \NBPre{0.958} & $0.269$
 & \NBStack[c]{$\mu$\\$v$}
 & \NBStack[r]{\NBPre{0.430}\\\NBPre{0.845}}
 & \NBStack[r]{$0.433$\\$0.845$}
 & \NBPre{0.421} & $0.428$
 & $-0.926$ & $-0.001$ & $-0.001$ & $0.475$ \\

\bottomrule
\end{tabular}%
}
\endgroup

\end{table*}
\endgroup

\paragraph{Native-Predictor Interventions.}
Table~\ref{tab:native_prediction_interventions} reports context-token readouts and readouts of predicted future tokens for V-JEPA~2.1 ViT-L, and Fig.~\ref{fig:deletion_friction}(c) shows the strength-dependent curves for the original friction trajectories.
In those trajectories, friction and terminal-speed deletion lower future-displacement $R^2$ from 0.970 to 0.794 and 0.781, corresponding to 0.92 and 1.00 of the oracle drop.
The corresponding exchanges reach 1.08 and 1.09 of the oracle slope, with direction accuracy 1.000.
Position deletion leaves the future readout at 0.970, and position exchange has direction accuracy 0.375.
The rotation results distinguish effects on predictive accuracy from directional control through exchange.
Angular-velocity exchange reaches direction accuracy 0.882, while damping exchange reaches 0.556 despite a substantial deletion effect.
Orientation edits leave the predicted rotation nearly unchanged.
In the decorrelated-friction trajectories, deletion changes friction accessibility from 0.430 to 0.369.
The weak change in the edited quantity leaves the individual contributions of friction and terminal speed unresolved.
Terminal-speed edits produce a clearer reduction in context accessibility and donor-directed changes in future displacement.
The native rotation rows evaluate signed accumulated rotation, whereas the pooled angular-damping rows in Table~\ref{tab:readout_interventions} evaluate absolute accumulated rotation.

\subsection{Native Depth Evaluation}
\label{app:results_depth}

\begin{table*}[!htbp]
\begingroup
\captionsetup{type=table,skip=4pt}
\centering
\caption{
\textbf{Native Video Depth Anything-B evaluation with sequence-level disparity alignment.}
Bonn crop uses frames 30--139 of five sequences; full Bonn uses all frames of the same five sequences, and TUM uses all frames of four dynamic sequences.
Scores average sequences equally.
TAE denotes the reprojection-based temporal alignment error (Appendix~\ref{app:depth_metrics}).
Shuffled scores average three permutation seeds.
Orange marks the best score for each metric within each collection at the displayed precision, including ties.
}
\label{tab:app_native_depth}
\begingroup
\footnotesize
\newcommand{\DepthBest}[1]{{\setlength{\fboxsep}{0.5pt}\colorbox{orange!32}{\rule[-0.35ex]{0pt}{1.85ex}\textbf{#1}}}}
\setlength{\tabcolsep}{2pt}
\renewcommand{\arraystretch}{1.05}
\begin{tabularx}{\linewidth}{@{}l*{9}{>{\raggedleft\arraybackslash}X}@{}}
\arrayrulecolor{black}
\specialrule{\heavyrulewidth}{\abovetopsep}{0pt}
\arrayrulecolor{black!12}
\specialrule{\belowrulesep}{0pt}{0pt}
\arrayrulecolor{black}
\rowcolor{black!12}[\tabcolsep][\dimexpr\tabcolsep+0.4pt\relax]
\AppEdgeColor{black!12}{0pt}{\dimexpr\tabcolsep+0.4pt\relax}& \multicolumn{3}{c}{\underline{\makebox[.28\linewidth]{\textbf{Bonn crop}}}} &
\multicolumn{3}{c}{\underline{\makebox[.28\linewidth]{\textbf{Bonn full}}}} &
\multicolumn{3}{c@{}}{\AppEdgeColor{black!12}{\tabcolsep}{0pt}\underline{\makebox[.28\linewidth]{\textbf{TUM full}}}} \\
\rowcolor{black!12}[\tabcolsep][\dimexpr\tabcolsep+0.4pt\relax]
\AppEdgeColor{black!12}{0pt}{\dimexpr\tabcolsep+0.4pt\relax}\textbf{Inference} & \textbf{AbsRel $\downarrow$} & \textbf{$\delta_1\uparrow$} & \textbf{TAE $\downarrow$} & \textbf{AbsRel $\downarrow$} & \textbf{$\delta_1\uparrow$} & \textbf{TAE $\downarrow$} & \textbf{AbsRel $\downarrow$} & \textbf{$\delta_1\uparrow$} & \AppEdgeColor{black!12}{\tabcolsep}{0pt}\textbf{TAE $\downarrow$} \\
\arrayrulecolor{black!12}
\specialrule{\aboverulesep}{0pt}{0pt}
\arrayrulecolor{black}
\specialrule{\lightrulewidth}{0pt}{\belowrulesep}
Offline & \DepthBest{0.0505} & 0.9840 & \DepthBest{0.0139} & \DepthBest{0.0688} & \DepthBest{0.9665} & 0.0142 & 0.1131 & 0.9121 & \DepthBest{0.0212} \\
Streaming & 0.0566 & 0.9836 & 0.0158 & 0.0986 & 0.9319 & 0.0171 & 0.1454 & 0.8581 & 0.0247 \\
Single frame & 0.0602 & 0.9835 & 0.0197 & 0.1026 & 0.9189 & 0.0220 & 0.1523 & 0.8341 & 0.0371 \\
Reversed & 0.0528 & \DepthBest{0.9841} & \DepthBest{0.0139} & 0.0732 & 0.9652 & \DepthBest{0.0137} & \DepthBest{0.1127} & \DepthBest{0.9122} & 0.0213 \\
Shuffled & 0.0550 & 0.9829 & 0.0225 & 0.0748 & 0.9648 & 0.0306 & 0.1307 & 0.8962 & 0.0521 \\
\bottomrule
\end{tabularx}
\endgroup
\endgroup

\end{table*}

\paragraph{Inference Modes.}
Table~\ref{tab:app_native_depth} compares native Video Depth Anything-B inference modes under sequence-level disparity alignment (Appendix~\ref{app:native_depth_inference}).
Among offline, streaming, and single-frame inference, offline gives the lowest AbsRel across all three collections.
Streaming improves temporal consistency over single-frame inference.
Reversed inputs remain close to offline inference.
Shuffled inputs yield lower AbsRel than streaming but the highest TAE.
This contrast shows that accurate individual depth maps can coexist with an inconsistent sequence, making temporal consistency a distinct requirement for native depth prediction.

\paragraph{Context and Calibration.}
On frames from index 32 onward, streaming with 0, 8, or 32 frames of preceding context gives AbsRel of 0.0498--0.0503 on the Bonn crop, 0.0996--0.1002 on full Bonn, and 0.1471--0.1479 on TUM, whereas offline inference gives 0.0448, 0.0699, and 0.1142 on the same frames.
Fitting the alignment on only the first 1, 8, or 32 scored frames raises offline AbsRel to 0.0553-0.0617 on the Bonn crop, 0.0711-0.0759 on full Bonn, and 0.1163-0.1177 on TUM.
Because the main scores use one oracle alignment per sequence, they evaluate relative-depth quality and temporal consistency.

\end{document}